\documentclass{article} % For LaTeX2e
\usepackage{iclr2027_conference,times}

\definecolor{mydarkblue}{rgb}{0,0.08,0.45}

\usepackage[ colorlinks=true,
    linkcolor={mydarkblue},
    citecolor={mydarkblue},
    urlcolor={mydarkblue},
    filecolor={mydarkblue},
    pdfborder={0 0 0},
    breaklinks=true]{hyperref}
\usepackage{url}

\usepackage{titletoc}
\usepackage{amsmath,amssymb,mathtools,amsthm}
\usepackage{enumitem}
\usepackage{algorithm,algorithmic}
\usepackage{causalnotation}
\usepackage{tikz}
\usepackage{subcaption}

\usepackage{algorithm}
\usepackage{algorithmic}
\theoremstyle{plain}

\usepackage{cleveref}
\crefname{theorem}{Theorem}{Theorems}
\crefname{lemma}{Lemma}{Lemmas}
\crefname{assumption}{Assumption}{Assumptions}
\crefname{proposition}{Proposition}{Propositions}
\crefname{property}{Property}{Properties}
\crefname{corollary}{Corollary}{Corollaries}
\crefname{figure}{Figure}{Figures}
\crefname{section}{Section}{Sections}
\crefname{definition}{Definition}{Definitions}
\crefname{table}{Table}{Tables}
\crefname{algorithm}{Algorithm}{Algorithms}
\crefname{algocf}{Algorithm}{Algorithms}
\Crefname{algocf}{Algorithm}{Algorithms}
\crefname{example}{Example}{Examples}
\crefname{remark}{Remark}{Remarks}
\crefname{appendix}{Appendix}{Appendices}

\newtheorem{theorem}{Theorem}

\newtheorem{lemma}{Lemma}

\newtheorem{corollary}{Corollary}

\newtheorem{remark}{Remark}
\newtheorem{definition}{Definition}

\theoremstyle{definition}
\newtheorem{example}{Example}

\newcommand{\method}{LoCL\@\xspace}

\usepackage{float}
\usepackage{booktabs}

\usepackage{placeins}

\newdimen\arrowsize

\pgfarrowsdeclare{arcsq}{arcsq}
{
	\arrowsize=0.5pt
	\advance\arrowsize by .5\pgflinewidth
	\pgfarrowsleftextend{-10\arrowsize-.10\pgflinewidth}
	\pgfarrowsrightextend{.10\pgflinewidth}
}
{
	\arrowsize=0.5pt
	\advance\arrowsize by .5\pgflinewidth
	\pgfsetdash{}{0pt} % do not dash
	\pgfsetroundjoin   % fix join
	\pgfsetroundcap    % fix cap
	\pgfpathmoveto{\pgfpoint{0\arrowsize}{0\arrowsize}}
	\pgfpatharc{-90}{-130}{7\arrowsize}
	\pgfusepathqstroke
	\pgfpathmoveto{\pgfpointorigin}
	\pgfpatharc{90}{130}{7\arrowsize}
	\pgfusepathqstroke
}
\pgfarrowsdeclare{arcsqblue}{arcsqblue}
{
	\arrowsize=0.5pt % Increase arrow thickness
	\advance\arrowsize by .5\pgflinewidth
	\pgfarrowsleftextend{-12\arrowsize-.10\pgflinewidth}
	\pgfarrowsrightextend{.10\pgflinewidth}
}
{
	\arrowsize=0.8pt % Increase arrow thickness
	\advance\arrowsize by .5\pgflinewidth
	\pgfsetdash{}{0pt} % do not dash
	\pgfsetroundjoin   % fix join
	\pgfsetroundcap    % fix cap
	\pgfsetcolor{blue} % Set the color to blue
	\pgfsetlinewidth{1.5pt} % Set line width
	\pgfpathmoveto{\pgfpoint{0\arrowsize}{0\arrowsize}}
	\pgfpatharc{-90}{-130}{6\arrowsize}
	\pgfusepathqstroke
	\pgfpathmoveto{\pgfpointorigin}
	\pgfpatharc{90}{130}{6\arrowsize}
	\pgfusepathqstroke
}

\tikzset{
    every path/.style={line width=0.75pt},
    every node/.style={font=\normalsize,inner sep=0pt,
        text=black,
        text opacity=1},
    selection/.style={
        draw,
        rectangle,
        fill=black!50,
        minimum width=5.5mm,
        minimum height=5.5mm,text=white,
    },
    latent/.style={
        draw,
        circle,
        dash pattern={on 3.0pt off 2.5pt},
        fill=black!50,
        line width=1.0pt, minimum size=5.5mm,text=white,
    },
    obs/.style={
        circle, draw=Gray, fill=Gray!10, line width=0.8pt, minimum size=5.5mm
    },
    geneobs/.style={
        rectangle,
        rounded corners=2pt,
        draw=Gray,
        fill=Gray!10,
        line width=0.8pt,
        minimum width=7.5mm,
        minimum height=5.5mm
    },
   target/.style={
        circle, 
        draw=OrangeRed, 
        fill=OrangeRed!10, 
        line width=1.5pt, 
        minimum size=5.5mm, 
        inner sep=0pt
   },
   genetarget/.style={
        rectangle,
        rounded corners=2pt,
        draw=OrangeRed,
        fill=OrangeRed!10,
        line width=1.5pt,
        minimum width=7.5mm,
        minimum height=5.5mm,
        inner sep=0pt
    },
    mb/.style={
        circle, 
        draw=RoyalBlue, 
        fill=RoyalBlue!10, 
        line width=1pt, 
        minimum size=5.5mm, 
        inner sep=0pt
    }
    }
\usetikzlibrary{arrows.meta}

\makeatletter
\pgfarrowsdeclare{circle}{circle}
{
    \pgfarrowsleftextend{0pt}
    \pgfarrowsrightextend{6\pgflinewidth}
}
{
    \pgfpathcircle{\pgfqpoint{1.5pt}{0pt}}{1.5pt} % Adjust this value for size (e.g., 3pt)
    \pgfusepathqstroke % Outline the circle without filling
}
\makeatother

\usepackage{caption}
\title{Local Constraint-Based Causal Discovery in the Presence of Cycles and Latent Variables}

\iclrfinalcopy
\author{%
  \textbf{Zheng~Li}$^{1}$,\quad
  \textbf{Feng~Xie}$^{2,*}$,\quad
  \textbf{Haocheng~Zhang}$^{1}$,\quad
  \textbf{Mingjie~Chen}$^{3}$,\quad
  \textbf{Xichen~Guo}$^{2}$, \\[2pt]
  \textbf{Hao~Zhang}$^{3,*}$\textbf{,}\quad
  \textbf{Shuigeng~Zhou}$^{1,*}$ \\[5pt]
  \small $^{1}$\,Fudan University, Shanghai, China \\
  \small $^{2}$\,Beijing Technology and Business University, Beijing, China \\
  \small $^{3}$\,Shenzhen Institutes of Advanced Technology, Shenzhen, China
}

\begin{document}

\maketitle

\ificlrfinal
  \begingroup
    \renewcommand{\thefootnote}{}
    \footnotetext[0]{$^{*}$\,Corresponding Authors.}
  \endgroup
\fi

\begin{abstract}
Local causal discovery is of practical importance because many practical needs call only for identifying the causal structure surrounding a single target variable, making recovery of the entire global structure unnecessary.
However, existing local methods typically assume acyclicity or the absence of latent variables. We study local causal discovery when cycles and latent variables are both present. We first characterize a local region sufficient for target-specific structure learning and establish which locally learned causal information is consistent with that obtained from global discovery. Building on these results, we propose a local constraint-based algorithm and prove that, under standard assumptions, it is sound and complete, recovering the same identifiable structure around the target as global causal discovery. Extensive experiments on random and real-world structures demonstrate the effectiveness and efficiency of our method.
\end{abstract}

\section{Introduction}
\label{sec:introduction}

Causal discovery aims to identify causal relations among variables from observational data and has attracted increasing attention across a wide range of fields, including computer science~\citep{peters2017elements,pearl2018theoretical,scholkopf2022causality}, social science~\citep{spirtes2000causation}, epidemiology~\citep{hernan2010causal}, biology~\citep{glymour2019review}, and neuroscience~\citep{smith2011network,sanchez2019estimating}. In many scientific problems, however, the goal is not to recover every causal relation in a system, but rather to understand the causal structure surrounding a particular variable of interest~\citep{gao2015local,geng2019evaluation,dai2024local,li2026locals}. Examples include identifying factors directly related to a disease outcome, uncovering regulators of a particular gene, or determining the variables that causally influence a specific response. Local causal discovery addresses such target-specific questions by learning the causal structure around a designated target variable $T$ without reconstructing the entire causal graph.

Motivated by such target-specific tasks, a substantial body of work has been developed for local causal discovery. Early approaches such as PCD-by-PCD~\citep{yin2008partial,zhou2010discover} and MB-by-MB~\citep{wang2014discovering} progressively expand local parents-and-children sets or Markov blankets to determine the causal neighborhood of a target. CMB~\citep{gao2015local}, ELCS~\citep{yang2021towards}, PSL~\citep{ling2022psl}, and GraN-LCS~\citep{liang2023gradient} further improve the efficiency or orientation capability of local structure learning. These methods, however, are developed under causal sufficiency and therefore do not account for latent common causes. More recently, this restriction has been relaxed by methods that study local causal structure learning in the presence of latent variables~\citep{xie2024local,li2025local,ling2025local}. Despite these advances, these methods still assume that the underlying causal system is acyclic.

\begin{figure}[t]
\centering
\captionsetup[subfigure]{font=small, skip=2pt}
\colorlet{Gray}{gray}

% ==================== (a) DG ====================
\begin{subfigure}[t]{0.32\linewidth}
    \centering
    \begin{tikzpicture}[x=1cm,y=1cm]
        % Nodes
        \node[obs]    (T)  at (1.50,2.00) {$T$};

        \node[obs] (V1) at (0.90,3.00) {$V_{1}$};
        \node[obs] (V2) at (0.30,2.00) {$V_{2}$};
        \node[obs] (V3) at (0.30,0.95) {$V_{3}$};

        \node[latent] (L) at (2.10,3.00) {$L$};

        \node[obs]    (V6) at (2.70,0.95) {$V_{6}$};
        \node[obs]    (V4) at (2.70,2.00) {$V_{4}$};

        \node[obs]    (V5) at (1.50,0.95) {$V_{5}$};

        \node[obs]    (V7) at (3.90,2.00) {$V_{7}$};
        \node[obs]    (V8) at (3.90,0.95) {$V_{8}$};

        % Edges
        \draw[-arcsq] (V1) to[bend right=18] (V2);
        \draw[-arcsq] (V2) to[bend right=18] (V1);

        \draw[-arcsq] (V1) -- (T);
        \draw[-arcsq] (V2) -- (V3);
        \draw[-arcsq] (V3) -- (T);

        \draw[-arcsq] (L) -- (T);
        \draw[-arcsq] (L) -- (V4);

        \draw[-arcsq] (T) -- (V5);

        \draw[-arcsq] (V6) -- (V4);
        \draw[-arcsq] (V6) -- (V5);

        \draw[-arcsq] (V4) -- (V7);
        \draw[-arcsq] (V6) -- (V8);
        \draw[-arcsq] (V7) -- (V8);
    \end{tikzpicture}
    \caption{DG}
    \label{fig:feedback-dg}
\end{subfigure}
\hfill
% ==================== (b) sigma-MAG ====================
\begin{subfigure}[t]{0.32\linewidth}
    \centering
    \begin{tikzpicture}[x=1cm,y=1cm]
        % Nodes
        \node[obs]    (T)  at (1.50,2.00) {$T$};

        \node[obs] (V1) at (0.90,3.00) {$V_{1}$};
        \node[obs] (V2) at (0.30,2.00) {$V_{2}$};
        \node[obs] (V3) at (0.30,0.95) {$V_{3}$};

        \node[obs]    (V6) at (2.70,0.95) {$V_{6}$};
        \node[obs]    (V4) at (2.70,2.00) {$V_{4}$};

        \node[obs]    (V5) at (1.50,0.95) {$V_{5}$};

        \node[obs]    (V7) at (3.90,2.00) {$V_{7}$};
        \node[obs]    (V8) at (3.90,0.95) {$V_{8}$};

        % Edges
        \draw[-arcsq] (V1) -- (T);
        \draw[-arcsq] (V3) -- (T);

        \draw[arcsq-arcsq] (T) -- (V4);
        \draw[-arcsq] (T) -- (V5);

        \draw[-] (V1) -- (V2);
        \draw[-arcsq] (V2) -- (V3);

        \draw[-arcsq] (V6) -- (V4);
        \draw[-arcsq] (V6) -- (V5);

        \draw[-arcsq] (V4) -- (V7);
        \draw[-arcsq] (V6) -- (V8);
        \draw[-arcsq] (V7) -- (V8);
    \end{tikzpicture}

    \caption{$\sigma$-MAG}
    \label{fig:feedback-mag}
\end{subfigure}
\hfill
% ==================== (c) sigma-PAG ====================
\begin{subfigure}[t]{0.32\linewidth}
    \centering
    \begin{tikzpicture}[x=1cm,y=1cm]
        % Nodes
        \node[obs]    (T)  at (1.50,2.00) {$T$};

        \node[obs] (V1) at (0.90,3.00) {$V_{1}$};
        \node[obs] (V2) at (0.30,2.00) {$V_{2}$};
        \node[obs] (V3) at (0.30,0.95) {$V_{3}$};

        \node[obs]    (V6) at (2.70,0.95) {$V_{6}$};
        \node[obs]    (V4) at (2.70,2.00) {$V_{4}$};

        \node[obs]    (V5) at (1.50,0.95) {$V_{5}$};

        \node[obs]    (V7) at (3.90,2.00) {$V_{7}$};
        \node[obs]    (V8) at (3.90,0.95) {$V_{8}$};

        % Edges
        \draw[-arcsq] (V1) -- (T);
        \draw[-arcsq] (V3) -- (T);

        \draw[arcsq-arcsq] (T) -- (V4);
        \draw[-arcsq] (T) -- (V5);

        \draw[circle-circle] (V1) -- (V2);
        \draw[circle-circle] (V2) -- (V3);

        \draw[circle-arcsq] (V6) -- (V4);
        \draw[circle-arcsq] (V6) -- (V5);

        \draw[-arcsq] (V4) -- (V7);
        \draw[-arcsq] (V6) -- (V8);
        \draw[-arcsq] (V7) -- (V8);
    \end{tikzpicture}

    \caption{$\sigma$-PAG}
    \label{fig:feedback-pag}
\end{subfigure}

\caption{
A directed graph with feedback and latent confounding, its corresponding
$\sigma$-MAG, and the $\sigma$-PAG representing its Markov equivalence class.
In (a), $L$ is latent, and $V_1\to V_2\to V_1$ forms a feedback loop.
}
\label{fig:feedback-example}
\vspace{-5mm}
\end{figure}
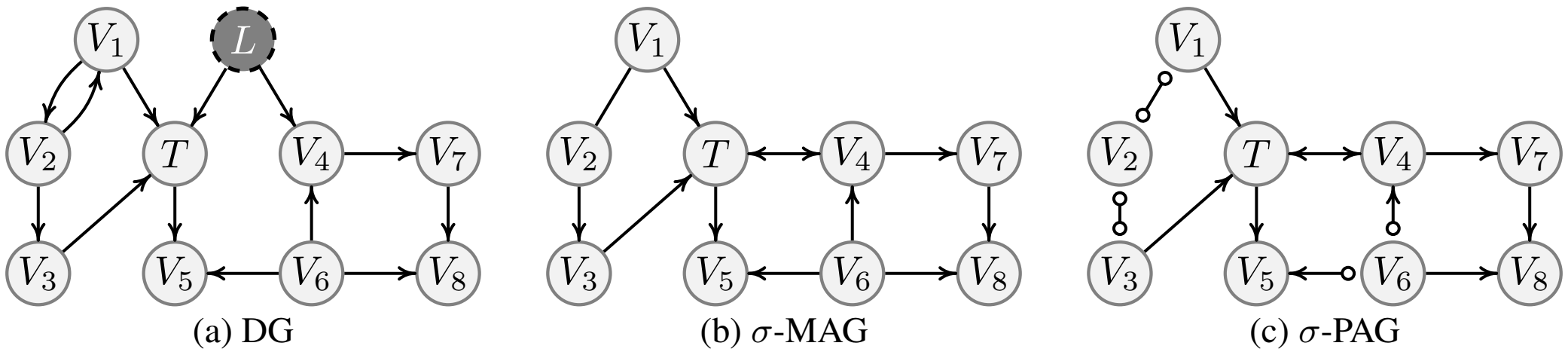

Acyclicity, however, can also be restrictive in practice. Feedback mechanisms naturally arise in biological
systems~\citep{benito2007transcriptional}, including gene regulatory
networks~\citep{rohbeck2024bicycle} and neural
systems~\citep{sanchez2019estimating}, as well as
economic~\citep{haavelmo1943statistical}, chemical, physical,
and control systems~\citep{mason1953feedback,mooij2020cycles}. For example, \citet{mooij2013cyclic} reconstructed a cellular
signaling network from flow cytometry data using cyclic causal
discovery, finding evidence of feedback loops. In such settings, imposing acyclicity may exclude important causal
relationships involved in feedback. Cyclic structural causal models (SCMs) provide a natural framework for representing such feedback systems~\citep{forre2017markov,bongers2021foundations}. Figure~\ref{fig:feedback-example} illustrates a setting in which both feedback and latent confounding are present. The variables $V_1$ and $V_2$ form a feedback loop $V_1\to V_2\to V_1$, while an unobserved variable $L$ affects both $T$ and $V_4$. Such systems violate both acyclicity and causal sufficiency and therefore fall outside the scope of conventional local causal discovery methods. For constraint-based causal discovery in cyclic systems, $\sigma$-separation provides an appropriate graphical criterion for characterizing conditional independencies (CIs)~\citep{forre2017markov,bongers2021foundations}. Building on this framework, \citet{mooij2020cycles} showed that FCI remains sound and complete for simple, $\sigma$-Markov, and $\sigma$-faithful structural causal models with cycles and latent confounding. We refer to FCI in this setting as $\sigma$-FCI. Although this result provides a principled solution for global constraint-based causal discovery, recovering the causal structure around a target variable still requires learning over the entire set of observed variables. This raises the question of whether the same target-specific structure can be learned locally in the presence of both cycles and latent variables.

To address these challenges, we study local constraint-based causal discovery in the simultaneous presence of directed cycles and latent variables. Our main contributions are summarized as follows:
\begin{itemize}[leftmargin=14pt,itemsep=2pt,topsep=0pt,parsep=0pt]

\item We provide graphical and identifiable characterizations of the Markov blanket in the presence of directed cycles and latent variables. Building on these characterizations, we establish a theoretical connection between the structure learned from the marginal distribution over the Markov-blanket region and the corresponding global causal structure.

\item Building on these theoretical results, we develop a local constraint-based causal discovery algorithm for systems with both directed cycles and latent variables. Under standard assumptions, we prove that the proposed method is sound and complete and recovers the same identifiable local causal structure around the target as global $\sigma$-FCI.

\item Experiments on random graphs and real-world structures show
that our method achieves structural accuracy comparable to or higher
than that of global methods while substantially reducing runtime and the number of CI tests.

\end{itemize}

\section{Related Work}
\label{sec:related-work}

We briefly review related work on global and local causal discovery, with a focus on constraint-based methods. Several surveys provide a broader overview of causal structure learning~\citep{spirtes2016causal,heinze2018causal,glymour2019review,yu2020causality,kitson2023survey,zanga2022survey}.

\textbf{Global causal discovery.}
Under causal sufficiency and acyclicity, the IC algorithm~\citep{verma1990equivalence} and the PC algorithm~\citep{spirtes1991PC} use conditional independence (CI) relations to recover the Markov equivalence class of the underlying DAG. When latent confounding is allowed, FCI~\citep{spirtes1995fci,zhang2008completeness} recovers a PAG representing the Markov equivalence class of the underlying maximal ancestral graph (MAG) and is sound and complete under standard assumptions. RFCI~\citep{colombo2012rfci}, FCI$^+$~\citep{claassen2013learning}, ICD~\citep{rohekar2021iterative}, and L-MARVEL~\citep{akbari2021recursive} improve the efficiency of constraint-based discovery in sparse or high-dimensional settings, while DiCoLa~\citep{li2026recursive,li2026divide} provides alternative strategies for learning the global causal structure. Despite their different computational and theoretical properties, these methods all aim to recover causal information over the full set of observed variables.
Directed cycles require a different treatment because standard $d$-separation is no longer sufficient to characterize conditional independence relations. Using $\sigma$-separation, \citet{mooij2020cycles} showed that FCI remains sound and complete for simple structural causal models in the presence of cycles and latent confounding. More recently, \citet{yao2025sigmamag} introduced $\sigma$-MAGs to represent causal structures with directed cycles and latent variables. These developments provide principled solutions for global causal discovery in cyclic systems, but still require learning over the entire observed variable set.

\textbf{Local causal discovery.}
Local causal discovery aims to recover causal relations around a target variable without reconstructing the entire causal graph. LCD~\citep{cooper1997simple} and its variants~\citep{silverstein2000scalable,mani2004causal,mani2006theoretical,versteeg2022local} infer causal relations from local graphical patterns such as Y-structures, but do not generally recover the complete causal structure surrounding a target. Other methods directly learn the neighborhood of a target by progressively identifying and orienting its parents, children, or Markov blanket. Representative methods include PCD-by-PCD~\citep{yin2008partial,zhou2010discover}, MB-by-MB~\citep{wang2014discovering}, CMB~\citep{gao2015local}, ELCS~\citep{yang2021towards}, PSL~\citep{ling2022psl}, and GraN-LCS~\citep{liang2023gradient}. These methods were developed primarily for acyclic, causally sufficient systems. Recent studies have relaxed these assumptions in different directions. The methods of \citet{xie2024local} and \citet{li2025local}, together with LatentLCD~\citep{ling2025local}, consider local causal discovery in the presence of latent variables, while~\citet{li2026locals} further consider selection bias. However, these methods still assume that the underlying causal structure is acyclic. In contrast, \citet{dai2024local} study local causal discovery with cycles. Their method is restricted to a linear non-Gaussian model and assumes the absence of latent confounding. Thus, existing local constraint-based methods do not accommodate both directed cycles and latent variables.

\section{Background}
\label{sec:backgrounds}

Throughout the paper, individual variables (or vertices) are denoted by uppercase letters, e.g., $X$, variable sets by bold uppercase letters, e.g., $\vars[X]$, and graphs by calligraphic letters. We write $\An(X,\mathcal G)$ and $\De(X,\mathcal G)$ for the ancestors and descendants of $X$ in $\mathcal G$, extending these operators to sets by union, and define $\Anplus(\vars[A],\mathcal G):=\vars[A]\cup\An(\vars[A],\mathcal G)$. The main definitions are given below; additional terminology and a notation summary appear in \cref{appendix:background,table:list-symbols}.

\begin{definition}[Directed graph]
\label{def:directed-graph}
A \emph{directed graph} (DG) is a graph
$\DG=(\vars,\e)$, where $\vars$ is the vertex set and $\e$ is
the set of directed edges. Directed cycles are allowed.
The vertex set is partitioned into observed variables $\vars[O]$
and latent variables $\vars[L]$, such that
$\vars=\vars[O]\mathbin{\dot\cup}\vars[L]$.
\end{definition}

For $X\in\vars$, the \emph{strongly connected component} (SCC)
of $X$, denoted by $\SCC(X,\DG)$, is the maximal set containing
$X$ such that every pair of vertices in the set is mutually reachable by directed paths.

\begin{definition}[$\sigma$-separation~\citep{forre2017markov,mooij2020cycles}]
\label{def:sigma-separation}
Let $\DG=(\vars,\e)$ be a DG, let $X,Y\in\vars$ be distinct,
and let
$\vars[Z]\subseteq\vars\setminus\{X,Y\}$.
A path $\pi$ between $X$ and $Y$ is
\emph{$\sigma$-blocked} by $\vars[Z]$ if at least one of the
following holds:
(i) $\pi$ contains a collider
    $V_i\notin\Anplus(\vars[Z],\DG)$; or
(ii) $\pi$ contains a non-collider $V_i\in\vars[Z]$
    with an outgoing edge along $\pi$ to a neighboring vertex
    $V_j\notin\SCC(V_i,\DG)$.
\end{definition}
The vertices $X$ and $Y$ are \emph{$\sigma$-separated} by
$\vars[Z]$ in $\DG$, denoted by
$X\sigsep Y\mid\vars[Z]$, if every path between $X$ and $Y$
is $\sigma$-blocked by $\vars[Z]$.
When $\DG$ is acyclic, every SCC is a singleton. Hence, every
conditioned non-collider satisfies condition~(ii), and
$\sigma$-separation reduces to standard $d$-separation
\citep{pearl2000causality}.

\begin{definition}[$\sigma$-MAG~\citep{yao2025sigmamag}]
\label{def:sigma-mag}
A \emph{$\sigma$-maximal ancestral graph} ($\sigma$-MAG)
$\sigmaMAG$ over $\vars[O]$ is a mixed graph with edge types
$\{\to,\leftarrow,\leftrightarrow,\mathrel{\--}\}$ satisfying:
\begin{enumerate}[
    label=(\roman*),
    leftmargin=2em,
    itemsep=1pt,
    topsep=1pt,
    parsep=0pt]

    \item between any two distinct vertices there is at most
    one edge, and no vertex is adjacent to itself;

    \item $\sigmaMAG$ is ancestral: if it contains an anterior
    path from $A$ to $B$, then it does not contain an edge
    $A\leftarrow\!\!*B$;

    \item $\sigmaMAG$ is $\sigma$-maximal:
    \begin{enumerate}[
        label=(\alph*),
        leftmargin=1.8em,
        itemsep=0pt,
        topsep=1pt,
        parsep=0pt]

        \item it is maximal: there is no inducing path between any two distinct non-adjacent vertices;

        \item it is $\sigma$-complete: if $\sigmaMAG$ contains
        $A*\!\to B\mathrel{\--}C$, then $A$ and $C$ are
        adjacent. Moreover, if
        $B\mathrel{\--}D$ is also present, then $C$ and $D$
        are adjacent.
    \end{enumerate}
\end{enumerate}
\end{definition}

Given an underlying DG $\DG$ over
$\vars=\vars[O]\mathbin{\dot\cup}\vars[L]$, the corresponding
$\sigma$-MAG $\sigmaMAG$ over $\vars[O]$ represents the
$\sigma$-separation and ancestral relations among the observed
variables induced by $\DG$. The corresponding $\sigma$-MAG
can be constructed from $\DG$ as follows:
\begin{enumerate}[
    label=(\roman*),
    leftmargin=2em,
    itemsep=1pt,
    topsep=1pt,
    parsep=0pt]

    \item for any distinct $X,Y\in\vars[O]$, $X$ and $Y$ are
    adjacent in $\sigmaMAG$ if and only if there is no
    $\vars[Z]\subseteq\vars[O]\setminus\{X,Y\}$ such that
    $X\sigsep Y\mid\vars[Z]$ in $\DG$;

    \item for every adjacent pair $X,Y$ in $\sigmaMAG$, the
    edge is oriented according to their ancestral relations in
    $\DG$:
    \[
    \begin{cases}
    X\to Y,
    & X\in\An(Y,\DG),\quad Y\notin\An(X,\DG),\\
    X\leftarrow Y,
    & X\notin\An(Y,\DG),\quad Y\in\An(X,\DG),\\
    X\leftrightarrow Y,
    & X\notin\An(Y,\DG),\quad Y\notin\An(X,\DG),\\
    X\mathrel{\--}Y,
    & X\in\An(Y,\DG),\quad Y\in\An(X,\DG).
    \end{cases}
    \]
\end{enumerate}

The first condition requires checking whether any subset of
the remaining observed variables $\sigma$-separates $X$ and $Y$.
The following characterization allows us to determine adjacency
without searching over all such subsets.

\begin{lemma}
\label{lemma:sigma-mag-adjacency}
Let $\DG$ be a DG over
$\vars=\vars[O]\mathbin{\dot\cup}\vars[L]$, and let
$\sigmaMAG$ be the corresponding $\sigma$-MAG over
$\vars[O]$. For any distinct $X,Y\in\vars[O]$, the following
are equivalent:
\begin{enumerate}[
    label=(\roman*),
    leftmargin=2em,
    itemsep=1pt,
    topsep=0pt,
    parsep=0pt]

    \item $X$ and $Y$ are adjacent in $\sigmaMAG$;

    \item $X$ and $Y$ are not $\sigma$-separated in $\DG$ by
    $
    \Anplus(\{X,Y\},\DG)
    \setminus
    \bigl(\vars[L]\cup\{X,Y\}\bigr).
    $
\end{enumerate}
\end{lemma}

Therefore, determining whether $X$ and $Y$ are adjacent in
$\sigmaMAG$ requires only a single $\sigma$-separation test,
rather than an exhaustive search over subsets of
$\vars[O]\setminus\{X,Y\}$. Consequently, the adjacency can
be determined in polynomial time.

\begin{definition}[$m$-separation in $\sigma$-MAGs~\citep{yao2025sigmamag}]
\label{def:m-separation-sigma-mag}
Let $\sigmaMAG$ be a $\sigma$-MAG, and let
$\vars[X]$, $\vars[Y]$, and $\vars[Z]$ be pairwise disjoint
vertex sets. A path
$\pi=\langle X,V_1,\ldots,V_n,Y\rangle$ is
\emph{$m$-open} given $\vars[Z]$ if
\begin{enumerate}[
    label=(\roman*),
    leftmargin=2em,
    itemsep=1pt,
    topsep=1pt,
    parsep=0pt]

    \item every non-collider on $\pi$ lies outside
    $\vars[Z]$;

    \item every collider on $\pi$ belongs to
    $\Anplus(\vars[Z],\sigmaMAG)$; and

    \item $\pi$ contains no subpath of the form
    $V_{k-1}*\!\to V_k\mathrel{\--}V_{k+1}$ or
    $V_{k-1}\mathrel{\--}V_k\leftarrow\!\!*V_{k+1}$.
\end{enumerate}

The sets $\vars[X]$ and $\vars[Y]$ are
\emph{$m$-separated} by $\vars[Z]$ in $\sigmaMAG$ if no
$m$-open path given $\vars[Z]$ connects a vertex in
$\vars[X]$ to a vertex in $\vars[Y]$.
\end{definition}

For ordinary MAGs, an arrowhead into an undirected edge is
prohibited by definition, so condition~(iii) is vacuous and
the criterion reduces to standard $m$-separation
\citep{richardson2002ancestral}.
Two $\sigma$-MAGs over the same vertex set are
\emph{$m$-Markov equivalent} if they entail the same
$m$-separation relations. We denote the $m$-Markov
equivalence class of $\sigmaMAG$ by $[\sigmaMAG]_m$.

\begin{definition}[$\sigma$-PAG]
\label{def:sigma-pag}
A \emph{$\sigma$-partial ancestral graph} ($\sigma$-PAG)
$\PAG$ represents an $m$-Markov equivalence class
$[\sigmaMAG]_m$ of $\sigma$-MAGs. It has the common skeleton
of all members of $[\sigmaMAG]_m$. At each edge, $\PAG$
contains a tail (`$-$') or an arrowhead (`$>$') if that mark is invariant
across $[\sigmaMAG]_m$; otherwise, the endpoint is represented
by a circle $\circ$. For convenience, we use an asterisk (*) to denote any possible mark ($\circ,>,\--$).
\end{definition}

\begin{remark}
\cref{def:sigma-pag} defines the global graphical representation
recoverable from observational data under the $\sigma$-Markov
and $\sigma$-faithfulness conditions. While
\citet{mooij2020cycles} established the soundness and
completeness of $\sigma$-FCI with respect to directed mixed graphs, in
\cref{appendix:fci-sigma-mag-soundness-completeness} we further
establish its soundness and completeness with respect to
$\sigma$-MAGs. In particular, $\sigma$-FCI recovers the
$\sigma$-PAG representing the $m$-Markov equivalence class of
the underlying $\sigma$-MAG.
\end{remark}

\textbf{Problem Formulation:}
We consider a simple SCM over
$\vars=\vars[O]\mathbin{\dot\cup}\vars[L]$
~\citep{bongers2021foundations,mooij2020cycles},
with an associated possibly cyclic causal DG $\DG$, where
$\vars[O]$ and $\vars[L]$ denote the observed and latent variables,
respectively.
Marginalizing $\vars[L]$ from $\DG$ yields a $\sigma$-MAG over
$\vars[O]$. Let $\PAG$ denote the $\sigma$-PAG representing its
$m$-Markov equivalence class.
Let $P_{\vars[O]}$ denote the observational distribution over
$\vars[O]$. Under the $\sigma$-Markov and $\sigma$-faithfulness
conditions, given $P_{\vars[O]}$ and a target $T\in\vars[O]$, our
goal is to recover the local structure of $T$ in $\PAG$, namely, all
adjacencies of $T$ together with the invariant endpoint marks on its
incident edges.

\section{Theoretical Foundations}
\label{sec:theoretical-foundations}

Learning the global causal structure from the full observational
distribution $P_{\vars[O]}$ can be computationally expensive,
especially when the number of observed variables is large.
A natural alternative is to identify a compact local region around
a target variable and perform causal structure learning only within
this region. In this work, we use the \emph{Markov blanket} (MB) as such
a local region.

In acyclic and causally sufficient systems, the MB of a
vertex in a directed acyclic graph (DAG) consists of its parents,
children, and the other parents of its children. When directed cycles and latent variables
are allowed, this characterization no longer applies. The following
lemma provides both a graphical characterization of the MB in a $\sigma$-MAG and an identifiable characterization from
the observational distribution.

\begin{lemma}[Markov blanket in a $\sigma$-MAG]
\label{lemma:sigma-mag-mb}
Let $\sigmaMAG$ be a $\sigma$-MAG over $\vars[O]$. Under the
$\sigma$-faithfulness condition, the Markov blanket of
$X\in\vars[O]$ is the set of vertices
$Y\in\vars[O]\setminus\{X\}$ that are connected to $X$ by a
collider path in $\sigmaMAG$, including paths of length one.
We denote this set by $\MB(X,\sigmaMAG)$.
Moreover, for any distinct $X,Y\in\vars[O]$,
\begin{equation}
\label{eq:mb-full-conditioning}
Y\in\MB(X,\sigmaMAG)
\quad\Longleftrightarrow\quad
X\nCI Y
\mid
\vars[O]\setminus\{X,Y\}
\text{ under } P_{\vars[O]}.
\end{equation}
\end{lemma}

As an illustration, consider the $\sigma$-MAG in
\cref{fig:feedback-mag}. The vertices connected to $T$ by collider
paths form
$\MB(T,\sigmaMAG)=\{V_1,V_3,V_4,V_5,V_6\}$, which $m$-separates
$T$ from all remaining observed vertices and is minimal with this
property.

\cref{lemma:sigma-mag-mb} further shows that the MB is identifiable
from $P_{\vars[O]}$ through CI information. In practice, methods such
as the TC algorithm~\citep{pellet2008using} can identify the MB with
a linear number of CI tests with respect to $|\vars[O]|$, without first learning
the global causal structure.
We therefore write $\MB(X)$ for $\MB(X,\sigmaMAG)$ and define
$\MBplus(X)=\MB(X)\cup\{X\}$ as the local region for subsequent
structure learning.

In the remainder of this section, we study which structural information learned from the
marginal distribution $P_{\MBplus(X)}$ is guaranteed to be consistent with global causal discovery.
Let $\LocalP[X]$ denote the local $\sigma$-PAG learned from $P_{\MBplus(X)}$.

\subsection{Local--Global Consistency}
\label{sec:local-global-consistency}

\begin{figure}[hpt!]
\centering
\captionsetup[subfigure]{font=small, skip=2pt}
\colorlet{Gray}{gray}
\begin{subfigure}[t]{0.24\linewidth}
    \centering
    \begin{tikzpicture}[x=0.78cm,y=0.78cm,
        iterationnode/.style={circle,draw=gray,fill=gray!10,
            line width=0.8pt,minimum size=4.8mm,inner sep=0pt,font=\small}]

        \node[iterationnode] (T) at (1.4,3.4) {$T$};
        \node[iterationnode] (V1) at (0.3,4.6) {$V_{1}$};
        \node[iterationnode] (V3) at (0,2.1) {$V_{3}$};
        \node[iterationnode] (V4) at (2.7,3.4) {$V_{4}$};
        \node[iterationnode] (V5) at (1.4,2.1) {$V_{5}$};
        \node[iterationnode] (V6) at (2.7,2.1) {$V_{6}$};
        \draw[arcsq-arcsq] (T) -- (V4);
        \draw[-arcsq] (T) -- (V5);
        \draw[circle-arcsq] (V6) -- (V4);
        \draw[circle-arcsq] (V6) -- (V5);
        \draw[circle-arcsq] (V1) -- (T);
        \draw[circle-arcsq] (V3) -- (T);
        \draw[circle-circle,red] (V1) -- (V3);
    \end{tikzpicture}
    \caption{$\LocalP[T]$}
    \label{fig:oracle-t-local}
\end{subfigure}\hfill
\begin{subfigure}[t]{0.24\linewidth}
    \centering
    \begin{tikzpicture}[x=0.78cm,y=0.78cm,
        iterationnode/.style={circle,draw=gray,fill=gray!10,
            line width=0.8pt,minimum size=4.8mm,inner sep=0pt,font=\small}]

        \node[iterationnode] (T) at (1.4,3.4) {$T$};
        \node[iterationnode] (V1) at (0.3,4.6) {$V_{1}$};

        \node[iterationnode] (V3) at (0,2.1) {$V_{3}$};
        \node[iterationnode] (V4) at (2.7,3.4) {$V_{4}$};
        \node[iterationnode] (V5) at (1.4,2.1) {$V_{5}$};
        \node[iterationnode] (V6) at (2.7,2.1) {$V_{6}$};
        \draw[arcsq-arcsq] (T) -- (V4);
        \draw[-arcsq] (T) -- (V5);
        \draw[circle-arcsq] (V6) -- (V4);
        \draw[circle-arcsq] (V6) -- (V5);
        \draw[circle-arcsq] (V1) -- (T);
        \draw[circle-arcsq] (V3) -- (T);
    \end{tikzpicture}
    \caption{$\widehat{\PAG}$ after learning $\LocalP[T]$}
    \label{fig:oracle-t-merged}
\end{subfigure}\hfill
\begin{subfigure}[t]{0.24\linewidth}
    \centering
    \begin{tikzpicture}[x=0.78cm,y=0.78cm,
        iterationnode/.style={circle,draw=gray,fill=gray!10,
            line width=0.8pt,minimum size=4.8mm,inner sep=0pt,font=\small}]

        \node[iterationnode] (T) at (1.4,3.4) {$T$};
        \node[iterationnode] (V1) at (0.3,4.6) {$V_{1}$};
        \node[iterationnode] (V2) at (0,3.4) {$V_{2}$};
        \node[iterationnode] (V3) at (0,2.1) {$V_{3}$};
        \node[iterationnode] (V4) at (2.7,3.4) {$V_{4}$};
        \node[iterationnode] (V6) at (2.7,2.1) {$V_{6}$};
        \draw[-arcsq] (V1) -- (T);
        \draw[-arcsq] (V3) -- (T);
        \draw[arcsq-arcsq] (T) -- (V4);
        \draw[circle-arcsq] (V6) -- (V4);
        \draw[circle-circle] (V1) -- (V2);
        \draw[circle-circle,red] (V2) -- (V3);
    \end{tikzpicture}
    \caption{$\LocalP[V_1]$}
    \label{fig:oracle-v1-local}
\end{subfigure}\hfill
\begin{subfigure}[t]{0.24\linewidth}
    \centering
    \begin{tikzpicture}[x=0.78cm,y=0.78cm,
        iterationnode/.style={circle,draw=gray,fill=gray!10,
            line width=0.8pt,minimum size=4.8mm,inner sep=0pt,font=\small}]

        \node[iterationnode] (T) at (1.4,3.4) {$T$};
        \node[iterationnode] (V1) at (0.3,4.6) {$V_{1}$};
        \node[iterationnode] (V2) at (0,3.4) {$V_{2}$};
        \node[iterationnode] (V3) at (0,2.1) {$V_{3}$};
        \node[iterationnode] (V4) at (2.7,3.4) {$V_{4}$};
        \node[iterationnode] (V5) at (1.4,2.1) {$V_{5}$};
        \node[iterationnode] (V6) at (2.7,2.1) {$V_{6}$};
        \draw[arcsq-arcsq] (T) -- (V4);
        \draw[-arcsq] (T) -- (V5);
        \draw[circle-arcsq] (V6) -- (V4);
        \draw[circle-arcsq] (V6) -- (V5);
        \draw[-arcsq] (V1) -- (T);
        \draw[-arcsq] (V3) -- (T);
        \draw[circle-circle] (V1) -- (V2);
    \end{tikzpicture}
    \caption{$\widehat{\PAG}$ after learning $\LocalP[V_1]$}
    \label{fig:oracle-v1-merged}
\end{subfigure}
\caption{
Illustration of the sequential learning process in
\cref{example:completed-algorithm} for recovering the
target-specific structure around $T$.
The underlying causal DG and the corresponding ground-truth
$\sigma$-PAG are shown in
\cref{fig:feedback-dg,fig:feedback-pag}, respectively.
Red edges indicate locally learned structures that are not
guaranteed to be consistent with the global $\sigma$-PAG.
}
\label{fig:oracle-t-iterations}
\end{figure}
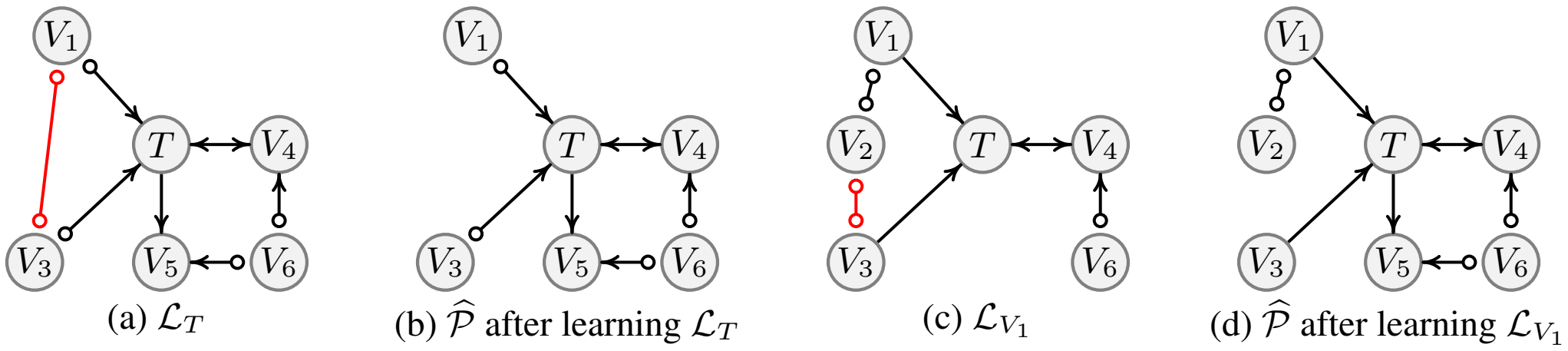

We first establish a localization property of $m$-separation
in $\sigma$-MAGs. This property is the key to relating causal
structure learning over $\MBplus(X)$ to global structure
learning over $\vars[O]$.

\begin{lemma}
\label{lemma:mb-local-separation}
Given a $\sigma$-MAG $\sigmaMAG$ over $\vars[O]$, for any
distinct $X,Y\in\vars[O]$, the following statements are
equivalent:
\begin{enumerate}[
    leftmargin=18pt,
    itemsep=0pt,
    topsep=0pt,
    parsep=0pt,
    label=(\roman*)]

    \item there exists
    $\vars[Z]\subseteq\vars[O]\setminus\{X,Y\}$ that
    $m$-separates $X$ and $Y$ in $\sigmaMAG$;

    \item there exists
    $\vars[Z]'\subseteq\MBplus(X,\sigmaMAG)\setminus\{X,Y\}$ that
    $m$-separates $X$ and $Y$ in $\sigmaMAG$.
\end{enumerate}
\end{lemma}

\cref{lemma:mb-local-separation} states that whenever $X$ and
$Y$ can be $m$-separated using variables from the full observed
set, they can also be $m$-separated using only variables in the
local region $\MBplus(X)$. Equivalently, if $X$ and $Y$ remain
$m$-connected given every subset of
$\MBplus(X)\setminus\{X,Y\}$, then they remain $m$-connected
given every subset of $\vars[O]\setminus\{X,Y\}$.

\cref{lemma:mb-local-separation} above immediately
yields consistency of adjacencies incident to the target variable.

\begin{theorem}
\label{thm:localP-adjacencies}
Let $\PAG$ be the global $\sigma$-PAG over $\vars[O]$,
let $X\in\vars[O]$, and let $\LocalP[X]$ be the local
$\sigma$-PAG learned from $P_{\MBplus(X)}$. Then, for any
$Y\in\vars[O]\setminus\{X\}$, $Y$ is adjacent to $X$ in
$\LocalP[X]$ if and only if $Y$ is adjacent to $X$ in $\PAG$.
\end{theorem}

Thus, \cref{thm:localP-adjacencies} guarantees that restricting
structure learning to the marginal distribution over
$\MBplus(X)$ neither introduces nor removes adjacencies
incident to $X$ relative to global structure learning.

\begin{example}
\label{example:localP-adjacencies}

Consider the locally learned structure $\LocalP[T]$ over
$P_{\MBplus(T)}$, shown in \cref{fig:oracle-t-local}, and the
global $\sigma$-PAG $\PAG$, shown in
\cref{fig:feedback-pag}. By
\cref{thm:localP-adjacencies}, the adjacencies between $T$
and $\{V_1,V_3,V_4,V_5\}$ in $\LocalP[T]$ coincide with
those in $\PAG$. Likewise, every variable in
$\vars[O]\setminus\{T,V_1,V_3,V_4,V_5\}$ is non-adjacent to
$T$ in $\PAG$.

\end{example}

Beyond adjacencies, the local region also preserves certain
orientation information. We first consider uncovered collider
paths originating from $X$.

\begin{theorem}
\label{thm:mb-local-uncover-collider-path}
Let $\PAG$ be the global $\sigma$-PAG over $\vars[O]$,
let $X\in\vars[O]$, and let $\LocalP[X]$ be the local
$\sigma$-PAG learned from $P_{\MBplus(X)}$. For any distinct vertices
$V_1,\ldots,V_k,Y\in\MB(X)$ with $k\geq 1$, an uncovered
collider path
$X*\!\to V_1\leftrightarrow\cdots
\leftrightarrow V_k\leftarrow\!\!*Y$
is present in $\LocalP[X]$ if and only if the same uncovered
collider path is present in the global $\sigma$-PAG $\PAG$.
\end{theorem}

\cref{thm:mb-local-uncover-collider-path} shows that uncovered
collider paths identified from the marginal distribution over
$\MBplus(X)$ are neither spurious nor missing relative to the
global $\sigma$-PAG. In particular, this result
provides a local--global correspondence for a class of
orientation information that plays a central role in
constraint-based causal discovery.

\begin{example}
\label{example:mb-local-uncover-collider-path}

Consider the locally learned structure $\LocalP[V_1]$ over
$P_{\MBplus(V_1)}$, shown in \cref{fig:oracle-v1-local}, and
the global $\sigma$-PAG $\PAG$, shown in
\cref{fig:feedback-pag}. By
\cref{thm:mb-local-uncover-collider-path}, the uncovered
collider paths originating at $V_1$,
$V_1 *\!\!\rightarrow T \leftrightarrow V_4
\leftarrow\!\!* V_6$ and
$V_1 *\!\!\rightarrow T \leftarrow\!\!* V_3$, identified
in $\LocalP[V_1]$ are also present in $\PAG$.
Conversely, these are the only uncovered collider paths
originating at $V_1$ in $\PAG$.

\end{example}

We next establish a more general soundness result for definite
endpoint marks on edges in the locally learned structure.

\begin{theorem}
\label{thm:mb-local-sound-info}

Let $\PAG$ be the global $\sigma$-PAG over $\vars[O]$,
let $X\in\vars[O]$, and let $\LocalP[X]$ be the local
$\sigma$-PAG learned from $P_{\MBplus(X)}$.
For any adjacent pair $A,B\in\MBplus(X)$ in $\LocalP[X]$, if the edge
between $A$ and $B$ is also present in $\PAG$, then every
definite endpoint mark (i.e., a tail or an arrowhead) on
this edge in $\LocalP[X]$ is also present at the corresponding
endpoint in $\PAG$.

\end{theorem}

Combining \cref{thm:localP-adjacencies} and
\cref{thm:mb-local-sound-info}, we conclude that every definite endpoint mark
learned locally on an edge incident to $X$ is sound with
respect to the global $\sigma$-PAG.
Likewise, combining
\cref{thm:mb-local-uncover-collider-path} and
\cref{thm:mb-local-sound-info}, we conclude that every definite endpoint mark
learned locally on an uncovered collider path originating at
$X$ is sound with respect to the global $\sigma$-PAG.

\begin{example}
\label{example:mb-local-sound-info}

Consider the locally learned structure $\LocalP[V_1]$ over
$P_{\MBplus(V_1)}$, shown in \cref{fig:oracle-v1-local}, and
the global $\sigma$-PAG $\PAG$, shown in
\cref{fig:feedback-pag}. In $\LocalP[V_1]$, consider the
V-structure $V_1\rightarrow T\leftarrow V_3$.
By \cref{thm:localP-adjacencies}, the adjacency between
$V_1$ and $T$ agrees with that in $\PAG$. Moreover, by
\cref{thm:mb-local-uncover-collider-path}, the uncovered
collider $V_1 *\!\!\rightarrow T \leftarrow\!\!* V_3$ is
also present in $\PAG$, which in particular guarantees the
adjacency between $T$ and $V_3$ and the collider at $T$.
Finally, by \cref{thm:mb-local-sound-info}, the tails at
$V_1$ and $V_3$ are also globally valid.
Therefore, the entire V-structure
$V_1\rightarrow T\leftarrow V_3$ identified in
$\LocalP[V_1]$ is consistent with the global
$\sigma$-PAG $\PAG$.

\end{example}

A direct consequence of \cref{thm:mb-local-sound-info} is that unshielded colliders centered at
the target variable are also globally valid.

\begin{corollary}
\label{cor:mb-local-collider-at-x}
Let $\PAG$ be the global $\sigma$-PAG over $\vars[O]$,
let $X\in\vars[O]$, and let $\LocalP[X]$ be the local
$\sigma$-PAG learned from $P_{\MBplus(X)}$. Let $A,B\in\MB(X)$ be distinct vertices. If
$A*\!\to X\leftarrow\!\!*B$ is an unshielded collider in
$\LocalP[X]$, then it is also an unshielded collider in
$\PAG$.
\end{corollary}

\subsection{Limitations of a Single Markov-Blanket Region}
\label{sec:limitations-single-mb}

The above results establish a strong local--global
correspondence within a single MB region.
In particular, learning from $P_{\MBplus(X)}$ exactly
recovers all adjacencies incident to $X$, preserves
uncovered collider paths originating at $X$, and yields
only globally valid definite endpoint marks on edges that
are also present in the global $\sigma$-PAG.
Thus, a substantial amount of global causal information can
be reliably recovered without learning the full structure.

However, a single MB region may not contain
complete information to identify all invariant endpoint marks relevant to the target. In particular, some
orientations in the global $\sigma$-PAG may depend on
structural information involving variables outside
$\MBplus(X)$ and therefore cannot be determined from
$P_{\MBplus(X)}$ alone. The following example illustrates
this limitation.

\begin{example}
\label{example:single-mb-limitation}

Consider the locally learned structure $\LocalP[T]$ over
$P_{\MBplus(T)}$, shown in \cref{fig:oracle-t-local}, and
the global $\sigma$-PAG $\PAG$, shown in
\cref{fig:feedback-pag}. In $\LocalP[T]$, $V_1$ and $V_3$
are adjacent, whereas they are non-adjacent in $\PAG$.
This discrepancy arises because the separating variable
$V_2$ lies outside $\MBplus(T)$ and is therefore unavailable
when learning from $P_{\MBplus(T)}$ alone.
Consequently, the local structure cannot exploit this
non-adjacency information, leaving the endpoints at $V_1$
and $V_3$ on the edges incident to $T$ unoriented.
In contrast, these endpoints are definite tails in the
global $\sigma$-PAG.
\end{example}

This example shows that, although a single MB
region provides reliable structural information, it may not
be complete for target-specific discovery.
Recovering the complete target-specific structure may therefore require incorporating additional structural information beyond a single local region.

\section{Algorithm}
\label{sec:algorithm}

Building on the local--global consistency results in
\cref{sec:theoretical-foundations}, we develop \method, a
local causal discovery algorithm for recovering the
target-specific structure identifiable by global causal
discovery in the presence of latent variables and directed
cycles. The procedure is summarized in
\cref{alg:main-alg}.

\begin{algorithm}[hpt]
\caption{\textbf{Lo}cal Causal Discovery in the Presence of
\textbf{C}ycles and \textbf{L}atent Variables (\method)}
\label{alg:main-alg}

\begin{algorithmic}[1]

\REQUIRE Target variable $T$, observed distribution
$P_{\vars[O]}$
\ENSURE Learned target-specific causal structure
$\widehat{\PAG}$

\STATE Initialize
$\widehat{\PAG}\leftarrow\varnothing$,
$\Sepsets\leftarrow\varnothing$,
$\mathrm{Next}\leftarrow\{T\}$, and
$\mathrm{Done}\leftarrow\varnothing$

\REPEAT
    \STATE $X$ $\leftarrow$ the first variable in $\mathrm{Next}$.

    \STATE $\MBplus(X)\leftarrow
    \textsc{MBLearn}(X,P_{\vars[O]},\vars[O])$

    \STATE $(\LocalP[X],\Sepsets_X)\leftarrow
    \textsc{LocalLearn}(P_{\MBplus(X)})$

    \STATE $\Sepsets\leftarrow
    \Sepsets\cup\Sepsets_X$

    \STATE Update $\widehat{\PAG}$ using $\LocalP[X]$
    according to
    \cref{thm:localP-adjacencies,thm:mb-local-uncover-collider-path,thm:mb-local-sound-info}

    \STATE $\widehat{\PAG}\leftarrow
    \textsc{OrientPAG}(\widehat{\PAG},\Sepsets)$

    \STATE $\mathrm{Done}\leftarrow
    \mathrm{Done}\cup\{X\}$

    \STATE $\mathrm{Next}\leftarrow
    \bigl\{
    V\in\vars(\widehat{\PAG})\setminus\mathrm{Done}:
    V\text{ has a potentially anterior path to }T
    \text{ in }\widehat{\PAG}
    \bigr\}$

\UNTIL{all endpoint marks incident to $T$ are determined
or $\mathrm{Next}=\varnothing$}

\STATE \textbf{return} $\widehat{\PAG}$

\end{algorithmic}
\end{algorithm}

The algorithm maintains an accumulated partial graph
$\widehat{\PAG}$, a collection of separating sets
$\Sepsets$, a set $\mathrm{Next}$ of variables to be
processed, and a set $\mathrm{Done}$ of processed variables.
For each selected variable $X$, \textsc{MBLearn}~\citep{pellet2008using} identifies
its MB region $\MBplus(X)$, and
\textsc{LocalLearn} applies a constraint-based causal
discovery procedure~\citep{spirtes1995fci,zhang2008completeness} to $P_{\MBplus(X)}$ to obtain
$\LocalP[X]$ and the corresponding separating sets.
Only the structural information guaranteed to be globally
valid by
\cref{thm:localP-adjacencies,thm:mb-local-uncover-collider-path,thm:mb-local-sound-info}
is incorporated into $\widehat{\PAG}$.
The accumulated separating sets are then used to further
orient the graph. 

As discussed in
\cref{sec:limitations-single-mb}, a single MB
region may not contain complete information to determine
all invariant endpoint marks incident to the target.
Therefore, \method continues to explore unprocessed
variables that remain potentially anterior to $T$ in the
current graph, until the target-specific structure is
determined or no such variable remains. 

\begin{example}
\label{example:completed-algorithm}

We illustrate \method using \cref{fig:oracle-t-iterations}.
Let $T$ be the target variable, and let the global
$\sigma$-PAG be shown in \cref{fig:feedback-pag}.
Initially, $\mathrm{Next}=\{T\}$,
$\mathrm{Done}=\varnothing$, and
$\widehat{\PAG}=\varnothing$.

\begin{itemize}[
    leftmargin=14pt,
    itemsep=0pt,
    topsep=0pt,
    parsep=0pt
]
    \item \textbf{Processing $T$.}
    The algorithm first identifies
    $\MBplus(T)=\{V_1,V_3,V_4,V_5,V_6,T\}$ and learns
    $\LocalP[T]$ from $P_{\MBplus(T)}$, as shown in
    \cref{fig:oracle-t-local}. The globally valid local
    information is incorporated into $\widehat{\PAG}$,
    yielding \cref{fig:oracle-t-merged}. The candidate set
    is then updated to $\mathrm{Next}=\{V_1,V_3\}$.

    \item \textbf{Processing $V_1$.}
    The algorithm next identifies
    $\MBplus(V_1)=\{V_1,V_2,V_3,V_4,V_6,T\}$ and learns
    $\LocalP[V_1]$ from $P_{\MBplus(V_1)}$, as shown in
    \cref{fig:oracle-v1-local}. The algorithm incorporates the new information
    and applies the orientation rules, yielding the graph shown in
    \cref{fig:oracle-v1-merged}. At this point, all endpoint
    marks incident to $T$ are determined as
    $V_1\rightarrow T$, $V_3\rightarrow T$,
    $T\rightarrow V_5$, and $T\leftrightarrow V_4$.
\end{itemize}
The algorithm therefore terminates and returns the learned
target-specific structure around $T$.
\end{example}

\begin{theorem}[Soundness and completeness of \method]
\label{thm:method-sound-complete}

Assume that $P_{\vars[O]}$ satisfies the $\sigma$-Markov and
$\sigma$-faithfulness conditions with respect to the
underlying causal DG. Let $\PAG$ be the global
$\sigma$-PAG over $\vars[O]$. Then \method exactly recovers
the adjacencies incident to the target $T$, together with all
invariant endpoint marks on these edges encoded by $\PAG$.

\end{theorem}

\paragraph{Complexity Analysis.}
Let $|\vars[O]|$ denote the number of observed variables, let
$r$ denote the number of local structures learned by
\method, and let
$b=\max_{X\in\mathrm{Done}}|\MBplus(X)|$
denote the maximum local search-space size encountered during
the procedure. The computational cost mainly consists of MB
discovery and local causal structure learning.
 With an MB learner such as TC~\citep{pellet2008using},
identifying the MBs of the $r$ processed variables costs
$\mathcal{O}(r|\vars[O]|)$. If a constraint-based method such
as $\sigma$-FCI~\citep{mooij2020cycles} is used as the local learner,
the total cost of the $r$ local subproblems is
$\mathcal{O}\!\left(rL(b)\right)$, where $L(\cdot)$ denotes
the complexity of the local learner as a function of the
local search-space size.
Therefore, the overall complexity of \method is bounded by
$\mathcal{O}\!\left(
r\left(|\vars[O]|+L(b)\right)
\right).$
Small MBs are common in many applications and have long motivated
local causal discovery~\citep{margaritis1999bayesian,tsamardinos2003time,aliferis2003hiton,aliferis2010local,pena2007towards}.
When $b\ll|\vars[O]|$, \method can thus reduce the computational
cost of discovery relative to global methods.

\section{Experiments}

\textbf{Baselines.}
We compare \method with two representative global causal
discovery methods and four local causal discovery methods.
For global discovery, we consider $\sigma$-FCI~\citep{mooij2020cycles},
which extends FCI to settings with directed cycles and latent
confounding, and the recent L-MARVEL~\citep{akbari2021recursive}
method.\footnote{L-MARVEL was developed for acyclic systems. However, since it follows an FCI-style
constraint-based framework, and FCI remains sound and complete
under $\sigma$-separation in the presence of directed
cycles~\citep{mooij2020cycles}, L-MARVEL may also retain
similar properties in the cyclic setting.}
For local discovery, we compare \method with
MB-by-MB~\citep{wang2014discovering},
CMB~\citep{gao2015local}, and two recent methods that accommodate latent variables, MMB-by-MMB~\citep{xie2024local} and LatentLCD~\citep{ling2025local}. 

\textbf{Experimental setup and metrics.}
Following prior work~\citep{akbari2021recursive,mooij2020cycles,garcez2026data},
we parameterize the underlying cyclic causal structures as linear
Gaussian simple structural causal models~\citep{bongers2021foundations}. Causal coefficients are sampled uniformly from $\pm(0.5, 1)$, and all noise terms are independently drawn from a standard Gaussian distribution.
We evaluate all methods in terms of target-specific structural accuracy and computational efficiency. Structural accuracy is evaluated only on the edge marks incident to the target $T$, using mark-level \emph{Precision}, \emph{Recall}, \emph{F1},
and \emph{Local-SHD}. For efficiency, we report runtime and the number of conditional independence (CI) tests, with lower values indicating better efficiency. We report the mean $\pm$ one
standard deviation across repetitions. Detailed definitions of the evaluation metrics are provided in
\cref{app:supplementary-evaluation-metrics}.

\textbf{Appendix roadmap.} For readability, the main text
reports only the core comparisons. The appendix extends the
evaluation to linear non-Gaussian and nonlinear feedback models
(\cref{app:non-gaussian,app:nonlinear}). It also examines sensitivity
to the number of latent variables, $\sigma$-faithfulness violations,
and errors in MB estimation
(\cref{app:latent-sensitivity,app:faithfulness-sensitivity,app:mb-errors}).
Finally, we compare \method with global $\sigma$-FCI for targets
with large MBs (\cref{app:large-mb}).

\subsection{Random Structures}
\label{sec:main-random-structures}
We generate random directed cyclic causal structures using a
fixed-edge variant of the Erd\H{o}s--R\'enyi (ER)
model~\citep{erd6s1960evolution}. We vary the graph
dimension as $d\in\{50,100,150,500\}$. For $d=50$, we enforce
four directed cycles of length $3$ and randomly designate $4$
variables as latent; for $d=100$, we enforce five directed
cycles of length $4$ and designate $5$ variables as latent;
and for $d=150$, we enforce six directed cycles of length $5$
and designate $6$ variables as latent; for $d=500$, we enforce eight directed cycles of length $5$ and designate $25$ variables as latent.
Across all settings, the resulting ground-truth
$\sigma$-PAGs have an average degree between $3.0$ and $3.5$.
All reported results are averaged over $20$ independently
generated datasets for each setting. Target variables are selected from vertices with relatively
large neighborhoods, excluding those on enforced directed
cycles to mitigate potential local violations of
$\sigma$-faithfulness under linear Gaussian
models~\citep{mooij2020cycles,bongers2021foundations}.
For targets on enforced directed cycles, we further
compare \method with global $\sigma$-FCI using both a
$\sigma$-separation oracle (\cref{app:cycle-targets}) and
finite-sample tests under linear Gaussian models
(\cref{app:cycle-targets-finite}).

\begin{figure}[hpt!]
       \centering

    \begin{subfigure}{1.0\linewidth}
        \centering
        \includegraphics[width=\linewidth]{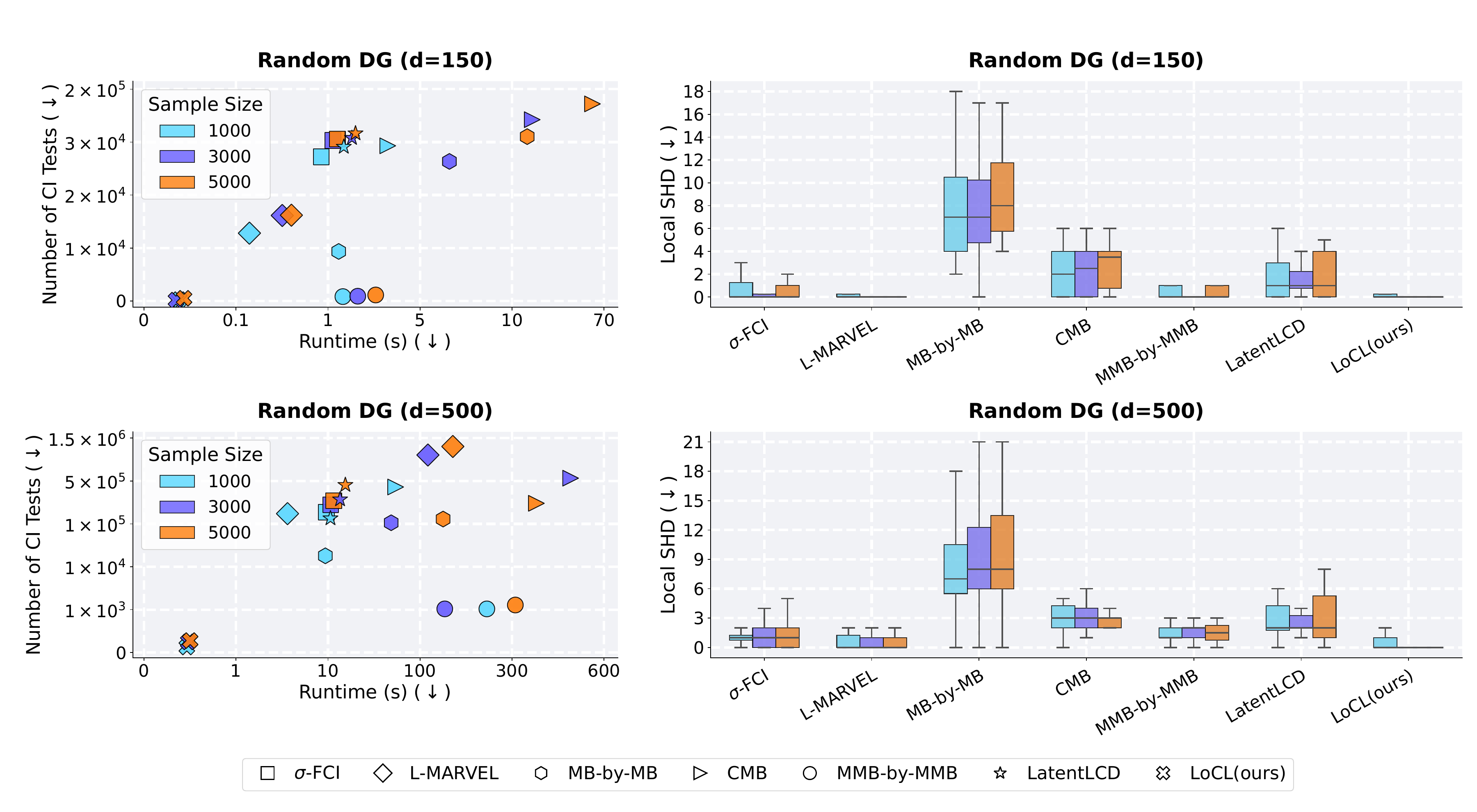}
        \label{fig:150-500-main}
    \end{subfigure}
    \vspace{-10mm}
    \caption{Results on random directed cyclic graphs with
$d=150$ (top row) and $d=500$ (bottom row) across sample sizes.
 Lower values are better for all three
metrics ($\downarrow$).}
    \label{fig:main-random-result}
\end{figure}

\cref{fig:main-random-result} reports Local SHD,
runtime, and the number of CI
tests for $d=150$ and $d=500$ across sample sizes, with detailed results for all graph sizes provided in \cref{app:random-results}.
The results show that \method outperforms the baselines
on nearly all metrics across graph sizes and sample sizes.
As expected, it requires substantially fewer CI tests than
the global methods $\sigma$-FCI and L-MARVEL.
The local methods perform
less well, suggesting limitations in handling latent
confounding and directed cycles simultaneously.

\subsection{DREAM4 Gene Regulatory Network Benchmark}
We further evaluate the compared methods on a biologically
grounded gene regulatory network from the DREAM4 In Silico
Network Challenge~\citep{schaffter2011genenetweaver}.
The network contains 100 vertices and 176 directed edges,
with four nontrivial strongly connected components of sizes
4, 3, 2, and 2.
We use a sample size of $1{,}000$.
In each repetition, we randomly designate 5 vertices as
latent and select one observed vertex as the target.
Results are averaged over 20 independent repetitions.

\begin{table}[hpt!]
\centering
\caption{Results on the DREAM4 gene regulatory network.
}
\label{tab:dream4-real-world}
\small
\setlength{\tabcolsep}{3.5pt}
\renewcommand{\arraystretch}{1.10}
\resizebox{\linewidth}{!}{%
\begin{tabular}{@{}lcccccc@{}}
\toprule
& \multicolumn{4}{c}{Structural Accuracy}
 & \multicolumn{2}{c}{Efficiency} \\
\cmidrule(lr){2-5}\cmidrule(l){6-7}
Method & Precision $\uparrow$ & Recall $\uparrow$ & F1 $\uparrow$
& Local SHD $\downarrow$ & Runtime (s) $\downarrow$ & CI tests ($\times 10^3$) $\downarrow$ \\
\midrule
$\sigma$-FCI & $0.25 \pm 0.24$ & $0.23 \pm 0.23$ & $0.23 \pm 0.23$ & $3.30 \pm 1.26$ & $108.68 \pm 164.32$ & $2560 \pm 4510$ \\
L-MARVEL & $0.39 \pm 0.30$ & $0.39 \pm 0.27$ & $0.38 \pm 0.27$ & $\mathbf{2.65 \pm 1.09}$ & $0.26 \pm 0.32$ & $7.73 \pm 5.37$ \\
MB-by-MB & $0.03 \pm 0.05$ & $0.15 \pm 0.24$ & $0.05 \pm 0.08$ & $13.90 \pm 5.41$ & $7.17 \pm 4.76$ & $63.4 \pm 48.9$ \\
CMB & $0.27 \pm 0.23$ & $0.30 \pm 0.24$ & $0.28 \pm 0.23$ & $4.20 \pm 3.16$ & $86.98 \pm 119.42$ & $821 \pm 1250$ \\
MMB-by-MMB & $0.30 \pm 0.23$ & $0.30 \pm 0.23$ & $0.30 \pm 0.23$ & $2.80 \pm 0.92$ & $0.69 \pm 0.38$ & $5.08 \pm 4.85$ \\
LatentLCD & $0.29 \pm 0.29$ & $0.29 \pm 0.28$ & $0.28 \pm 0.29$ & $3.45 \pm 2.31$ & $1.35 \pm 1.10$ & $35.3 \pm 38.1$ \\
\midrule
\textbf{LoCL (ours)} & $\mathbf{0.59 \pm 0.31}$ & $\mathbf{0.47 \pm 0.11}$ & $\mathbf{0.50 \pm 0.16}$ & $\underline{2.70 \pm 1.63}$ & $\mathbf{0.11 \pm 0.14}$ & $\mathbf{4.21 \pm 3.40}$ \\
\bottomrule
\end{tabular}%
}
\par\smallskip
\begin{minipage}{0.98\textwidth}
\footnotesize
Note: $\uparrow$/$\downarrow$ indicates that higher/lower
values are better. Bold marks the best mean in each column;
the underlined entry marks the second-best mean Local SHD.
CI counts are reported in thousands.
\end{minipage}
\vspace{-5mm}
\end{table}

As shown in \cref{tab:dream4-real-world}, \method achieves
the highest mean precision, recall, and F1, and the
second-lowest mean Local SHD, indicating strong
target-specific structural recovery.
It also achieves the lowest mean runtime and CI test count,
extending the efficiency gains observed on random structures
to this real biological system.
We provide visual comparisons between the recovered local causal
structures and the ground truth in \cref{app:dream4-structures}.
Despite these relative gains, absolute recovery accuracy on DREAM4
remains limited, possibly reflecting the complexity of this biologically
grounded network~\citep{schaffter2011genenetweaver}.
Improving structural recovery in such challenging settings remains
an important direction for future research~\citep{marbach2012wisdom}.

\subsection{Acyclic Benchmark: ANDES}
\label{sec:andes}

We further evaluated \method in an acyclic setting using the ANDES
network from the \emph{bnlearn} repository.\footnote{\url{https://www.bnlearn.com}}
The network contains 223 nodes and 338 directed edges.
In each repetition, we randomly selected 8 variables as latent variables, selected one observed vertex as the target, and drew $1{,}000$ samples.
Results are averaged over 20 independent repetitions.

As shown in \cref{tab:andes}, \method achieved the best reported
mean on every evaluation metric. Compared with the recent global method L-MARVEL and the local methods MMB-by-MMB and LatentLCD, all of which accommodate latent variables but not cycles, \method performs competitively in structural accuracy while offering superior computational efficiency.
These results further support the applicability of \method to acyclic networks with latent variables.

\begin{table}[htbp]
\centering
\caption{Results on the acyclic ANDES network.}
\label{tab:andes}
\small
\setlength{\tabcolsep}{3.5pt}
\renewcommand{\arraystretch}{1.10}
\resizebox{\linewidth}{!}{%
\begin{tabular}{@{}lcccccc@{}}
\toprule
& \multicolumn{4}{c}{Structural Accuracy} & \multicolumn{2}{c}{Efficiency} \\
\cmidrule(lr){2-5}\cmidrule(l){6-7}
Method & Precision $\uparrow$ & Recall $\uparrow$ & F1 $\uparrow$ & Local SHD $\downarrow$ & Runtime (s) $\downarrow$ & CI tests ($\times 10^3$) $\downarrow$ \\
\midrule
FCI & $0.86 \pm 0.24$ & $0.85 \pm 0.23$ & $0.85 \pm 0.23$ & $1.05 \pm 1.47$ & $3.38 \pm 0.36$ & $108.21 \pm 11.87$ \\
L-MARVEL & $0.89 \pm 0.19$ & $0.85 \pm 0.24$ & $0.86 \pm 0.22$ & $1.00 \pm 1.72$ & $4.22 \pm 3.84$ & $84.25 \pm 61.93$ \\
MB-by-MB & $0.28 \pm 0.11$ & $0.67 \pm 0.15$ & $0.38 \pm 0.11$ & $12.00 \pm 5.18$ & $11.80 \pm 15.43$ & $88.55 \pm 133.11$ \\
CMB & $0.66 \pm 0.20$ & $0.65 \pm 0.21$ & $0.65 \pm 0.21$ & $2.40 \pm 1.73$ & $280.48 \pm 742.35$ & $2728.87 \pm 7519.50$ \\
MMB-by-MMB & $0.88 \pm 0.18$ & $0.85 \pm 0.21$ & $0.86 \pm 0.19$ & $0.90 \pm 1.25$ & $4.81 \pm 2.96$ & $0.53 \pm 0.77$ \\
LatentLCD & $0.73 \pm 0.21$ & $0.74 \pm 0.18$ & $0.73 \pm 0.19$ & $2.10 \pm 2.00$ & $3.67 \pm 5.66$ & $133.39 \pm 265.09$ \\
\midrule
\textbf{LoCL (ours)} & $\mathbf{0.90 \pm 0.23}$ & $\mathbf{0.87 \pm 0.24}$ & $\mathbf{0.88 \pm 0.23}$ & $\mathbf{0.80 \pm 1.51}$ & $\mathbf{0.31 \pm 0.29}$ & $\mathbf{0.12 \pm 0.08}$ \\
\bottomrule
\end{tabular}}
\par\smallskip
\begin{minipage}{\linewidth}
\footnotesize
Note: $\uparrow$/$\downarrow$ indicates that higher/lower
values are better. Bold marks the best mean in each column;
CI counts are reported in thousands.
\end{minipage}
\end{table}

\FloatBarrier

\section{Discussion and Conclusion}

We proposed \method for local causal discovery with latent
variables and directed cycles. We established which causal
information learned within a Markov blanket region is consistent
with the global $\sigma$-PAG. Building on this correspondence, we
proved that, under the stated assumptions, \method recovers the
same adjacencies and invariant endpoint marks around the target
as global $\sigma$-FCI. In our experiments, \method achieved
competitive structural accuracy while reducing runtime and the
number of CI tests.

Future work includes using interventional
data~\citep{liu2026local} or background
knowledge~\citep{zheng2026local,wang2026complete}
to resolve remaining ambiguities in edge orientation.
We also plan to extend \method to multiple targets.

\clearpage
\subsubsection*{Acknowledgments}
We thank the anonymous reviewers for their helpful comments.
This work was supported by the National Natural Science Foundation
of China (62576105, 62372116, 62306019, and 62472415) and the
Guangdong Basic and Applied Basic Research Foundation
(2026B1515020017).

\subsubsection*{AI Use Statement}

We used ChatGPT to refine writing. The prompt was: ``I am preparing a paper for submission to an international conference and would like your help to check for any grammatical issues and
refine the wording or sentence structure where necessary to ensure conciseness and precision.'' Edits were applied paragraph-by-paragraph, and all outputs were verified and revised by the authors; no scientific content, analyses, or references were generated by the tool.

\bibliography{references}
\bibliographystyle{iclr2027_conference}

\newpage
\appendix

\crefalias{section}{appendix}
\crefalias{subsection}{appendix}
\crefalias{subsubsection}{appendix}

\section*{Appendix Contents}
\addcontentsline{toc}{section}{Appendix Contents}
% Start a new ToC that only includes what follows
\startcontents[appendix]
\printcontents[appendix]{}{1}{}
\newpage

\section{Background and Notation}
\label{appendix:background}

This appendix collects additional graphical notions used
primarily in the theoretical analysis. We keep these definitions
here to streamline the main exposition.

\begin{table}[H]
\centering
\small
\renewcommand{\arraystretch}{1.15}
\caption{Main symbols and notation used in this paper.}
\label{table:list-symbols}
\begin{tabular}{@{}p{0.29\linewidth}p{\dimexpr0.71\linewidth-2\tabcolsep\relax}@{}}
\toprule
\textbf{Symbol} & \textbf{Description} \\
\midrule
$\vars$, $\vars[O]$, $\vars[L]$ & Full, observed, and latent variable sets, with $\vars=\vars[O]\mathbin{\dot\cup}\vars[L]$. \\
$X$, $\vars[X]$, $|\vars[X]|$ & An individual variable, a variable set, and its cardinality, respectively. \\
$T\in\vars[O]$ & Target observed variable whose incident adjacencies and invariant endpoint marks are to be recovered. \\
$\DG=(\vars,\e)$ & Underlying directed graph, possibly cyclic, with vertex set $\vars$ and directed edge set $\e$. \\
$\sigmaMAG$ & The $\sigma$-MAG over $\vars[O]$ representing the observed separation relations induced by $\DG$. \\
$[\sigmaMAG]_m$ & The $m$-Markov equivalence class of $\sigmaMAG$. \\
$\PAG$ & Global $\sigma$-PAG representing $[\sigmaMAG]_m$. \\
$\widehat{\PAG}$ & Accumulated graph estimate maintained and updated by \method. \\
$\LocalP[X]$ & Local $\sigma$-PAG learned from the marginal distribution $P_{\MBplus(X)}$. \\
$P_{\vars[O]}$, $P_{\vars[W]}$ & Observational distribution over $\vars[O]$ and its marginal over $\vars[W]\subseteq\vars[O]$. \\
$\MB(X,\sigmaMAG)$, $\MB(X)$ & Markov blanket of $X$: vertices connected to $X$ by collider paths in $\sigmaMAG$, including paths of length one. \\
$\MBplus(X)$ & Local search region $\MB(X)\cup\{X\}$. \\
$\An(X,\g)$, $\De(X,\g)$ & Ancestors and descendants of $X$ in $\g$; extended to sets by union. \\
$\Anplus(\vars[A],\g)$ & Ancestors including the set itself: $\vars[A]\cup\An(\vars[A],\g)$. \\
$\Ant(X,\g)$, $\Antplus(X,\g)$ & Anterior vertices of $X$ in $\g$, excluding and including $X$, respectively; extended to sets by union. \\
$\SCC(X,\DG)$ & Strongly connected component containing $X$ in $\DG$. \\
$\ArrColl(X,\sigmaMAG)$ & Vertices reachable from $X$ through an arrow-collider path in $\sigmaMAG$. \\
$\Sepset(X,Y)$ & A conditioning set that separates $X$ and $Y$. \\
$\Sepsets_X$, $\Sepsets$ & Separating sets returned by local learning at $X$, and the accumulated collection, respectively. \\
$\mathrm{Next}$, $\mathrm{Done}$ & Variables awaiting local learning and variables already processed by \method, respectively. \\
$\vars[X]\CI\vars[Y]\mid\vars[Z]$ & Conditional independence of $\vars[X]$ and $\vars[Y]$ given $\vars[Z]$ in the distribution; $\nCI$ denotes conditional dependence. \\
$X\sigsep Y\mid\vars[Z]$ & $\sigma$-separation of $X$ and $Y$ given $\vars[Z]$ in the underlying DG; $\nsigsep$ denotes failure of $\sigma$-separation. \\
\bottomrule
\end{tabular}
\end{table}

\subsection{Graphical Definitions}

\begin{definition}[Walks, paths, and colliders]
Let $\mathcal G$ be a mixed graph. A \emph{walk} from $V_0$
to $V_k$ is a finite sequence
$\langle V_0,\ldots,V_k\rangle$ such that every consecutive
pair is adjacent. A walk is a \emph{path} if no vertex occurs
more than once.

A non-endpoint vertex $V_i$ on a walk is a \emph{collider} if
both incident edges have arrowheads at $V_i$, i.e.,
\[
V_{i-1}*\!\to V_i\leftarrow\!\!*V_{i+1}.
\]
Otherwise, $V_i$ is a \emph{non-collider}.
\end{definition}

\begin{definition}[Unshielded and uncovered paths]
A triple $\langle A,B,C\rangle$ is \emph{unshielded} if
$A$ and $C$ are non-adjacent while both are adjacent to $B$.
A path is \emph{uncovered} if every consecutive triple on the
path is unshielded. An \emph{uncovered collider path} is an
uncovered path whose non-endpoint vertices are all colliders.
\end{definition}

\begin{definition}[Anterior path]
\label{def:anterior-path}
Let $\mathcal G$ be a mixed graph. A path
$\langle V_0,\ldots,V_k\rangle$ is an \emph{anterior path}
from $V_0$ to $V_k$ if every edge is out of the preceding
vertex, i.e.,
\[
V_0\mathrel{\--\!*}V_1
\mathrel{\--\!*}\cdots
\mathrel{\--\!*}V_k.
\]
A vertex $A$ is \emph{anterior} to $B$ if there exists an
anterior path from $A$ to $B$. We denote the set of anteriors
of $B$ by $\Ant(B,\mathcal G)$ and define
\[
\Antplus(\vars[A],\mathcal G)
:=
\vars[A]\cup\Ant(\vars[A],\mathcal G).
\]
For a vertex set $\vars[A]$,
$\Ant(\vars[A],\mathcal G)$ is defined by union over its
elements.
\end{definition}

\begin{definition}[Potentially Anterior Path]
\label{def:potentially-anterior-path}
A path $\pi$ between $X$ and $Y$ in a $\sigma$-PAG is a \emph{potentially anterior path} from $X$ to $Y$ if there is no arrowhead on the path pointing toward $X$.
\end{definition}

\begin{definition}[Inducing walk and path~\citep{yao2025sigmamag}]
\label{def:inducing-path-sigma-mag}
Let $\sigmaMAG$ be a $\sigma$-MAG. A walk between distinct
vertices $X$ and $Y$ is an \emph{inducing walk} if every
non-endpoint vertex is a collider and belongs to
$\An(\{X,Y\},\sigmaMAG)$. If no vertex is repeated, it is
called an \emph{inducing path}.
\end{definition}

\begin{definition}[Strongly Connected Component]
\label{def:scc}

Let $\DG=(\vars,\e)$ be a directed graph, possibly containing
directed cycles. For any $X\in\vars$, the
\emph{strongly connected component} (SCC) of $X$ in $\DG$,
denoted by $\SCC(X,\DG)$, is defined as
\[
\SCC(X,\DG)
=
\bigl\{
V\in\vars:
V\in\Anplus(X,\DG)
\text{ and }
X\in\Anplus(V,\DG)
\bigr\}.
\]
Equivalently, $\SCC(X,\DG)$ consists of all vertices that are
mutually reachable with $X$ by directed paths in $\DG$.

\end{definition}

\begin{definition}[Directed mixed graph]
\label{def:dmg}
A \emph{directed mixed graph} (DMG) is a graph
$\DMG=(\vars,\e,\mathbf F)$ containing directed edges
$X\to Y$ and bidirected edges $X\leftrightarrow Y$.
Directed cycles are allowed. A DG is a DMG with no bidirected
edges.
\end{definition}

\begin{definition}[Marginalization~\citep{bongers2021foundations}]
\label{def:latent-projection}
Let $\DMG=(\vars,\e,\mathbf F)$ be a DMG and let
$\vars[W]\subseteq\vars$. The marginalization of $\DMG$ over
$\vars[W]$, denoted by
\[
\operatorname{marg}_{\vars[W]}(\DMG),
\]
is the DMG over $\vars\setminus\vars[W]$ containing:

\begin{enumerate}[
    label=(\roman*),
    leftmargin=2em,
    itemsep=1pt,
    topsep=1pt,
    parsep=0pt]

    \item a directed edge $X\to Y$ whenever $\DMG$ contains
    a directed walk
    \[
    X\to W_1\to\cdots\to W_k\to Y
    \]
    whose non-endpoint vertices all belong to $\vars[W]$; and

    \item a bidirected edge $X\leftrightarrow Y$ whenever
    $\DMG$ contains a bifurcation
    \[
    X\leftarrow W_1\leftarrow\cdots
    \leftarrow\!\!*W_k
    \to\cdots\to W_m\to Y
    \]
    whose non-endpoint vertices all belong to $\vars[W]$.
\end{enumerate}
\end{definition}

For the underlying DG $\DG$ considered in this paper, we write
\[
\DMG_{\vars[O]}
:=
\operatorname{marg}_{\vars[L]}(\DG)
\]
for the latent projection onto the observed variables.

\begin{definition}[Blockable and unblockable non-colliders
\citep{yao2025sigmamag}]
\label{def:blockable-noncollider}
Let $\DMG$ be a DMG and let
$\pi=\langle V_0,\ldots,V_k\rangle$ be a walk.
A non-endpoint non-collider $V_i$ is
\emph{unblockable} if every outgoing edge from $V_i$ along
$\pi$ points to a neighboring vertex in
$\SCC(V_i,\DMG)$. Otherwise, $V_i$ is
\emph{blockable}. In particular, every endpoint is blockable,
and an internal non-collider is blockable whenever it has an
outgoing path edge
$V_i\to V_j$ with
$V_j\notin\SCC(V_i,\DMG)$.
\end{definition}

\begin{definition}[$\sigma$-open walk]
\label{def:sigma-open-walk}
Let $\DMG$ be a DMG, let $\vars[Z]$ be a vertex set, and let
$\pi$ be a walk whose endpoints lie outside $\vars[Z]$.
The walk $\pi$ is \emph{$\sigma$-open} given $\vars[Z]$ if
\begin{enumerate}[
    label=(\roman*),
    leftmargin=2em,
    itemsep=1pt,
    topsep=1pt,
    parsep=0pt]
    \item every collider on $\pi$ belongs to
    $\Anplus(\vars[Z],\DMG)$; and
    \item every blockable non-collider on $\pi$ lies outside
    $\vars[Z]$.
\end{enumerate}
Otherwise, $\pi$ is $\sigma$-blocked by $\vars[Z]$.
\end{definition}

\begin{definition}[$\sigma$-inducing walk and path
\citep{mooij2020cycles,yao2025sigmamag}]
\label{def:sigma-inducing}
Let $\DMG$ be a DMG and let $X$ and $Y$ be distinct vertices.
A walk $\pi$ between $X$ and $Y$ is
\emph{$\sigma$-inducing} if every collider on $\pi$ belongs to
$\Anplus(\{X,Y\},\DMG)$ and every non-endpoint non-collider
is unblockable. If $\pi$ is a path, it is called a
\emph{$\sigma$-inducing path}.
\end{definition}

\begin{definition}[$\sigma$-acyclification]
\label{def:sigma-acyclification}

Let $\DG=(\vars,\e)$ be a directed graph, possibly cyclic,
where $\vars=\vars[O]\mathbin{\dot\cup}\vars[L]$.
A \emph{$\sigma$-acyclification} of $\DG$ is a directed
acyclic graph
$\DG^{\mathrm{acy}}=(\vars,\e^{\mathrm{acy}})$
on the same vertex set such that, for any distinct
$X,Y\in\vars$:

\begin{enumerate}[leftmargin=18pt,itemsep=1pt,topsep=2pt]
    \item if $X\notin\SCC(Y,\DG)$, then
    $X\to Y\in\e^{\mathrm{acy}}$ if and only if there exists
    $W\in\SCC(Y,\DG)$ such that $X\to W\in\e$;

    \item if $X\in\SCC(Y,\DG)$, then exactly one of
    $X\to Y$ and $Y\to X$ is included in
    $\e^{\mathrm{acy}}$, with the orientations chosen such
    that $\DG^{\mathrm{acy}}$ is acyclic.
\end{enumerate}

\end{definition}

\begin{definition}[Markov blanket]
\label{def:markov-blanket}
Let $P$ be a distribution over $\vars[O]$ and
$X\in\vars[O]$. A set
$\MB(X)\subseteq\vars[O]\setminus\{X\}$ is a
\emph{Markov blanket} of $X$ if
\[
X\CI
\vars[O]\setminus\MBplus(X)
\mid
\MB(X),
\qquad
\MBplus(X):=\MB(X)\cup\{X\},
\]
and no proper subset of $\MB(X)$ satisfies this property.
\end{definition}

\subsection{$\sigma$-Markov and $\sigma$-Faithfulness}

Let $\DMG_{\vars[O]}
=\operatorname{marg}_{\vars[L]}(\DG)$ denote the latent
projection of the underlying DG onto the observed variables.
Following \citet{mooij2020cycles}, let
$\mathrm{IM}_{\sigma}(\DMG_{\vars[O]})$ denote the
independence model entailed by $\sigma$-separation in
$\DMG_{\vars[O]}$, and let
$\mathrm{IM}(P_{\vars[O]})$ denote the set of conditional
independence relations in the observed distribution.

\begin{definition}[$\sigma$-Markov condition~\citep{mooij2020cycles}]
\label{def:sigma-markov}
The observed distribution $P_{\vars[O]}$ is
\emph{$\sigma$-Markov} with respect to $\DG$ if
$\mathrm{IM}_{\sigma}(\DMG_{\vars[O]})
\subseteq \mathrm{IM}(P_{\vars[O]})$; that is, every
$\sigma$-separation among the observed variables implies the
corresponding conditional independence.
\end{definition}

\begin{definition}[$\sigma$-faithfulness~\citep{mooij2020cycles}]
\label{def:sigma-faithfulness}
The observed distribution $P_{\vars[O]}$ is
\emph{$\sigma$-faithful} to $\DG$ if
$\mathrm{IM}(P_{\vars[O]})
\subseteq \mathrm{IM}_{\sigma}(\DMG_{\vars[O]})$; that is,
every conditional independence among the observed variables is
entailed by $\sigma$-separation.
\end{definition}

Under the $\sigma$-Markov and $\sigma$-faithfulness
assumptions,
$\mathrm{IM}(P_{\vars[O]})
=\mathrm{IM}_{\sigma}(\DMG_{\vars[O]})
=\mathrm{IM}_{m}(\sigmaMAG)$,
where $\mathrm{IM}_{m}(\sigmaMAG)$ denotes the independence
model entailed by $m$-separation in the corresponding
observed-variable $\sigma$-MAG $\sigmaMAG$.

\section{Proofs of the Main Results}

\subsection{Proof of \cref{lemma:sigma-mag-adjacency}}
\label{app:sigma-mag-adjacency-proof}

\begin{lemma}[Corollary 2.8.5 in \cite{forre2017markov}]
\label{lemma:sigma-separation-marginalization}
Let $\mathcal G$ be a DMG over $\vars$, let $\vars[W]\subseteq\vars$, and let
\[
    \mathcal G'
    :=
    \operatorname{marg}_{\vars[W]}(\mathcal G)
\]
be the marginalization of $\mathcal G$ over $\vars[W]$, with vertex set
$\vars\setminus\vars[W]$. Then, for any pairwise disjoint sets
$\vars[A],\vars[B],\vars[C]\subseteq\vars\setminus\vars[W]$,
\[
    \vars[A]\sigsep \vars[B]\mid\vars[C]
    \text{ in } \mathcal G
    \quad\Longleftrightarrow\quad
    \vars[A]\sigsep \vars[B]\mid\vars[C]
    \text{ in } \mathcal G'.
\]
\end{lemma}

\begin{lemma}[\citet{yao2025sigmamag}]
\label{lemma:sigma-adjacent-inducing}
Let $\mathcal G=(\vars,\e)$ be a DMG with
\[
    \vars=\vars[O]\mathbin{\dot\cup}\vars[S],
\]
and let $\sigmaMAG$ be a $\sigma$-MAG over $\vars[O]$ that represents
$\mathcal G$ given $\vars[S]$. For any distinct $X,Y\in\vars[O]$, $X$ and $Y$ are adjacent in $\sigmaMAG$ if and only if $\mathcal G$ contains a $\sigma$-inducing path between
$X$ and $Y$ given $\vars[S]$.
\end{lemma}

\begin{lemma}[Proposition~5 in \cite{yao2025sigmamag}]
\label{lemma:sigma-inducing-characterization}
Let $\mathcal G=(\vars,\e)$ be a DMG with
\[
    \vars=\vars[O]\mathbin{\dot\cup}\vars[S],
\]
and let $X,Y\in\vars[O]$ be distinct. Then $\mathcal G$ contains a
$\sigma$-inducing path between $X$ and $Y$ given $\vars[S]$ if and only if
\[
    X\nsigsep Y
    \mid
    \Anplus(\{X,Y\}\cup\vars[S],\mathcal G)\setminus\{X,Y\}
\]
in $\mathcal G$.
\end{lemma}

\begin{lemma}[Adjacency characterization in a $\sigma$-MAG]
\label{lemma:sigma-mag-adjacency-selection}
Let $\DG$ be a DG, possibly containing directed cycles, with vertex set
\[
  \vars=\vars[O]\mathbin{\dot\cup}\vars[L]\mathbin{\dot\cup}\vars[S],
\]
where $\vars[O]$, $\vars[L]$, and $\vars[S]$ are the observed, latent, and selection vertex sets, respectively. Let $\sigmaMAG$ be the $\sigma$-MAG over $\vars[O]$ that represents $\DG$. For distinct $X,Y\in\vars[O]$, the following are equivalent:
\begin{enumerate}[leftmargin=18pt,itemsep=0pt,topsep=0pt,parsep=0pt,label=(\roman*)]
  \item There is an edge between $X$ and $Y$ in $\sigmaMAG$.
  \item The vertices in $\Anplus(\{X,Y\}\cup\vars[S],\DG)$ that are not in $\vars[L]\cup\{X,Y\}$ do not $\sigma$-separate $X$ and $Y$ in $\DG$, i.e., 
  $$
  X\nsigsep Y \mid \Anplus(\{X,Y\}\cup\vars[S],\DG)
    \setminus\bigl(\vars[L]\cup\{X,Y\}\bigr)\text{ in }\DG.
    $$
\end{enumerate}
\end{lemma}

\begin{proof}[Proof of \cref{lemma:sigma-mag-adjacency-selection}]
Let
\[
    \mathcal G
    :=
    \operatorname{marg}_{\vars[L]}(\DG)
\]
be the latent projection of $\DG$ onto
$\vars\setminus\vars[L]$. Thus, the vertex set of $\mathcal G$ is
$\vars[O]\mathbin{\dot\cup}\vars[S]$.

We first relate the relevant ancestral sets in $\DG$ and $\mathcal G$.
By the definition of latent projection, directed paths among the retained
vertices are preserved after marginalizing $\vars[L]$: every directed path
in $\DG$ whose internal marginalized vertices lie in $\vars[L]$ induces a
directed path in $\mathcal G$, and conversely every directed edge in
$\mathcal G$ can be expanded into such a directed path in $\DG$.
Consequently,
\begin{equation}
\label{eq:app-ancestors-latent-projection}
    \Anplus(\{X,Y\}\cup\vars[S],\mathcal G)
    =
    \Anplus(\{X,Y\}\cup\vars[S],\DG)
    \setminus\vars[L].
\end{equation}
Hence,
\begin{equation}
\label{eq:app-conditioning-set-latent-projection}
\begin{aligned}
    &\Anplus(\{X,Y\}\cup\vars[S],\mathcal G)
    \setminus\{X,Y\}
    \\
    &\qquad =
    \Anplus(\{X,Y\}\cup\vars[S],\DG)
    \setminus\bigl(\vars[L]\cup\{X,Y\}\bigr).
\end{aligned}
\end{equation}

By
\cref{lemma:sigma-adjacent-inducing,lemma:sigma-inducing-characterization},
$X$ and $Y$ are adjacent in $\sigmaMAG$ if and only if
\begin{equation}
\label{eq:app-adjacency-sigma-separation-G}
    X\nsigsep Y
    \mid
    \Anplus(\{X,Y\}\cup\vars[S],\mathcal G)\setminus\{X,Y\}
\end{equation}
in $\mathcal G$.

Let
\[
    \vars[C]
    :=
    \Anplus(\{X,Y\}\cup\vars[S],\DG)
    \setminus\bigl(\vars[L]\cup\{X,Y\}\bigr).
\]
By \cref{eq:app-conditioning-set-latent-projection},
\[
    \vars[C]
    =
    \Anplus(\{X,Y\}\cup\vars[S],\mathcal G)
    \setminus\{X,Y\}.
\]
Moreover,
\[
    \{X,Y\}\cup\vars[C]
    \subseteq
    \vars\setminus\vars[L].
\]
Therefore, applying
\cref{lemma:sigma-separation-marginalization} to the marginalization
\[
    \mathcal G
    =
    \operatorname{marg}_{\vars[L]}(\DG)
\]
gives
\[
    X\nsigsep Y\mid\vars[C]
    \text{ in } \mathcal G
    \quad\Longleftrightarrow\quad
    X\nsigsep Y\mid\vars[C]
    \text{ in } \DG.
\]
Combining this equivalence with
\cref{eq:app-adjacency-sigma-separation-G} shows that $X$ and $Y$ are adjacent in $\sigmaMAG$ if and only if
\[
    X\nsigsep Y
    \mid
    \Anplus(\{X,Y\}\cup\vars[S],\DG)
    \setminus\bigl(\vars[L]\cup\{X,Y\}\bigr)
\]
in $\DG$, which proves the result.
\end{proof}

\begin{proof}[Proof of \cref{lemma:sigma-mag-adjacency}]
Setting $\vars[S]=\emptyset$ in
\cref{lemma:sigma-mag-adjacency-selection} immediately yields
\cref{lemma:sigma-mag-adjacency}.
\end{proof}

\subsection{Proof of \cref{lemma:sigma-mag-mb}}
\label{app:sigma-mag-mb-proof}

\begin{proof}
Let
\[
\vars[B]
=\{Y\in\vars[O]\setminus\{X\}:
\text{a collider path connects $X$ and $Y$ in $\sigmaMAG$}\},
\]
where paths of length one are included.

\emph{Separation.}
Fix $Y\in\vars[O]\setminus(\vars[B]\cup\{X\})$ and consider
any path $\pi$ from $X$ to $Y$. Since $Y\notin\vars[B]$,
$\pi$ is not a collider path and therefore has an internal
non-collider. Let $V$ be the first such vertex encountered
from $X$. Every internal vertex on the prefix from $X$ to
$V$ is a collider, so this prefix is a collider path and
$V\in\vars[B]$. Thus, $V$ blocks $\pi$ given $\vars[B]$.
As this holds for every such path and every $Y$ outside
$\vars[B]\cup\{X\}$, we obtain
\[
X\CI\vars[O]\setminus(\vars[B]\cup\{X\})\mid\vars[B].
\]

\emph{Minimality and uniqueness.}
Let $\vars[C]\subseteq\vars[O]\setminus\{X\}$ be any set
satisfying the blanket separation property. Suppose that
some $Y\in\vars[B]$ is not in $\vars[C]$, and choose a
collider path from $X$ to $Y$. Let $W$ be the first vertex
after $X$ on this path that lies outside $\vars[C]$.
Every internal vertex on the prefix from $X$ to $W$ is a
collider in $\vars[C]$, and is therefore activated by
conditioning on $\vars[C]$. Moreover, a collider path has
no internal non-collider and cannot contain either of the
forbidden arrowhead--undirected configurations in
\cref{def:m-separation-sigma-mag}; for a path of length one,
these conditions are vacuous. Hence, the prefix is
$m$-open given $\vars[C]$, implying
$X\nCI W\mid\vars[C]$. Since
$W\notin\vars[C]\cup\{X\}$, this contradicts the blanket
separation property. Thus, every blanket separating set
contains $\vars[B]$. Together with the separation property
of $\vars[B]$, this proves that $\vars[B]$ is the unique
minimal Markov blanket of $X$.

\emph{Full-conditioning characterization.}
For distinct $X,Y\in\vars[O]$, let
$\vars[Z]=\vars[O]\setminus\{X,Y\}$.
If $Y\in\vars[B]$, a collider path from $X$ to $Y$ has all
its internal vertices in $\vars[Z]$ and contains no
forbidden arrowhead--undirected configuration. It is
therefore $m$-open given $\vars[Z]$.
Conversely, any $m$-open path from $X$ to $Y$ given
$\vars[Z]$ must have only colliders as internal vertices,
since every internal non-collider would belong to
$\vars[Z]$ and block the path. Such a path is a collider
path, so $Y\in\vars[B]$.
Translating $m$-connection into conditional dependence gives
\[
Y\in\MB(X,\sigmaMAG)
\quad\Longleftrightarrow\quad
X\nCI Y\mid\vars[O]\setminus\{X,Y\}
\quad\text{under }P_{\vars[O]},
\]
which proves \cref{eq:mb-full-conditioning}.
\end{proof}

\subsection{Proof of \cref{lemma:mb-local-separation}}
\label{app:mb-local-separation-proof}

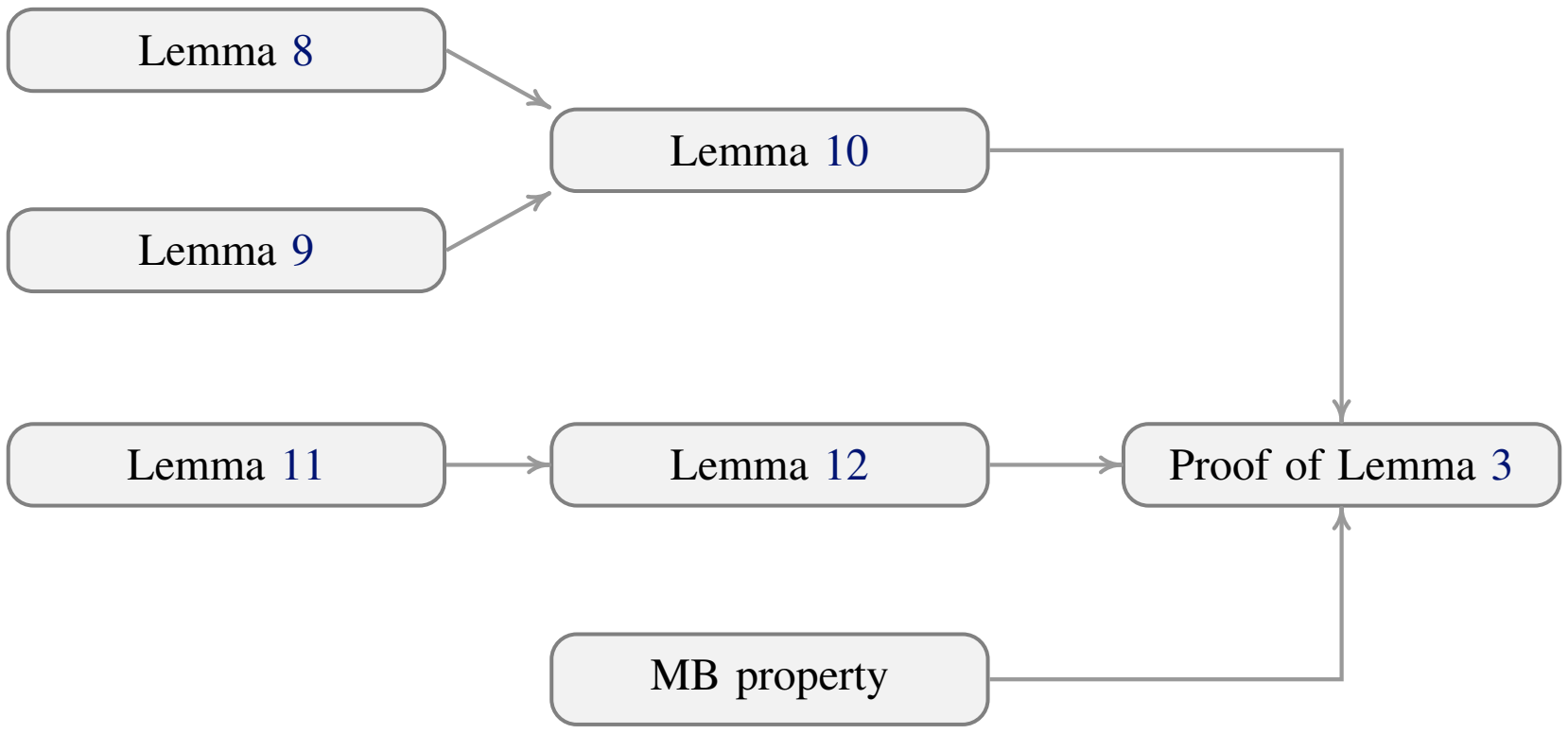
\begin{figure}[hpt!]
    \centering
    \begin{tikzpicture}[
        proofnode/.style={rectangle, draw=gray, fill=gray!10,
            rounded corners=5pt, inner sep=5pt, align=center,
            text width=2.7cm, font=\small},
        dependency/.style={-arcsq, draw=gray!80, thick}
    ]
        \node[proofnode] (restricted) at (0,1.4)
            {\cref{lemma:m-open-path-anterior}};
        \node[proofnode] (fundamental) at (0,0)
            {\cref{lemma:sigma-mag-fundamental-property}};
        \node[proofnode] (separator) at (3.8,0.7)
            {\cref{lemma:anterior-m-separates-sigma}};
        \node[proofnode] (openpath) at (0,-1.5)
            {\cref{lemma:m-open-path-anterior-sigma}};
        \node[proofnode] (outside) at (3.8,-1.5)
            {\cref{lemma:path-outside-anterior-sigma}};
        \node[proofnode] (blanket) at (3.8,-3)
            {MB property};
        \node[proofnode] (target) at (7.8,-1.5)
            {Proof of\ \cref{lemma:mb-local-separation}};

        \draw[dependency] (restricted.east) -- (separator.north west);
        \draw[dependency] (fundamental.east) -- (separator.south west);
        \draw[dependency] (openpath.east) -- (outside.west);
        \draw[dependency] (separator.east) -| (target.north);
        \draw[dependency] (outside.east) -- (target.west);
        \draw[dependency] (blanket.east) -| (target.south);
    \end{tikzpicture}
    \caption{Proof structure of \cref{lemma:mb-local-separation}.
    Arrows indicate dependencies: each source is used in the proof of its target.}
    \label{fig:proof-structure-mb-local-separation}
\end{figure}

\begin{lemma}
\label{lemma:m-open-path-anterior}
Let $\sigmaMAG$ be a $\sigma$-MAG over $\vars[O]$, let
$\vars[S]\subseteq\vars[O]$, and let $X,Y\in\vars[S]$ be
distinct vertices. Define
$\vars[S]'=\Ant(\{X,Y\},\sigmaMAG)\cap\vars[S]$.
If $\pi$ is an $m$-open path between $X$ and $Y$ given
$\vars[S]'$, then every non-endpoint vertex on $\pi$ belongs to
$\Ant(\{X,Y\},\sigmaMAG)$.
\end{lemma}
\begin{proof}[Proof of \cref{lemma:m-open-path-anterior}]
Let $V_k$ be an arbitrary non-endpoint vertex on
$\pi=\langle X,V_1,\dots,V_n,Y\rangle$.

Suppose first that $V_k$ is a collider on $\pi$. Since $\pi$ is
$m$-open given $\vars[S]'$, we have
$V_k\in\Anplus(\vars[S]',\sigmaMAG)$. Since
$\vars[S]'\subseteq\Ant(\{X,Y\},\sigmaMAG)$, there exists an
anterior path from $V_k$ to either $X$ or $Y$. Hence,
$V_k\in\Ant(\{X,Y\},\sigmaMAG)$.

Now suppose that $V_k$ is a non-collider on $\pi$. Since $V_k$
is not a collider, at least one of its two incident edges on
$\pi$ has a tail at $V_k$. We follow $\pi$ in such a direction.
By symmetry, we may assume that this direction is toward
$V_{k+1}$, so the first edge is either
$V_k\to V_{k+1}$ or
$V_k\mathrel{\--}V_{k+1}$. The case where the tail is on the
edge toward $V_{k-1}$ is symmetric.

At any subsequent non-collider along this traversal, if the
preceding edge has an arrowhead at the current vertex, the next
edge must have a tail there; otherwise the current vertex would
be a collider. Furthermore, the next edge cannot be undirected,
since this would form an $m$-blocked subpath of the form
$A*\!\to B\mathrel{\--}C$. If the preceding edge is undirected,
the next edge cannot have an arrowhead at the current vertex,
since this would form the $m$-blocked subpath
$A\mathrel{\--}B\leftarrow\!\!*C$. Therefore, the traversal
continues along edges that are out of each current vertex.

Therefore, the path can be followed anteriorly until it reaches
either $X$, $Y$, or a collider $V_c$. If it reaches $X$ or $Y$,
then $V_k\in\Ant(\{X,Y\},\sigmaMAG)$. If it reaches a collider
$V_c$, the first part of the proof gives
$V_c\in\Ant(\{X,Y\},\sigmaMAG)$. By transitivity of the anterior
relation, we again obtain
$V_k\in\Ant(\{X,Y\},\sigmaMAG)$.

Since $V_k$ was arbitrary, every non-endpoint vertex on $\pi$
belongs to $\Ant(\{X,Y\},\sigmaMAG)$.
\end{proof}

\begin{lemma}[Fundamental Property of $\sigma$-MAGs, Lemma 1 in \citet{yao2025sigmamag}]
\label{lemma:sigma-mag-fundamental-property}
Let $\sigmaMAG$ be a $\sigma$-MAG. If $\sigmaMAG$ contains a triple of the form
$A *\!\to B \mathrel{\--} C$, then the edge between $A$ and $C$ is of the same type as the edge between $A$ and $B$, and the neighborhoods of $B$ and $C$ are both complete.
\end{lemma}

\begin{lemma}
\label{lemma:anterior-m-separates-sigma}
Let $\vars[S]\subseteq\vars[O]$, and let $X,Y\in\vars[S]$ be
distinct vertices in a $\sigma$-MAG $\sigmaMAG$. Then $X$ and
$Y$ are $m$-separated by some
$\vars[Z]\subseteq\vars[S]\setminus\{X,Y\}$ if and only if they
are $m$-separated by
$\Ant(\{X,Y\},\sigmaMAG)\cap\vars[S]$.
\end{lemma}

\begin{proof}[Proof of \cref{lemma:anterior-m-separates-sigma}]
Let $\vars[S]'=\Ant(\{X,Y\},\sigmaMAG)\cap\vars[S]$.
We prove the two directions separately.

$(\Rightarrow)$ We prove the contrapositive. Suppose that $X$
and $Y$ are not $m$-separated by $\vars[S]'$. Then there exists
an $m$-open path $\pi$ between $X$ and $Y$ given $\vars[S]'$.
By \cref{lemma:m-open-path-anterior}, every non-endpoint vertex
on $\pi$ belongs to $\Ant(\{X,Y\},\sigmaMAG)$. Since every
non-collider on $\pi$ lies outside $\vars[S]'$, and
$\vars[S]'=\Ant(\{X,Y\},\sigmaMAG)\cap\vars[S]$, every
non-collider on $\pi$ must lie outside $\vars[S]$.

Now let $\vars[Z]\subseteq\vars[S]\setminus\{X,Y\}$ be arbitrary.
We show that $X$ and $Y$ are not $m$-separated by $\vars[Z]$.
Since every non-collider on $\pi$ lies outside $\vars[S]$, it
also lies outside $\vars[Z]$. Moreover, because $\pi$ is
$m$-open given $\vars[S]'$, it contains no blocking subpath of
the form $A*\!\to B\mathrel{\--}C$ or
$A\mathrel{\--}B\leftarrow\!\!*C$. Thus, the only reason that
$\pi$ may fail to be $m$-open given $\vars[Z]$ is that some
collider may not belong to $\Anplus(\vars[Z],\sigmaMAG)$.

Consider all walks between $X$ and $Y$ such that every
non-endpoint vertex belongs to
$\Ant(\{X,Y\},\sigmaMAG)$, every non-collider lies outside
$\vars[Z]$, and no blocking configuration involving an
undirected edge occurs. The path $\pi$ belongs to this class.
Choose such a walk with the minimum number of colliders outside
$\Anplus(\vars[Z],\sigmaMAG)$. Subject to this, choose one that
minimizes the total length of the initial undirected segments of
shortest anterior paths from these colliders to $\{X,Y\}$.

Suppose, for contradiction, that the chosen walk contains a
collider $C\notin\Anplus(\vars[Z],\sigmaMAG)$. Since
$C\in\Ant(\{X,Y\},\sigmaMAG)$, there exists an anterior path
from $C$ to either $X$ or $Y$. Let $\rho$ be a shortest such
anterior path.

First, suppose that $\rho$ starts with an undirected edge
$C\mathrel{\--}D$. Let $A$ and $B$ be the vertices adjacent to
$C$ on the chosen walk, so that it contains
$A*\!\to C\leftarrow\!\!*B$. By
\cref{lemma:sigma-mag-fundamental-property},
$A$ and $D$, as well as $B$ and $D$, are adjacent, with the
corresponding edge types preserved. Hence,
$A*\!\to D\leftarrow\!\!*B$ can replace
$A*\!\to C\leftarrow\!\!*B$.

If $D\in\Anplus(\vars[Z],\sigmaMAG)$, this replacement reduces
the number of colliders outside
$\Anplus(\vars[Z],\sigmaMAG)$. Otherwise, that number is
unchanged, but the initial undirected segment of the corresponding
anterior path is shortened. Either case contradicts the choice
of the walk.

Therefore, $\rho$ cannot start with an undirected edge and must
start with a directed edge. By
\cref{lemma:sigma-mag-fundamental-property}, $C$ is then an
ancestor of the corresponding endpoint, say $Y$. Hence, there
exists a directed path from $C$ to $Y$. Since
$C\notin\Anplus(\vars[Z],\sigmaMAG)$, no vertex on this directed
path belongs to $\vars[Z]$; otherwise, $C$ would be an ancestor
of a vertex in $\vars[Z]$.

Replace the subwalk of the chosen walk from $C$ to $Y$ by this
directed path. Then $C$ becomes a non-collider, no new collider
is introduced along the directed path, and all its non-endpoint
vertices lie outside $\vars[Z]$. Moreover, no blocking
configuration involving an undirected edge is introduced.
Therefore, the number of colliders outside
$\Anplus(\vars[Z],\sigmaMAG)$ is strictly reduced, again
contradicting the choice of the walk.

Hence, the chosen walk contains no collider outside
$\Anplus(\vars[Z],\sigmaMAG)$. Every non-collider lies outside
$\vars[Z]$, and no blocking configuration involving an
undirected edge occurs. Therefore, the walk is $m$-open given
$\vars[Z]$. By Proposition~1 of
\citet{yao2025sigmamag}, there exists an $m$-open path between
$X$ and $Y$ given $\vars[Z]$.

Since $\vars[Z]\subseteq\vars[S]\setminus\{X,Y\}$ was arbitrary,
no subset of $\vars[S]\setminus\{X,Y\}$ $m$-separates $X$ and
$Y$. This proves the contrapositive.

$(\Leftarrow)$ The reverse direction is immediate, since
$\vars[S]'\subseteq\vars[S]\setminus\{X,Y\}$.
\end{proof}

\begin{lemma}
\label{lemma:m-open-path-anterior-sigma}
Let $\pi$ be a path that is $m$-open between $X$ and $Y$ given
$\vars[Z]$ in a $\sigma$-MAG $\sigmaMAG$. Then every vertex on
$\pi$ belongs to
\[
\Antplus(\{X,Y\}\cup\vars[Z],\sigmaMAG).
\]
\end{lemma}

\begin{proof}[Proof of \cref{lemma:m-open-path-anterior-sigma}]
Let
$\pi=\langle X,V_1,\dots,V_n,Y\rangle$.
The result is immediate for the endpoints $X$ and $Y$.
Let $V_k$ be an arbitrary non-endpoint vertex on $\pi$.

Suppose first that $V_k$ is a collider on $\pi$. Since $\pi$ is
$m$-open given $\vars[Z]$, we have
$V_k\in\Anplus(\vars[Z],\sigmaMAG)$. Since every directed path
is also an anterior path, it follows that
$V_k\in\Antplus(\vars[Z],\sigmaMAG)$, and hence
$V_k\in\Antplus(\{X,Y\}\cup\vars[Z],\sigmaMAG)$.

Now suppose that $V_k$ is a non-collider on $\pi$. Since $V_k$
is not a collider, at least one of the two edges incident to
$V_k$ on $\pi$ has a tail at $V_k$. We follow $\pi$ in such a
direction. By symmetry, suppose this direction is toward
$V_{k+1}$.

At any subsequent non-collider along this traversal, if the
preceding edge has an arrowhead at the current vertex, the next
edge must have a tail there; otherwise, the current vertex would
be a collider. Moreover, the next edge cannot be undirected,
since this would form an $m$-blocked subpath of the form
$A*\!\to B\mathrel{\--}C$. If the preceding edge is undirected,
the next edge cannot have an arrowhead at the current vertex,
since this would form the $m$-blocked subpath
$A\mathrel{\--}B\leftarrow\!\!*C$. Therefore, the traversal
continues along an anterior subpath until it reaches either
$X$, $Y$, or a collider $V_c$.

If it reaches $X$ or $Y$, then
$V_k\in\Ant(\{X,Y\},\sigmaMAG)$. If it reaches a collider
$V_c$, the first part of the proof gives
$V_c\in\Antplus(\vars[Z],\sigmaMAG)$. By transitivity of the
anterior relation,
$V_k\in\Antplus(\vars[Z],\sigmaMAG)$.

Thus, in either case,
$V_k\in\Antplus(\{X,Y\}\cup\vars[Z],\sigmaMAG)$.
Since $V_k$ was arbitrary, every vertex on $\pi$ belongs to
$\Antplus(\{X,Y\}\cup\vars[Z],\sigmaMAG)$.
\end{proof}

\begin{lemma}
\label{lemma:path-outside-anterior-sigma}
Let $\pi$ be a path between distinct vertices $X$ and $Y$ in a
$\sigma$-MAG $\sigmaMAG$. If $\pi$ is not contained completely
in
$\Antplus(\{X,Y\},\sigmaMAG)$,
then $\pi$ is $m$-blocked by every
$\vars[Z]\subseteq\Ant(\{X,Y\},\sigmaMAG)$.
\end{lemma}

\begin{proof}[Proof of \cref{lemma:path-outside-anterior-sigma}]
Let $\vars[Z]\subseteq\Ant(\{X,Y\},\sigmaMAG)$ be arbitrary.
By transitivity of the anterior relation, 
$\Ant(\{X,Y\}\cup\vars[Z],\sigmaMAG)=\Ant(\{X,Y\},\sigmaMAG)$.
If $\pi$ were $m$-connecting given $\vars[Z]$,
\cref{lemma:m-open-path-anterior-sigma} would imply that every
vertex on $\pi$ belongs to
$\Antplus(\{X,Y\},\sigmaMAG)$, contradicting the
assumption. Hence $\pi$ is $m$-blocked by $\vars[Z]$.
\end{proof}

\begin{proof}[Proof of \cref{lemma:mb-local-separation}]
$(\Rightarrow)$ Suppose that $X$ and $Y$ are $m$-separated by
some subset of $\vars[O]\setminus\{X,Y\}$.

If $Y\notin\MBplus(X)$, the result follows directly from the
Markov blanket property, since $\MB(X)$ $m$-separates $X$ and
$Y$, and
$\MB(X)\subseteq\MBplus(X)\setminus\{Y\}$.

Now suppose that $Y\in\MB(X)$. By
\cref{lemma:anterior-m-separates-sigma}, $X$ and $Y$ are
$m$-separated by $\Ant(\{X,Y\},\sigmaMAG)$. Define
$\vars[S]=\Ant(\{X,Y\},\sigmaMAG)\cap\MB(X)$ and
$\vars[B]=\vars[O]\setminus\MBplus(X)$. We show that
$\vars[S]$ $m$-separates $X$ and $Y$.
Consider an arbitrary path $\pi$ between $X$ and $Y$. 

If $\pi$
is not completely contained in
$\Antplus(\{X,Y\},\sigmaMAG)$, then by
\cref{lemma:path-outside-anterior-sigma}, $\pi$ is $m$-blocked
by $\vars[S]$.

Now suppose that every vertex on $\pi$ belongs to
$\Antplus(\{X,Y\},\sigmaMAG)$. Assume, for contradiction, that
$\pi$ is $m$-open given $\vars[S]$.
$\Ant(\{X,Y\},\sigmaMAG)$ $m$-separates $X$ and $Y$, whereas
$\pi$ is $m$-open given $\vars[S]$. Hence, $\pi$
contains at least one vertex in
$\Ant(\{X,Y\},\sigmaMAG)\setminus\vars[S]$.

Let $V$ be the first such vertex encountered when traversing
$\pi$ from $X$. Since
$\vars[S]=\Ant(\{X,Y\},\sigmaMAG)\cap\MB(X)$ and
$V\neq Y$, we have $V\in\vars[B]$. Moreover, every
non-endpoint vertex on the subpath $\pi(X,V)$ belongs to
$\vars[S]$ by the choice of $V$.
Hence,
$\pi(X,V)$ is also $m$-open given $\MB(X)$: $\vars[S]\subseteq \MB(X)$, and the blocking configurations
involving undirected edges are unchanged.

Thus, $X$ and $V$ are $m$-connected given $\MB(X)$. However,
$V\in\vars[B]=\vars[O]\setminus\MBplus(X)$, while the Markov
blanket property implies that $X$ is $m$-separated from every
vertex in $\vars[B]$ given $\MB(X)$. This is a contradiction.
Therefore, every path between $X$ and $Y$ is $m$-blocked by
$\vars[S]$. Hence, $\vars[S]\subseteq\MB(X)\setminus\{Y\}$
$m$-separates $X$ and $Y$.

$(\Leftarrow)$ The reverse direction is immediate, since
$\MBplus(X)\subseteq\vars[O]$.
\end{proof}

\subsection{Proof of \cref{thm:mb-local-uncover-collider-path}}
\label{appendix:mb-local-uncover-collider-path-proof}

\begin{figure}[hpt!]
    \centering
    \begin{tikzpicture}[
        proofnode/.style={rectangle, draw=gray, fill=gray!10,
            rounded corners=5pt, inner sep=5pt, align=center,
            text width=2.7cm, font=\small},
        dependency/.style={-arcsq, draw=gray!80, thick}
    ]
        \node[proofnode] (marks) at (3.8,2.25)
            {\cref{lemma:local-mark-sound-sigma}};
        \node[proofnode] (local-separation) at (3.8,0.75)
            {\cref{lemma:mb-local-separation}};
        \node[proofnode] (blanket) at (0,-0.75)
            {\cref{lemma:sigma-mag-mb}};
        \node[proofnode] (arrow-mb) at (3.8,-0.75)
            {\cref{lemma:arrow-collider-mb-sigma}};
        \node[proofnode] (openpath) at (0,-2.25)
            {\cref{lemma:m-open-path-anterior-sigma}};
        \node[proofnode] (separator) at (3.8,-2.25)
            {\cref{lemma:arrow-collider-separator-sigma}};
        \node[proofnode] (target) at (7.8,0)
            {Proof of\ \cref{thm:mb-local-uncover-collider-path}};

        \draw[dependency] (blanket.east) -- (arrow-mb.west);
        \draw[dependency] (openpath.east) -- (separator.west);
        \draw[dependency] (marks.east) -| (target.north);
        \draw[dependency] (local-separation.east) -- (target.north west);
        \draw[dependency] (arrow-mb.east) -- (target.south west);
        \draw[dependency] (separator.east) -| (target.south);
    \end{tikzpicture}
    \caption{Proof structure of \cref{thm:mb-local-uncover-collider-path}.
    Arrows indicate dependencies: each source is used in the proof of its target.}
    \label{fig:proof-structure-mb-local-uncover-collider-path}
\end{figure}
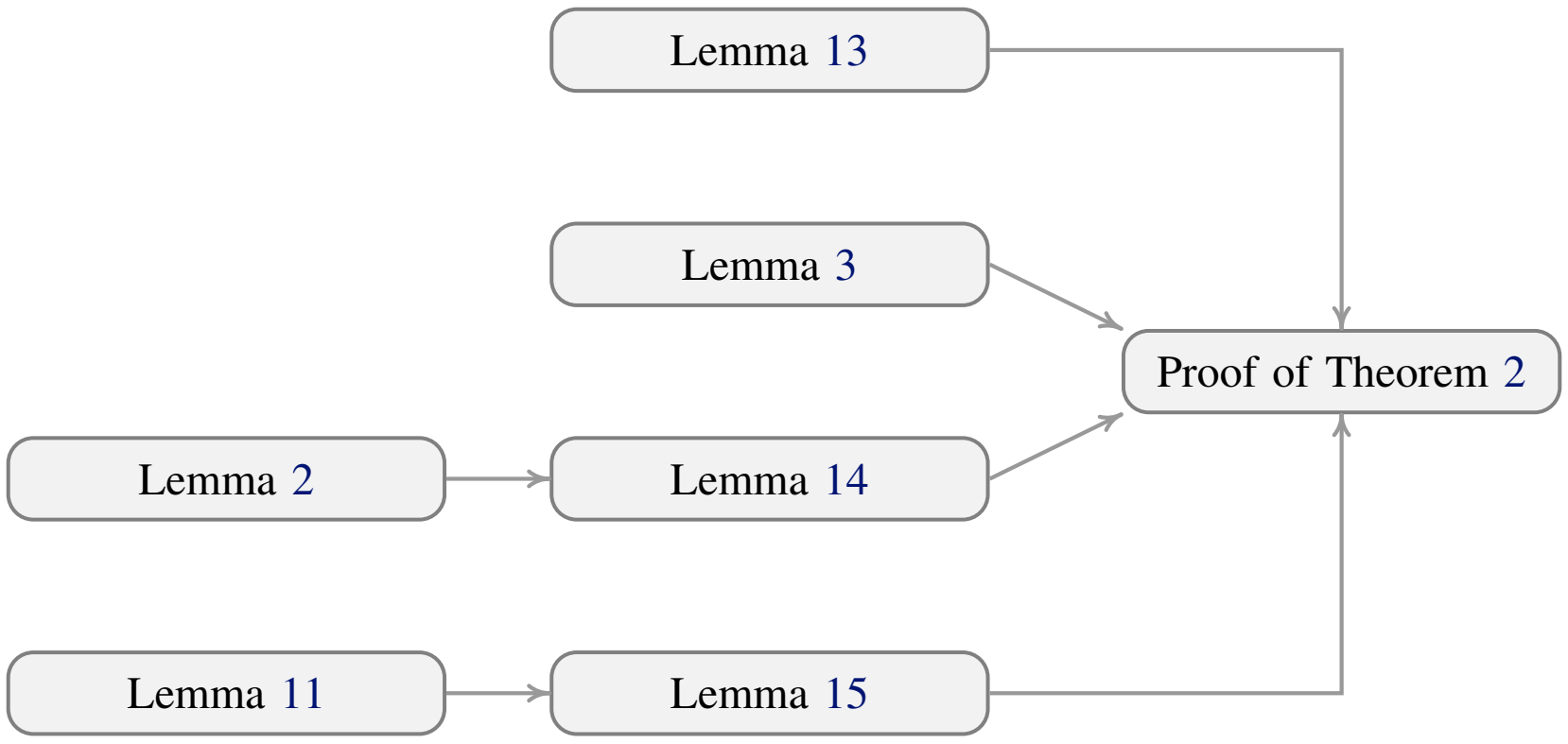

\begin{definition}[Arrow-collider path]
\label{def:arrow-collider-path}
In a $\sigma$-MAG $\sigmaMAG$, a path
$\pi=\langle V_0,\ldots,V_k\rangle$ is an
\emph{arrow-collider path} from $V_0$ to $V_k$ if every
non-endpoint vertex is a collider on $\pi$ and the first edge
has an arrowhead at $V_0$. We denote by
$\ArrColl(V_0,\sigmaMAG)$ the set of vertices reachable from
$V_0$ through an arrow-collider path.
\end{definition}

\begin{lemma}
\label{lemma:local-mark-sound-sigma}
Let $\DG$ be the underlying directed graph over
$\vars=\vars[O]\cup\vars[L]$, and let $\sigmaMAG$ be the
corresponding $\sigma$-MAG over $\vars[O]$. Let
$\LocalP[X]$ be the local $\sigma$-PAG learned from the
marginal distribution over $\MBplus(X)$.
For any adjacent vertices $A,B\in\MBplus(X)$, every
non-circle endpoint mark in $\LocalP[X]$ has the same
ancestral interpretation with respect to $\DG$. In particular,
\[
A\leftarrow\!\!*B
\quad\Longrightarrow\quad
A\notin\An(B,\DG),
\]
whereas
\[
A\mathrel{\--\!\!*}B
\quad\Longrightarrow\quad
A\in\An(B,\DG).
\]
Consequently, if $A$ and $B$ are adjacent in the global
$\sigma$-PAG $\PAG$, every non-circle endpoint mark identified
in $\LocalP[X]$ is also present at the corresponding endpoint
in $\PAG$.
\end{lemma}

\begin{proof}[Proof of \cref{lemma:local-mark-sound-sigma}]
Let $\vars[W]=\MBplus(X)$, and let $\sigmaMAG_{\vars[W]}$
denote the $\sigma$-MAG over $\vars[W]$ obtained by
marginalizing all variables in
$\vars\setminus\vars[W]$ from the underlying DG $\DG$.
Thus, $\sigmaMAG_{\vars[W]}$ represents the marginal
distribution over $\vars[W]$.

Suppose first that $\LocalP[X]$ contains
$A\leftarrow\!\!*B$. By the definition of a $\sigma$-PAG,
the endpoint at $A$ is an arrowhead in every $\sigma$-MAG in
the local Markov equivalence class. In particular,
$\sigmaMAG_{\vars[W]}$ contains an arrowhead at $A$.
By the endpoint semantics of $\sigma$-MAGs, this implies that
$A$ is not an ancestor of $B$ in the underlying DG $\DG$.
Hence,
$A\notin\An(B,\DG)$.

Similarly, if $\LocalP[X]$ contains
$A\mathrel{\--\!\!*}B$, then the endpoint at $A$ is a tail in
every $\sigma$-MAG in the local equivalence class. The endpoint
semantics of $\sigma$-MAGs therefore imply
$A\in\An(B,\DG)$.

It remains to relate these local endpoint marks to the global
$\sigma$-PAG $\PAG$. Consider any DG that is
$\sigma$-Markov equivalent to $\DG$. Its marginal model over
$\vars[W]$ belongs to the same local Markov equivalence class
represented by $\LocalP[X]$. Therefore, an arrowhead
(respectively, a tail) identified in $\LocalP[X]$ implies the
corresponding non-ancestral (respectively, ancestral) relation
in every globally equivalent DG.

Hence, whenever $A$ and $B$ are adjacent in the global
$\sigma$-PAG $\PAG$, the same invariant endpoint mark must
appear at the corresponding endpoint in $\PAG$.
\end{proof}

\begin{lemma}
\label{lemma:arrow-collider-mb-sigma}
Suppose that a $\sigma$-MAG $\sigmaMAG$ contains an
arrow-collider path from $X$ to $A$ that is into $A$.
Then
\[
\ArrColl(A,\sigmaMAG)\subseteq\MB(X).
\]
\end{lemma}

\begin{proof}[Proof of \cref{lemma:arrow-collider-mb-sigma}]
Let $V\in\ArrColl(A,\sigmaMAG)$. Concatenating the
arrow-collider path from $X$ to $A$ with an arrow-collider path
from $A$ to $V$ yields a path from $X$ to $V$ whose
non-endpoint vertices are all colliders. By the Markov blanket characterization (\cref{lemma:sigma-mag-mb}), we have
$V\in\MB(X)$.
\end{proof}

\begin{lemma}
\label{lemma:arrow-collider-separator-sigma}
Let $\sigmaMAG$ be a $\sigma$-MAG, and let $A$ and $B$ be
non-adjacent vertices such that
$A\notin\Ant(B,\sigmaMAG)$. Define
\[
\vars[Z]
=
\bigl(
\ArrColl(A,\sigmaMAG)
\cap
\Ant(\{A,B\},\sigmaMAG)
\bigr)
\setminus\{A,B\}.
\]
Then $\vars[Z]$ $m$-separates $A$ and $B$ in $\sigmaMAG$.
\end{lemma}

\begin{proof}[Proof of \cref{lemma:arrow-collider-separator-sigma}]
Suppose, for contradiction, that $\vars[Z]$ does not
$m$-separate $A$ and $B$. Then there exists an $m$-open path
\[
\pi=\langle A=V_0,V_1,\ldots,V_n=B\rangle
\]
given $\vars[Z]$.

By \cref{lemma:m-open-path-anterior-sigma}, every vertex on
$\pi$ belongs to
\[
\Antplus(\{A,B\}\cup\vars[Z],\sigmaMAG).
\]
Since
$\vars[Z]\subseteq\Ant(\{A,B\},\sigmaMAG)$ and the anterior
relation is transitive, every non-endpoint vertex on $\pi$
belongs to $\Ant(\{A,B\},\sigmaMAG)$.

We first show that the first edge on $\pi$ must be into $A$.
Suppose, for contradiction, that the first edge is out of $A$. Starting
from $A$, follow $\pi$ toward $B$. 
If no collider is encountered, this gives an anterior path
from $A$ to $B$, contradicting
$A\notin\Ant(B,\sigmaMAG)$. Hence, let $C$ be the first
collider encountered. The subpath from $A$ to $C$ is an
anterior path. Moreover, its last edge is directed into $C$, so this anterior
path contains at least one directed edge and hence implies
$A\in\Ant(C,\sigmaMAG)$. By
\cref{def:sigma-mag},
\[
C\notin\Ant(A,\sigmaMAG).
\]

Since $C$ is a collider on an $m$-open path given $\vars[Z]$,
we have
$C\in\Anplus(\vars[Z],\sigmaMAG)$. By the definition of
$\vars[Z]$, every vertex in $\vars[Z]$ is anterior to either
$A$ or $B$. Hence,
\[
C\in\Ant(\{A,B\},\sigmaMAG).
\]
Since $C\notin\Ant(A,\sigmaMAG)$, it follows that
$C\in\Ant(B,\sigmaMAG)$. Together with
$A\in\Ant(C,\sigmaMAG)$, this gives
$A\in\Ant(B,\sigmaMAG)$, again a contradiction. Therefore,
the first edge on $\pi$ must be into $A$.

We next show that every non-endpoint vertex on $\pi$ is a
collider. If the first edge were $A\leftarrow V_1$, then
$V_1$ would be a non-collider on $\pi$. Moreover, the edge
$A\leftarrow V_1$ itself is an arrow-collider path from $A$
to $V_1$, so
$V_1\in\ArrColl(A,\sigmaMAG)$. As shown above,
$V_1\in\Ant(\{A,B\},\sigmaMAG)$, and therefore
$V_1\in\vars[Z]$. This contradicts the $m$-openness of $\pi$.
Hence, the first edge must be $A\leftrightarrow V_1$.

Now suppose that $\pi$ contains a non-endpoint non-collider,
and let $V_k$ be the first such vertex encountered from $A$.
Then every vertex preceding $V_k$ on $\pi$ is a collider.
Therefore, the subpath from $A$ to $V_k$ is an arrow-collider
path, and hence
\[
V_k\in\ArrColl(A,\sigmaMAG).
\]
Since also
$V_k\in\Ant(\{A,B\},\sigmaMAG)$, we obtain
$V_k\in\vars[Z]$. But $V_k$ is a non-collider on $\pi$,
contradicting that $\pi$ is $m$-open given $\vars[Z]$.

Thus, every non-endpoint vertex on $\pi$ is a collider.
Consequently, $\pi$ is an arrow-collider path into $A$, and,
as established above, every non-endpoint vertex on $\pi$
belongs to $\Ant(\{A,B\},\sigmaMAG)$. Hence, there exists an
inducing walk between $A$ and $B$.
By Proposition~2 of \citet{yao2025sigmamag}, this contradicts the maximality of
$\sigmaMAG$, since $A$ and $B$ are non-adjacent.

Therefore, $\vars[Z]$ $m$-separates $A$ and $B$ in
$\sigmaMAG$.
\end{proof}

\begin{proof}[Proof of \cref{thm:mb-local-uncover-collider-path}]
We prove the two directions separately.

$(\Rightarrow)$ Suppose that the uncovered collider path
\[
\pi=
\langle
V_0(=X),V_1,\ldots,V_k,V_{k+1}(=Y)
\rangle
\]
with
\[
X*\!\to V_1\leftrightarrow\cdots
\leftrightarrow V_k\leftarrow\!\!*Y
\]
is present in $\LocalP[X]$.

We show sequentially that the same adjacencies and endpoint
marks are present in the global $\sigma$-PAG $\PAG$.

First, $V_0=X$ and $V_1$ are adjacent in $\LocalP[X]$.
By \cref{lemma:mb-local-separation}, they are also adjacent in
$\PAG$. Since $\LocalP[X]$ has an arrowhead at $V_1$,
\cref{lemma:local-mark-sound-sigma} implies that the global edge
also has an arrowhead at $V_1$. Hence,
$X*\!\to V_1$ is present in $\PAG$.

Now suppose inductively that
\[
X*\!\to V_1\leftrightarrow\cdots\leftrightarrow V_j
\]
has been established in $\PAG$, where $1\leq j\leq k$.
We show that $V_j$ and $V_{j+1}$ are also adjacent globally.

Since $\LocalP[X]$ contains
$V_j\leftarrow\!\!*V_{j+1}$,
\cref{lemma:local-mark-sound-sigma} implies that $V_j$ is not
an ancestor of $V_{j+1}$ in the underlying global DG.
Consequently,
$V_j\notin\Ant(V_{j+1},\sigmaMAG)$.

Suppose, for contradiction, that $V_j$ and $V_{j+1}$ are
non-adjacent in the global $\sigma$-MAG. By
\cref{lemma:arrow-collider-separator-sigma}, they are then
$m$-separated by
\[
\vars[Z]
=
\bigl(
\ArrColl(V_j,\sigmaMAG)
\cap
\Ant(\{V_j,V_{j+1}\},\sigmaMAG)
\bigr)
\setminus\{V_j,V_{j+1}\}.
\]
By the induction hypothesis, there is an arrow-collider path
from $X$ to $V_j$ that is into $V_j$. Hence, by
\cref{lemma:arrow-collider-mb-sigma},
$\ArrColl(V_j,\sigmaMAG)\subseteq\MB(X)$, and therefore
$\vars[Z]\subseteq\MB(X)$.

Thus, $V_j$ and $V_{j+1}$ can be $m$-separated using only
variables in $\MBplus(X)$, contradicting their adjacency in
$\LocalP[X]$. Hence, $V_j$ and $V_{j+1}$ must be adjacent
globally.

Moreover, the arrowhead at $V_j$ in the local edge is globally
sound by \cref{lemma:local-mark-sound-sigma}. Repeating this
argument along the path establishes all consecutive adjacencies
and their corresponding arrowheads.

It remains to verify that the path is uncovered globally.
For every $0\leq j\leq k-1$, the vertices $V_j$ and $V_{j+2}$
are non-adjacent in $\LocalP[X]$. Hence, there exists a
separating set contained in $\MBplus(X)$. The same conditional
independence holds in the global distribution, so $V_j$ and
$V_{j+2}$ cannot be adjacent in the global $\sigma$-MAG.
Therefore, every consecutive triple on $\pi$ remains unshielded
globally.

Consequently, the same uncovered collider path
\[
X*\!\to V_1\leftrightarrow\cdots
\leftrightarrow V_k\leftarrow\!\!*Y
\]
is present in $\PAG$.

$(\Leftarrow)$ Conversely, suppose that the uncovered collider
path
\[
\pi=
\langle
V_0(=X),V_1,\ldots,V_k,V_{k+1}(=Y)
\rangle
\]
is present in the global $\sigma$-PAG $\PAG$.

Every consecutive pair $V_j,V_{j+1}$ is adjacent in the global
$\sigma$-MAG. Hence, by maximality, no conditioning set in
$\vars[O]\setminus\{V_j,V_{j+1}\}$ $m$-separates them.
In particular, no subset of $\MBplus(X)$ separates them.
Therefore, every consecutive pair on $\pi$ remains adjacent in
$\LocalP[X]$.

We next show that every consecutive triple remains unshielded
and collider-oriented locally.

For the first triple
$\langle X,V_1,V_2\rangle$, $X$ and $V_2$ are non-adjacent
globally. By \cref{lemma:mb-local-separation}, there exists a
set $\vars[S]$ contained in $\MB(X)$ that $m$-separates $X$ and $V_2$.
Hence, $X$ and $V_2$ are non-adjacent in $\LocalP[X]$.
Furthermore, $V_1$ does not belong
to the corresponding separating set $\vars[S]$; otherwise, $\vars[S]$ cannot $m$-separate $X$ and $V_2$. Therefore,
$\langle X,V_1,V_2\rangle$ is identified as an unshielded
collider in $\LocalP[X]$.

Now consider an interior triple
$\langle V_{j-1},V_j,V_{j+1}\rangle$.
Since the path is uncovered globally, $V_{j-1}$ and
$V_{j+1}$ are non-adjacent. At least one of these two vertices
is not anterior to the other; denote it by $A$ and the other
by $B$. Applying
\cref{lemma:arrow-collider-separator-sigma} gives a separating
set
\[
\vars[Z]
\subseteq
\ArrColl(A,\sigmaMAG).
\]
Since both $V_{j-1}$ and $V_{j+1}$ lie on the bidirected
portion of the collider path, the prefix of $\pi$ from $X$ to
$A$ is an arrow-collider path that is into $A$. Hence,
\cref{lemma:arrow-collider-mb-sigma} gives
$\vars[Z]\subseteq\MB(X)$.
Thus, $V_{j-1}$ and $V_{j+1}$ are
non-adjacent in $\LocalP[X]$, and their separating set $\vars[Z]$ does not
contain $V_j$. Hence,
$\langle V_{j-1},V_j,V_{j+1}\rangle$ is identified as an
unshielded collider in $\LocalP[X]$.

The last triple is handled analogously. If the last edge is
bidirected, the same argument applies directly. If it is of the
form $V_k\leftarrow Y$, then
$V_{k-1}\notin\Ant(Y,\sigmaMAG)$; otherwise, concatenating an
anterior path from $V_{k-1}$ to $Y$ with $Y\to V_k$ would
contradict the bidirected edge $V_{k-1}\leftrightarrow V_k$.
Thus, \cref{lemma:arrow-collider-separator-sigma} can again be
applied with $A=V_{k-1}$.

Therefore, every consecutive triple on $\pi$ appears as the same
unshielded collider in $\LocalP[X]$. Hence,
\[
X*\!\to V_1\leftrightarrow\cdots
\leftrightarrow V_k\leftarrow\!\!*Y
\]
is identified in $\LocalP[X]$.
\end{proof}

\subsection{Proofs of \cref{thm:mb-local-sound-info,cor:mb-local-collider-at-x}}

\begin{proof}[Proof of \cref{thm:mb-local-sound-info}]
For any adjacent pair $A,B\in\MBplus(X)$ in $\LocalP[X]$,
if the edge between $A$ and $B$ is also present in $\PAG$,
the claim on endpoint marks follows directly from
\cref{lemma:local-mark-sound-sigma}.
\end{proof}

\begin{proof}[Proof of \cref{cor:mb-local-collider-at-x}]
By \cref{thm:mb-local-sound-info}, both edges incident to $X$
and their arrowheads at $X$ are present in $\PAG$.
Since $A$ and $B$ are non-adjacent in $\LocalP[X]$, there
exists a separating set contained in
$\MBplus(X)\setminus\{A,B\}$. The same conditional
independence holds in the global distribution, so $A$ and $B$
are also non-adjacent in $\PAG$. Thus, the collider remains
unshielded.
\end{proof}

\subsection{Proof of \cref{thm:method-sound-complete}}

\begin{lemma}[Acyclic representation of the global $\sigma$-MAG]
\label{lemma:acyclic-mag-representation}

Let $\DG$ be the underlying directed graph over
$\vars=\vars[O]\mathbin{\dot\cup}\vars[L]$, and let
$\sigmaMAG$ be its corresponding $\sigma$-MAG over
$\vars[O]$. Then there exists a DAG
$\DG^{\mathrm{acy}}$ on the same vertex set and with the
same observed--latent partition such that the MAG
$\MAG^{\mathrm{acy}}$ induced by
$\DG^{\mathrm{acy}}$ over $\vars[O]$ satisfies
\[
    \mathrm{IM}_{m}(\sigmaMAG)
    =
    \mathrm{IM}_{m}(\MAG^{\mathrm{acy}}).
\]
Moreover, $\MAG^{\mathrm{acy}}$ contains no undirected
edges.

\end{lemma}

\begin{proof}
Let $\DG^{\mathrm{acy}}$ be a DAG
$\sigma$-acyclification of $\DG$ (\cref{def:sigma-acyclification}). By \cref{lem:acyclification-equivalence},
$\mathrm{IM}_{\sigma}(\DG)
=
\mathrm{IM}_{d}(\DG^{\mathrm{acy}})$.
Restricting both models to $\vars[O]$ gives the same
conditional independence relations among the observed
variables.

Let $\MAG^{\mathrm{acy}}$ be the MAG induced by
$\DG^{\mathrm{acy}}$ over $\vars[O]$. By the standard
latent-projection property,
$\mathrm{IM}_{m}(\MAG^{\mathrm{acy}})$ equals the
$d$-separation model of $\DG^{\mathrm{acy}}$ restricted to
$\vars[O]$. Likewise, since $\sigmaMAG$ represents $\DG$
over $\vars[O]$, its $m$-separation model equals the
$\sigma$-separation model of $\DG$ restricted to
$\vars[O]$. Hence
$\mathrm{IM}_{m}(\sigmaMAG)
=
\mathrm{IM}_{m}(\MAG^{\mathrm{acy}})$.

Finally, since $\DG^{\mathrm{acy}}$ is a DAG and selection
bias is absent, its induced MAG contains only directed and
bidirected edges, and therefore has no undirected edges.
\end{proof}

Since $\sigmaMAG$ and $\MAG^{\mathrm{acy}}$ induce the same
independence model, FCI receives exactly the same oracle CI
information in the two representations and therefore returns
the same partial graph. By
\cref{appendix:fci-sigma-mag-soundness-completeness}, this
common output is the global $\sigma$-PAG $\PAG$ associated
with $\sigmaMAG$.

\begin{proof}[Proof of \cref{thm:method-sound-complete}]

We first establish soundness. For each processed vertex $X$,
\cref{thm:localP-adjacencies} guarantees that the preserved
adjacencies incident to $X$ agree with those in the global
$\sigma$-PAG $\PAG$, while
\cref{thm:mb-local-sound-info,thm:mb-local-uncover-collider-path}
guarantee the soundness of the preserved endpoint marks and
uncovered collider information. Moreover, all separating sets
supplied to \textsc{OrientPAG} correspond to valid CI relations
in $P_{\vars[O]}$. Since the orientation rules are sound, every
newly oriented endpoint is also consistent with $\PAG$.
Therefore, $\widehat{\PAG}$ is sound with respect to $\PAG$.

For completeness, let $\MAG^{\mathrm{acy}}$ be the MAG given
by \cref{lemma:acyclic-mag-representation}. By construction, $\MAG^{\mathrm{acy}}$ and the underlying
$\sigma$-MAG $\sigmaMAG$ are $m$-Markov equivalent and
therefore correspond to the same PAG. Moreover,
$\MAG^{\mathrm{acy}}$ contains no undirected edges, so the
problem reduces to the acyclic setting considered by
\citet{xie2024local} and \citet{li2026locals}.

In particular, the MB-based sequential expansion together with
the selective \textsc{UpdateNext}, which retains only
unprocessed vertices having a potentially anterior path to
$T$, preserves all target-specific information needed for
global discovery. Hence, by Theorem~4 of \citet{li2026locals} and Theorem~3 of \citet{xie2024local}, \method with exactly this potentially-anterior update rule is complete; thus, the sequential
procedure recovers the target-specific structure returned by
global FCI for $\MAG^{\mathrm{acy}}$.

Finally, since $\MAG^{\mathrm{acy}}$ and $\sigmaMAG$ are
$m$-Markov equivalent, FCI receives the same oracle CI model
and therefore returns the same partial graph for both.
By \cref{appendix:fci-sigma-mag-soundness-completeness}, this
graph is precisely the global $\sigma$-PAG $\PAG$.
Thus, the output of \method is complete with respect to
$\PAG$.

\end{proof}

\section{Soundness and Completeness of $\sigma$-FCI for $\sigma$-MAGs}
\label{appendix:fci-sigma-mag-soundness-completeness}

In this section, we establish the soundness and completeness of
$\sigma$-FCI with respect to the $m$-Markov equivalence class of
$\sigma$-MAGs. Specifically, we show that the output of
$\sigma$-FCI is exactly the $\sigma$-PAG representing the
$m$-Markov equivalence class of the corresponding $\sigma$-MAG.

For the theoretical analysis, we work at the level of the underlying
DMG introduced in \cref{appendix:background}, rather than directly
with a DG containing latent variables. This is because marginalizing
latent variables in a DG yields a DMG through latent projection, so
the relevant graphical relations among the observed variables can be
studied directly on the resulting DMG. Moreover, the soundness and
completeness results of \citet{mooij2020cycles}, as well as the
representation and Markov equivalence results of
\citet{yao2025sigmamag}, are formulated in terms of DMGs.

Here, $\sigma$-FCI refers to FCI applied to a
$\sigma$-independence model. \citet{mooij2020cycles} established the
soundness and completeness of FCI in the $\sigma$-separation setting
for DMGs in the absence of selection bias, while
\citet{yao2025sigmamag} characterized the representation and
$m$-Markov equivalence of $\sigma$-MAGs. Our analysis connects these
two results to establish the corresponding soundness and completeness
guarantees for $\sigma$-MAGs.

For a $\sigma$-MAG $\sigmaMAG$, let
\[
[\sigmaMAG]_m
=
\{
\sigmaMAG':
\sigmaMAG'\text{ is $m$-Markov equivalent to }\sigmaMAG
\}.
\]
For a DMG $\DMG$, let
\[
[\DMG]_{\sigma}
=
\{
\DMG':
\DMG'\text{ is $\sigma$-Markov equivalent to }\DMG
\}.
\]

\begin{lemma}[Theorems~3 and~4 in \cite{yao2025sigmamag}]
\label{lem:sigma-mag-equivalence}
Let $\g_1$ and $\g_2$ be two DMGs over $\vars[O]$, and let
$\sigmaMAG_1$ and $\sigmaMAG_2$ be their corresponding
$\sigma$-MAGs. Then
\[
\g_1\text{ is $\sigma$-Markov equivalent to }\g_2
\quad\Longleftrightarrow\quad
\sigmaMAG_1\text{ is $m$-Markov equivalent to }\sigmaMAG_2.
\]
\end{lemma}

\begin{lemma}[Theorem~1 in \cite{mooij2020cycles}]
\label{lem:fci-completeness}
Let $\DMG$ be a DMG over $\vars[O]$, and let
\[
\PAG
=
\PAG_{\mathrm{FCI}}
\bigl(\mathrm{IM}_{\sigma}(\DMG)\bigr),
\]
where $\mathrm{IM}_{\sigma}(\DMG)$ denotes the set of all
$\sigma$-separations entailed by $\DMG$.
Then FCI is sound, arrowhead complete, tail complete, and
Markov complete in the $\sigma$-separation setting. In particular,
for any distinct $X,Y\in\vars[O]$:
\begin{enumerate}[leftmargin=18pt,itemsep=0pt,topsep=0pt,
                  parsep=0pt,label=(\roman*)]
    \item if $\PAG$ has an arrowhead at $X$ on the edge
    between $X$ and $Y$, then
    \[
    X\notin\An(Y,\DMG);
    \]

    \item if $\PAG$ contains $X\to Y$, then
    \[
    X\in\An(Y,\DMG);
    \]

    \item if
    \[
    X\notin\An(Y,\DMG')
    \quad\text{for every }
    \DMG'\in[\DMG]_{\sigma},
    \]
    then $\PAG$ has an arrowhead at $X$;

    \item if
    \[
    X\in\An(Y,\DMG')
    \quad\text{for every }
    \DMG'\in[\DMG]_{\sigma},
    \]
    then $\PAG$ has a tail at $X$.
\end{enumerate}
\end{lemma}

\begin{lemma}
\label{lem:endpoint-ancestry}
Let $\DMG$ be a DMG over $\vars[O]$ and let $\sigmaMAG$ be its
corresponding $\sigma$-MAG. For any adjacent vertices
$X,Y\in\vars[O]$,
\[
\begin{aligned}
\text{$\sigmaMAG$ has an arrowhead at $X$ on $X\leftarrow\!\!*Y$}
&\iff X\notin\An(Y,\DMG),\\
\text{$\sigmaMAG$ has a tail at $X$ on $X\mathrel{\--\!\!*}Y$}
&\iff X\in\An(Y,\DMG).
\end{aligned}
\]
\end{lemma}

\begin{proof}[Proof of \cref{lem:endpoint-ancestry}]
By Definition~5 of \citet{yao2025sigmamag}, the result follows
directly from the endpoint semantics of a $\sigma$-MAG.
\end{proof}

\begin{lemma}
\label{lem:invariant-endpoints}
Let $\DMG$ be a DMG over $\vars[O]$, and let $\sigmaMAG$ be its
corresponding $\sigma$-MAG. For any adjacent vertices
$X,Y\in\vars[O]$ in $\sigmaMAG$,
\[
\begin{aligned}
&\text{every }
\sigmaMAG'\in[\sigmaMAG]_m
\text{ has an arrowhead at $X$ on $X\leftarrow\!\!*Y$}\\
&\qquad\Longleftrightarrow
X\notin\An(Y,\DMG')
\quad\text{for every }
\DMG'\in[\DMG]_{\sigma},
\end{aligned}
\]
and
\[
\begin{aligned}
&\text{every }
\sigmaMAG'\in[\sigmaMAG]_m
\text{ has a tail at $X$ on $X\mathrel{\--\!\!*}Y$}\\
&\qquad\Longleftrightarrow
X\in\An(Y,\DMG')
\quad\text{for every }
\DMG'\in[\DMG]_{\sigma}.
\end{aligned}
\]
\end{lemma}

\begin{proof}[Proof of \cref{lem:invariant-endpoints}]
We prove the first equivalence; the second follows analogously.

Suppose first that every member of $[\sigmaMAG]_m$ has an
arrowhead at $X$. Furthermore, suppose that there exists
$\DMG'\in[\DMG]_{\sigma}$ such that
$X\in\An(Y,\DMG')$.
By \cref{lem:sigma-mag-equivalence}, its corresponding
$\sigma$-MAG $\sigmaMAG'$ belongs to $[\sigmaMAG]_m$.
By \cref{lem:endpoint-ancestry}, $\sigmaMAG'$ has a tail at $X$,
i.e., $X\mathrel{\--\!\!*}Y$ in $\sigmaMAG'$. This contradicts
the assumption that every member of $[\sigmaMAG]_m$ has an
arrowhead at $X$. Hence,
\[
X\notin\An(Y,\DMG')
\quad\text{for every }\DMG'\in[\DMG]_{\sigma}.
\]

Conversely, suppose that
\[
X\notin\An(Y,\DMG')
\quad\text{for every }\DMG'\in[\DMG]_{\sigma}.
\]
Furthermore, suppose that there exists
$\sigmaMAG'\in[\sigmaMAG]_m$ that has a tail at $X$.
By \cref{lem:sigma-mag-equivalence}, its underlying DMG
$\DMG'$ belongs to $[\DMG]_{\sigma}$.
By \cref{lem:endpoint-ancestry}, $X$ is an ancestor of $Y$ in
$\DMG'$. This contradicts the assumption that
$X\notin\An(Y,\DMG')$ for every member of
$[\DMG]_{\sigma}$.

Replacing arrowheads and non-ancestry by tails and ancestry gives
the second equivalence.
\end{proof}

\begin{theorem}[Soundness and completeness of $\sigma$-FCI for $\sigma$-MAGs]
\label{theo:fci-sigma-mag}
Let $\DMG$ be a DMG over $\vars[O]$, let $\sigmaMAG$ be its
corresponding $\sigma$-MAG, and let
\[
\PAG
=
\PAG_{\mathrm{FCI}}
\bigl(\mathrm{IM}_{\sigma}(\DMG)\bigr).
\]
Then $\PAG$ is the $\sigma$-PAG representing
$[\sigmaMAG]_m$. Consequently, $\sigma$-FCI is sound and complete
with respect to the $m$-Markov equivalence class of $\sigma$-MAGs.
\end{theorem}

\begin{proof}[Proof of \cref{theo:fci-sigma-mag}]
By the soundness of FCI and Definition~5 of
\citet{yao2025sigmamag}, $X$ and $Y$ are adjacent in $\PAG$
if and only if they are adjacent in $\sigmaMAG$.
Since $m$-Markov equivalent $\sigma$-MAGs have the same
adjacencies, $\PAG$ has exactly the adjacencies shared by all
members of $[\sigmaMAG]_m$.

For endpoint marks, by \cref{lem:invariant-endpoints}, an
arrowhead at $X$ is invariant over $[\sigmaMAG]_m$ if and only if
$X\notin\An(Y,\DMG')$ for every
$\DMG'\in[\DMG]_{\sigma}$. By the soundness and arrowhead
completeness of FCI in \cref{lem:fci-completeness}, this holds if
and only if $\PAG$ has an arrowhead at $X$.

Similarly, by \cref{lem:invariant-endpoints}, a tail at $X$ is
invariant over $[\sigmaMAG]_m$ if and only if
$X\in\An(Y,\DMG')$ for every $\DMG'\in[\DMG]_{\sigma}$.
By the soundness and tail completeness of FCI in
\cref{lem:fci-completeness}, this holds if and only if $\PAG$
has a tail at $X$.

Therefore, $\PAG$ contains exactly the adjacencies and endpoint
marks that are invariant over $[\sigmaMAG]_m$, while every
non-invariant endpoint remains a circle. By
\cref{def:sigma-pag}, $\PAG$ is the $\sigma$-PAG
representing $[\sigmaMAG]_m$.
\end{proof}

Although $\sigma$-MAGs may contain undirected edges, as do standard MAGs in the presence of selection bias, obtaining the complete $\sigma$-PAG does not require the additional orientation rules introduced specifically for selection bias. Once R0 has been applied to orient the initial collider structures,
rules R1--R4, R8a, R9, and R10 suffice in our setting. This naturally raises the question of why the additional rules for undirected edges are unnecessary in this setting. The following lemma provides the key insight: the tails on an
undirected edge in a $\sigma$-MAG are not invariant over its
$m$-Markov equivalence class.

\begin{lemma}[Non-invariance of tails on undirected edges]
\label{lem:undirected-tail-noninvariant}
Let $\DMG$ be a DMG over $\vars[O]$, and let $\sigmaMAG$ be its
corresponding $\sigma$-MAG. Suppose that
$X\mathrel{\--}Y$ is an edge in $\sigmaMAG$. Then there exist
$\sigmaMAG_X,\sigmaMAG_Y\in[\sigmaMAG]_m$ such that
$Y\to X$ is in $\sigmaMAG_X$ and $X\to Y$ is in
$\sigmaMAG_Y$. Consequently, neither tail on an undirected edge
is invariant over $[\sigmaMAG]_m$.
\end{lemma}

\begin{proof}[Proof of \cref{lem:undirected-tail-noninvariant}]
Since $X\mathrel{\--}Y$ is present in $\sigmaMAG$, both endpoints
of the edge are tails. By \cref{lem:endpoint-ancestry},
$X\in\An(Y,\DMG)$ and $Y\in\An(X,\DMG)$. Hence, $X$ and $Y$
belong to the same strongly connected component of $\DMG$.

Consider an acyclification $\DMG_X$ of $\DMG$. Within the
strongly connected component containing $X$ and $Y$, choose a
fully connected DAG whose topological ordering places $Y$ before
$X$. Such an acyclification exists because a strongly connected
component can be replaced by an arbitrary fully connected DAG
\citep{mooij2020cycles}. Therefore, $Y\to X$ is in $\DMG_X$.
Since $\DMG_X$ is acyclic, we have
$Y\in\An(X,\DMG_X)$ and $X\notin\An(Y,\DMG_X)$.

Let $\sigmaMAG_X$ be the corresponding $\sigma$-MAG of
$\DMG_X$. By \cref{lem:endpoint-ancestry}, the endpoint at $Y$
is a tail and the endpoint at $X$ is an arrowhead. Hence,
$Y\to X$ is in $\sigmaMAG_X$.
Moreover, since $\DMG_X$ is an acyclification of $\DMG$,
\cref{lem:acyclification-equivalence} gives
$\DMG_X\in[\DMG]_{\sigma}$. By
\cref{lem:sigma-mag-equivalence}, it follows that
$\sigmaMAG_X\in[\sigmaMAG]_m$.

Analogously, choose an acyclification $\DMG_Y$ in which the
topological ordering of the same strongly connected component
places $X$ before $Y$. Then $X\to Y$ is in $\DMG_Y$. Let
$\sigmaMAG_Y$ be its corresponding $\sigma$-MAG. By
\cref{lem:endpoint-ancestry}, $X\to Y$ is in $\sigmaMAG_Y$.
Since $\DMG_Y\in[\DMG]_{\sigma}$, 
\cref{lem:sigma-mag-equivalence} further gives
$\sigmaMAG_Y\in[\sigmaMAG]_m$.

Thus, for either endpoint of the undirected edge
$X\mathrel{\--}Y$, there exists a member of $[\sigmaMAG]_m$ in
which that endpoint is an arrowhead. Hence, neither tail is
invariant over $[\sigmaMAG]_m$.
\end{proof}

\begin{lemma}[Proposition~2 in \cite{mooij2020cycles}]
\label{lem:acyclification-equivalence}
Let $\DMG$ be a DMG over $\vars[O]$, and let $\DMG'$ be any
acyclification of $\DMG$. Then
\[
\mathrm{IM}_{\sigma}(\DMG)
=
\mathrm{IM}_{\sigma}(\DMG')
=
\mathrm{IM}_{d}(\DMG').
\]
In particular, $\DMG'$ is $\sigma$-Markov equivalent to $\DMG$,
i.e., $\DMG'\in[\DMG]_{\sigma}$.
\end{lemma}

\section{Algorithmic Details}

\subsection{Orientation Rules}
\label{app:orientation-rules}
Let $\Sepsets$ denote the collection of all conditional independence relations identified during the local learning process. A separator $\Sepset(X, Y)$ between two variables $X$ and $Y$ recorded in $\Sepsets$ implies that there is no edge between $X$ and $Y$ in the learned graph.

\Cref{alg:orient-pag} summarizes the orientation rules
of \citet{zhang2008completeness} used by \method.
The algorithm applies these rules repeatedly until no further
endpoint marks can be oriented.

\begin{algorithm}[H]
\caption{\textsc{OrientPAG}}
\label{alg:orient-pag}
\small
\begin{algorithmic}[1]
\REQUIRE A PAG $\PAG$ and a collection of separating sets $\Sepsets$.
\ENSURE The oriented PAG $\PAG$.

\STATE Initialize $\PAG$ with the current skeleton and existing edge marks. 
\REPEAT

    \STATE \textbf{Rule 1.}
    If $X *\!\!\rightarrow Y \circ\!\!-\!\!* Z$, $\Sepset(X,Z)\in\Sepsets$, and $Y\in\Sepset(X,Z)$, then orient the triple as $X *\!\!\rightarrow Y \rightarrow Z$.

    \STATE \textbf{Rule 2.}
    If $X\rightarrow Y *\!\!\rightarrow Z$ or $X *\!\!\rightarrow Y\rightarrow Z$, and $X *\!\!-\!\circ Z$, then orient $X *\!\!-\!\circ Z$ as $X *\!\!\rightarrow Z$.

    \STATE \textbf{Rule 3.}
    If $X *\!\!\rightarrow Y \leftarrow\!\!* Z$, $X *\!\!-\!\circ W \circ\!\!-\!\!* Z$, $W *\!\!-\!\circ Y$, $\Sepset(X,Z)\in\Sepsets$, and $W\in\Sepset(X,Z)$, then orient $W *\!\!-\!\circ Y$ as $W *\!\!\rightarrow Y$.

    \STATE \textbf{Rule 4.} \IF{there exists a discriminating path $\pi=\langle W,\ldots,X,Y,Z\rangle$ between $W$ and $Z$ for $Y$, $Y\circ\!\!-\!\!* Z$, and $\Sepset(W,Z)\in\Sepsets$} \IF{$Y\in\Sepset(W,Z)$} \STATE Orient $Y\circ\!\!-\!\!* Z$ as $Y\rightarrow Z$. \ELSE \STATE Orient the triple $\langle X,Y,Z\rangle$ as $X\leftrightarrow Y\leftrightarrow Z$. \ENDIF \ENDIF

    \STATE \textbf{Rule 8a.}
    If $X\rightarrow Y\rightarrow Z$ and $X\circ\!\!\rightarrow Z$, then orient $X\circ\!\!\rightarrow Z$ as $X\rightarrow Z$.

    \STATE \textbf{Rule 9.}
    If $X\circ\!\!\rightarrow Z$ and $p=\langle X,Y,W,\ldots,Z\rangle$ is an uncovered potentially directed path from $X$ to $Z$ such that $\Sepset(Z,Y)\in\Sepsets$ and $X\in\Sepset(Z,Y)$, then orient $X\circ\!\!\rightarrow Z$ as $X\rightarrow Z$.

    \STATE \textbf{Rule 10.}
    Suppose $X\circ\!\!\rightarrow Z$, $Y\rightarrow Z\leftarrow W$, $\pi_1$ is an uncovered potentially directed path from $X$ to $Y$, and $\pi_2$ is an uncovered potentially directed path from $X$ to $W$. Let $U$ be the vertex adjacent to $X$ on $\pi_1$ ($U$ could be $Y$) and let $V$ be the vertex adjacent to $X$ on $\pi_2$ ($V$ could be $W$). If $U$ and $V$ are distinct, $\Sepset(U,V)\in\Sepsets$, and $X\in\Sepset(U,V)$, then orient $X\circ\!\!\rightarrow Z$ as $X\rightarrow Z$.

\UNTIL{no rule can further orient any edge mark in $\PAG$}

\STATE \textbf{return} $\PAG$.
\end{algorithmic}
\end{algorithm}

\FloatBarrier

\subsection{\textsc{MBLearn}: Markov Blanket Discovery}
\label{app:mb-learn}

For Markov blanket discovery, we use the Total Conditioning (TC) algorithm~\citep{pellet2008using}, implemented in the \textit{rcd} package~\citep{mokhtarian2025recursive}; see~\cref{alg:mb_alg}.

\begin{algorithm}[H]
\caption{\textsc{MBLearn}}
\label{alg:mb_alg}
\begin{algorithmic}[1]
\REQUIRE Target variable $X$, observed distribution
$P_{\vars[O]}$, and observed variable set $\vars[O]$.

\STATE Initialize: $\MB(X, P_{\vars[O]}) \leftarrow \emptyset$

\FOR{each $Y \in \mathbf{O} \setminus \{X\}$}
    \IF{$X \nCI Y \mid \mathbf{O} \setminus \{X,Y\}$}
        \STATE $\MB(X, P_{\vars[O]}) \leftarrow \MB(X, P_{\vars[O]}) \cup \{Y\}$
    \ENDIF
\ENDFOR

\STATE $\MBplus(X, P_{\vars[O]})\leftarrow \{X\} \cup \MB(X, P_{\vars[O]})$

\ENSURE $\MBplus(X, P_{\vars[O]})$
\end{algorithmic}
\end{algorithm}

\section{Experimental Details and Additional Results}
\label{Appendix:Experiments}

\subsection{Baseline Implementations and Experimental Setup}
\label{app:supplementary-baseline-methods}

For all compared methods, we use the default hyperparameter
settings provided by their official or publicly available
implementations, unless otherwise stated. For
conditional-independence-test-based methods, the same
significance level $\alpha=0.01$ is used throughout all
experiments to ensure comparability across methods. The
implementations used for the compared methods are summarized
in \cref{tab:baseline-code-source}. All experiments are conducted on a machine equipped with an
Apple M5 Pro CPU and 24 GB RAM.

\begin{table}[htp!]
\centering
\caption{Implementation sources of the compared methods.}
\label{tab:baseline-code-source}
\small
\setlength{\tabcolsep}{5pt}
\renewcommand{\arraystretch}{1.1}
\begin{tabular}{@{}ll@{}}
\toprule
Method & Code Source \\
\midrule
$\sigma$-FCI
& \url{https://github.com/cmu-phil/causal-learn} \\
L-MARVEL
& \url{https://github.com/ban-epfl/rcd} \\
MB-by-MB
& \url{https://github.com/kuiy/pyCausalFS} \\
CMB
& \url{https://github.com/kuiy/pyCausalFS} \\
LatentLCD
& \url{https://github.com/z-dragonl/Causal-Learner} \\
MMB-by-MMB
& \url{https://github.com/fengxie009/MMB-by-MMB} \\
\bottomrule
\end{tabular}
\end{table}

\subsection{Evaluation Metrics}
\label{app:supplementary-evaluation-metrics}

We follow the evaluation protocol used in prior work~\citep{li2026locals,xie2024local}.
Let $\PAG$ and $\widehat{\PAG}$ denote the ground-truth
$\sigma$-PAG and the estimated graph, respectively, represented
using the same PAG matrix encoding. Since we focus on
target-specific causal discovery, structural accuracy is
evaluated only on the entries associated with the target
variable $T$. Specifically, define
\[
\Omega_T
=
\{(T,V):V\in\vars[O]\setminus\{T\}\}
\cup
\{(V,T):V\in\vars[O]\setminus\{T\}\}.
\]
Thus, $\Omega_T$ contains the target row and target column,
excluding the diagonal entry $(T,T)$. A nonzero entry
represents an endpoint mark, whereas a zero entry indicates
the absence of an edge.

\paragraph{Endpoint-Mark Precision, Recall, and F1.}
We evaluate endpoint marks at the entry level. A predicted
mark is counted as correct only if it is nonzero and exactly
matches the corresponding ground-truth mark. Let
\[
\mathrm{TP}_{\mathrm{mark}}
=
\sum_{(i,j)\in\Omega_T}
\mathbb{I}\!\left[
\widehat{\PAG}(i,j)\neq 0
\;\land\;
\widehat{\PAG}(i,j)=\PAG(i,j)
\right].
\]
The mark-level Precision and Recall are then defined as
\[
\mathrm{Precision}
=
\frac{\mathrm{TP}_{\mathrm{mark}}}
{\sum_{(i,j)\in\Omega_T}
\mathbb{I}\!\left[\widehat{\PAG}(i,j)\neq 0\right]},
\qquad
\mathrm{Recall}
=
\frac{\mathrm{TP}_{\mathrm{mark}}}
{\sum_{(i,j)\in\Omega_T}
\mathbb{I}\!\left[\PAG(i,j)\neq 0\right]}.
\]
Their harmonic mean gives
\[
\mathrm{F1}
=
\frac{2\cdot\mathrm{Precision}\cdot\mathrm{Recall}}
{\mathrm{Precision}+\mathrm{Recall}}.
\]
If the denominator of any metric is zero, the corresponding
score is set to zero.

\paragraph{Local Structural Hamming Distance.}
We further use a target-specific version of Structural Hamming
Distance (SHD), termed \emph{Local-SHD}, defined as
\[
\mathrm{Local\mbox{-}SHD}
=
\sum_{(i,j)\in\Omega_T}
\mathbb{I}\!\left[
\widehat{\PAG}(i,j)\neq\PAG(i,j)
\right].
\]
Local-SHD therefore counts the number of mismatched PAG
entries associated with the target, capturing errors due to
missing or false adjacencies as well as incorrect endpoint
marks. Lower Local-SHD indicates better target-specific
structural recovery.

\subsection{Additional Results on Random Structures}
\label{app:random-results}

\begin{table}[hpt!]
\centering
\caption{Results for $d=50$ with sample sizes $n\in\{1000,3000,5000\}$.
}
\label{tab:d50-sample-sizes}
\small
\setlength{\tabcolsep}{3.5pt}
\renewcommand{\arraystretch}{1.15}
\resizebox{\linewidth}{!}{%
\begin{tabular}{@{}lcccccc@{}}
\toprule
& \multicolumn{4}{c}{Structural Accuracy}
 & \multicolumn{2}{c}{Efficiency} \\
\cmidrule(lr){2-5}\cmidrule(l){6-7}
Method & Precision $\uparrow$ & Recall $\uparrow$ & F1 $\uparrow$
& Local SHD $\downarrow$ & Runtime $\downarrow$ & CI tests ($\times 10^3$) $\downarrow$ \\
\midrule
\multicolumn{7}{c}{Sample size $n=1000$} \\
\midrule
$\sigma$-FCI & $0.80 \pm 0.31$ & $0.78 \pm 0.30$ & $0.78 \pm 0.30$ & $1.00 \pm 1.45$ & $0.14 \pm 0.03$ & $3.54 \pm 0.601$ \\
L-MARVEL & $0.82 \pm 0.32$ & $0.82 \pm 0.32$ & $0.82 \pm 0.32$ & $0.70 \pm 1.26$ & $0.05 \pm 0.04$ & $1.77 \pm 0.691$ \\
MB-by-MB & $0.35 \pm 0.28$ & $0.53 \pm 0.34$ & $0.40 \pm 0.29$ & $4.80 \pm 3.11$ & $0.34 \pm 0.21$ & $3.19 \pm 2.34$ \\
CMB & $0.56 \pm 0.40$ & $0.57 \pm 0.40$ & $0.57 \pm 0.40$ & $1.90 \pm 1.68$ & $0.98 \pm 1.39$ & $10.70 \pm 16.20$ \\
MMB-by-MMB & $0.78 \pm 0.34$ & $0.78 \pm 0.34$ & $0.78 \pm 0.34$ & $0.87 \pm 1.36$ & $0.07 \pm 0.04$ & $0.38 \pm 0.23$ \\
LatentLCD & $0.78 \pm 0.27$ & $0.81 \pm 0.27$ & $0.80 \pm 0.27$ & $1.05 \pm 1.43$ & $0.38 \pm 0.29$ & $2.45 \pm 1.32$ \\
\midrule
\textbf{LoCL (ours)} & $\mathbf{0.85 \pm 0.27}$ & $\mathbf{0.85 \pm 0.27}$ & $\mathbf{0.85 \pm 0.27}$ & $\mathbf{0.60 \pm 1.10}$ & $\mathbf{0.03 \pm 0.10}$ & $\mathbf{0.17 \pm 0.15}$ \\
\midrule
\multicolumn{7}{c}{Sample size $n=3000$} \\
\midrule
$\sigma$-FCI & $0.84 \pm 0.27$ & $0.81 \pm 0.28$ & $0.82 \pm 0.27$ & $0.75 \pm 1.12$ & $0.17 \pm 0.06$ & $5.22 \pm 1.69$ \\
L-MARVEL & $0.80 \pm 0.37$ & $0.80 \pm 0.37$ & $0.80 \pm 0.37$ & $0.80 \pm 1.47$ & $0.11 \pm 0.08$ & $2.31 \pm 1.02$ \\
MB-by-MB & $0.32 \pm 0.27$ & $0.47 \pm 0.32$ & $0.36 \pm 0.25$ & $5.60 \pm 3.35$ & $0.94 \pm 0.58$ & $5.73 \pm 3.69$ \\
CMB & $0.57 \pm 0.35$ & $0.56 \pm 0.35$ & $0.56 \pm 0.34$ & $1.95 \pm 1.57$ & $2.11 \pm 2.97$ & $14.40 \pm 22.10$ \\
MMB-by-MMB & $0.80 \pm 0.34$ & $0.77 \pm 0.35$ & $0.78 \pm 0.34$ & $0.93 \pm 1.39$ & $0.13 \pm 0.06$ & $0.53 \pm 0.40$ \\
LatentLCD & $0.73 \pm 0.32$ & $0.74 \pm 0.31$ & $0.73 \pm 0.31$ & $1.35 \pm 1.57$ & $0.46 \pm 0.33$ & $4.00 \pm 2.12$ \\
\midrule
\textbf{LoCL (ours)} & $\mathbf{0.86 \pm 0.29}$ & $\mathbf{0.86 \pm 0.29}$ & $\mathbf{0.86 \pm 0.29}$ & $\mathbf{0.55 \pm 1.15}$ & $\mathbf{0.03 \pm 0.09}$ & $\mathbf{0.29 \pm 0.46}$ \\
\midrule
\multicolumn{7}{c}{Sample size $n=5000$} \\
\midrule
$\sigma$-FCI & $0.86 \pm 0.25$ & $0.86 \pm 0.25$ & $0.86 \pm 0.25$ & $0.55 \pm 1.00$ & $0.22 \pm 0.07$ & $6.77 \pm 1.95$ \\
L-MARVEL & $0.82 \pm 0.34$ & $0.82 \pm 0.34$ & $0.82 \pm 0.34$ & $0.80 \pm 1.64$ & $0.20 \pm 0.19$ & $3.05 \pm 2.01$ \\
MB-by-MB & $0.30 \pm 0.22$ & $0.56 \pm 0.36$ & $0.38 \pm 0.25$ & $6.55 \pm 4.10$ & $2.16 \pm 1.67$ & $9.71 \pm 8.01$ \\
CMB & $0.53 \pm 0.40$ & $0.56 \pm 0.43$ & $0.54 \pm 0.41$ & $2.05 \pm 1.79$ & $2.95 \pm 5.49$ & $16.80 \pm 34.60$ \\
MMB-by-MMB & $0.83 \pm 0.28$ & $0.83 \pm 0.28$ & $0.83 \pm 0.28$ & $0.67 \pm 1.11$ & $0.20 \pm 0.12$ & $0.77 \pm 0.61$ \\
LatentLCD & $0.70 \pm 0.32$ & $0.71 \pm 0.30$ & $0.70 \pm 0.31$ & $1.45 \pm 1.70$ & $0.51 \pm 0.27$ & $5.95 \pm 3.82$ \\
\midrule
\textbf{LoCL (ours)} & $\mathbf{0.90 \pm 0.19}$ & $\mathbf{0.90 \pm 0.19}$ & $\mathbf{0.90 \pm 0.19}$ & $\mathbf{0.40 \pm 0.75}$ & $\mathbf{0.03 \pm 0.09}$ & $\mathbf{0.36 \pm 0.49}$ \\
\bottomrule
\end{tabular}%
}
\par\smallskip
\begin{minipage}{0.98\textwidth}
\footnotesize
Note: $\uparrow$ indicates that a higher value is better, while $\downarrow$ indicates that a lower value is better.
The best result in each group is highlighted in bold. 
\end{minipage}
\end{table}

\begin{table}[hpt!]
\centering
\caption{Results for $d=100$ with sample sizes $n\in\{1000,3000,5000\}$.}
\label{tab:d100-sample-sizes}
\small
\setlength{\tabcolsep}{3.5pt}
\renewcommand{\arraystretch}{1.15}
\resizebox{\linewidth}{!}{%
\begin{tabular}{@{}lcccccc@{}}
\toprule
& \multicolumn{4}{c}{Structural Accuracy}
 & \multicolumn{2}{c}{Efficiency} \\
\cmidrule(lr){2-5}\cmidrule(l){6-7}
Method & Precision $\uparrow$ & Recall $\uparrow$ & F1 $\uparrow$
& Local SHD $\downarrow$ & Runtime $\downarrow$ & CI tests ($\times 10^3$) $\downarrow$ \\
\midrule
\multicolumn{7}{c}{Sample size $n=1000$} \\
\midrule
$\sigma$-FCI & $\mathbf{0.82 \pm 0.27}$ & $0.80 \pm 0.26$ & $0.81 \pm 0.26$ & $1.10 \pm 1.86$ & $0.48 \pm 0.08$ & $13.90 \pm 2.69$ \\
L-MARVEL & $0.74 \pm 0.39$ & $0.74 \pm 0.39$ & $0.74 \pm 0.39$ & $1.15 \pm 1.81$ & $0.17 \pm 0.12$ & $6.54 \pm 1.82$ \\
MB-by-MB & $0.25 \pm 0.28$ & $0.39 \pm 0.35$ & $0.29 \pm 0.29$ & $7.45 \pm 4.83$ & $0.98 \pm 0.73$ & $6.86 \pm 6.38$ \\
CMB & $0.46 \pm 0.40$ & $0.47 \pm 0.40$ & $0.47 \pm 0.40$ & $2.40 \pm 1.88$ & $6.90 \pm 9.62$ & $64.30 \pm 96.00$ \\
MMB-by-MMB & $0.80 \pm 0.45$ & $0.80 \pm 0.45$ & $0.80 \pm 0.45$ & $1.20 \pm 2.68$ & $0.34 \pm 0.41$ & $0.45 \pm 0.59$ \\
LatentLCD & $0.79 \pm 0.21$ & $0.80 \pm 0.19$ & $0.80 \pm 0.20$ & $0.90 \pm 1.02$ & $0.71 \pm 0.49$ & $9.28 \pm 6.75$ \\
\midrule
\textbf{LoCL (ours)} & $\mathbf{0.82 \pm 0.34}$ & $\mathbf{0.82 \pm 0.34}$ & $\mathbf{0.82 \pm 0.34}$ & $\mathbf{0.80 \pm 1.64}$ & $\mathbf{0.03 \pm 0.10}$ & $\mathbf{0.12 \pm 0.16}$ \\
\midrule
\multicolumn{7}{c}{Sample size $n=3000$} \\
\midrule
$\sigma$-FCI & $0.86 \pm 0.25$ & $0.84 \pm 0.26$ & $0.85 \pm 0.25$ & $0.65 \pm 1.04$ & $0.75 \pm 0.22$ & $20.30 \pm 4.90$ \\
L-MARVEL & $0.76 \pm 0.43$ & $0.76 \pm 0.43$ & $0.76 \pm 0.43$ & $1.05 \pm 1.93$ & $0.23 \pm 0.17$ & $7.09 \pm 2.16$ \\
MB-by-MB & $0.20 \pm 0.26$ & $0.39 \pm 0.36$ & $0.25 \pm 0.28$ & $8.35 \pm 4.52$ & $3.78 \pm 3.08$ & $18.50 \pm 16.60$ \\
CMB & $0.54 \pm 0.38$ & $0.55 \pm 0.38$ & $0.55 \pm 0.38$ & $2.00 \pm 1.78$ & $10.53 \pm 11.79$ & $59.00 \pm 73.50$ \\
MMB-by-MMB & $0.65 \pm 0.49$ & $0.65 \pm 0.49$ & $0.65 \pm 0.49$ & $1.80 \pm 2.68$ & $0.43 \pm 0.21$ & $0.68 \pm 0.73$ \\
LatentLCD & $0.68 \pm 0.32$ & $0.72 \pm 0.29$ & $0.70 \pm 0.31$ & $1.60 \pm 1.76$ & $0.89 \pm 0.61$ & $17.40 \pm 12.80$ \\
\midrule
\textbf{LoCL (ours)} & $\mathbf{0.90 \pm 0.31}$ & $\mathbf{0.90 \pm 0.31}$ & $\mathbf{0.90 \pm 0.31}$ & $\mathbf{0.60 \pm 1.85}$ & $\mathbf{0.03 \pm 0.09}$ & $\mathbf{0.13 \pm 0.21}$ \\
\midrule
\multicolumn{7}{c}{Sample size $n=5000$} \\
\midrule
$\sigma$-FCI & $0.83 \pm 0.30$ & $0.84 \pm 0.28$ & $0.83 \pm 0.29$ & $0.95 \pm 1.50$ & $0.80 \pm 0.36$ & $25.20 \pm 11.50$ \\
L-MARVEL & $0.89 \pm 0.29$ & $0.86 \pm 0.30$ & $0.87 \pm 0.29$ & $0.55 \pm 1.19$ & $0.45 \pm 0.37$ & $8.35 \pm 3.58$ \\
MB-by-MB & $0.19 \pm 0.26$ & $0.39 \pm 0.35$ & $0.24 \pm 0.27$ & $8.95 \pm 4.54$ & $8.89 \pm 6.95$ & $26.10 \pm 22.80$ \\
CMB & $0.44 \pm 0.35$ & $0.47 \pm 0.37$ & $0.45 \pm 0.36$ & $2.80 \pm 1.91$ & $22.27 \pm 22.38$ & $71.90 \pm 82.80$ \\
MMB-by-MMB & $0.85 \pm 0.34$ & $0.85 \pm 0.34$ & $0.85 \pm 0.34$ & $0.60 \pm 1.34$ & $0.63 \pm 0.31$ & $0.71 \pm 0.70$ \\
LatentLCD & $0.71 \pm 0.35$ & $0.74 \pm 0.31$ & $0.72 \pm 0.32$ & $1.65 \pm 1.90$ & $1.54 \pm 0.84$ & $33.80 \pm 20.20$ \\
\midrule
\textbf{LoCL (ours)} & $\mathbf{0.95 \pm 0.15}$ & $\mathbf{0.93 \pm 0.18}$ & $\mathbf{0.93 \pm 0.17}$ & $\mathbf{0.30 \pm 0.73}$ & $\mathbf{0.04 \pm 0.10}$ & $\mathbf{0.27 \pm 0.39}$ \\
\bottomrule
\end{tabular}%
}
\par\smallskip
\begin{minipage}{0.98\textwidth}
\footnotesize
Note: $\uparrow$ indicates that a higher value is better, while $\downarrow$ indicates that a lower value is better.
The best result in each group is highlighted in bold. 
\end{minipage}
\end{table}

\begin{table}[hpt!]
\centering
\caption{Results for $d=150$ with sample sizes $n\in\{1000,3000,5000\}$.}
\label{tab:d150-sample-sizes}
\small
\setlength{\tabcolsep}{3.5pt}
\renewcommand{\arraystretch}{1.15}
\resizebox{\linewidth}{!}{%
\begin{tabular}{@{}lcccccc@{}}
\toprule
& \multicolumn{4}{c}{Structural Accuracy}
 & \multicolumn{2}{c}{Efficiency} \\
\cmidrule(lr){2-5}\cmidrule(l){6-7}
Method & Precision $\uparrow$ & Recall $\uparrow$ & F1 $\uparrow$
& Local SHD $\downarrow$ & Runtime $\downarrow$ & CI tests ($\times 10^3$) $\downarrow$ \\
\midrule
\multicolumn{7}{c}{Sample size $n=1000$} \\
\midrule
$\sigma$-FCI & $0.81 \pm 0.32$ & $0.81 \pm 0.32$ & $0.81 \pm 0.32$ & $0.75 \pm 1.29$ & $0.93 \pm 0.18$ & $27.20 \pm 6.86$ \\
L-MARVEL & $0.86 \pm 0.31$ & $0.86 \pm 0.31$ & $0.86 \pm 0.31$ & $0.55 \pm 1.23$ & $0.23 \pm 0.13$ & $12.80 \pm 2.03$ \\
MB-by-MB & $0.14 \pm 0.17$ & $0.30 \pm 0.34$ & $0.18 \pm 0.20$ & $8.00 \pm 4.70$ & $1.46 \pm 0.96$ & $9.35 \pm 8.03$ \\
CMB & $0.46 \pm 0.42$ & $0.46 \pm 0.42$ & $0.46 \pm 0.42$ & $2.35 \pm 2.01$ & $3.60 \pm 4.79$ & $29.30 \pm 43.60$ \\
MMB-by-MMB & $0.75 \pm 0.43$ & $0.75 \pm 0.43$ & $0.75 \pm 0.43$ & $1.00 \pm 1.73$ & $1.65 \pm 1.64$ & $0.82 \pm 0.54$ \\
LatentLCD & $0.66 \pm 0.32$ & $0.70 \pm 0.30$ & $0.68 \pm 0.31$ & $1.70 \pm 1.81$ & $1.69 \pm 0.82$ & $29.10 \pm 18.00$ \\
\midrule
\textbf{LoCL (ours)} & $\mathbf{0.88 \pm 0.28}$ & $\mathbf{0.88 \pm 0.28}$ & $\mathbf{0.88 \pm 0.28}$ & $\mathbf{0.50 \pm 1.10}$ & $\mathbf{0.04 \pm 0.10}$ & $\mathbf{0.24 \pm 0.40}$ \\
\midrule
\multicolumn{7}{c}{Sample size $n=3000$} \\
\midrule
$\sigma$-FCI & $0.88 \pm 0.25$ & $0.89 \pm 0.24$ & $0.88 \pm 0.24$ & $0.55 \pm 1.10$ & $1.21 \pm 0.20$ & $35.20 \pm 6.65$ \\
L-MARVEL & $0.90 \pm 0.22$ & $0.90 \pm 0.22$ & $0.90 \pm 0.22$ & $0.40 \pm 0.88$ & $0.55 \pm 0.47$ & $16.10 \pm 5.53$ \\
MB-by-MB & $0.21 \pm 0.27$ & $0.40 \pm 0.38$ & $0.26 \pm 0.30$ & $8.60 \pm 6.56$ & $6.60 \pm 6.86$ & $26.30 \pm 33.00$ \\
CMB & $0.45 \pm 0.42$ & $0.46 \pm 0.42$ & $0.46 \pm 0.42$ & $2.45 \pm 2.04$ & $23.17 \pm 29.26$ & $102.00 \pm 156.00$ \\
MMB-by-MMB & $0.89 \pm 0.25$ & $0.89 \pm 0.25$ & $0.89 \pm 0.25$ & $0.44 \pm 1.01$ & $2.29 \pm 2.66$ & $0.89 \pm 0.82$ \\
LatentLCD & $0.67 \pm 0.28$ & $0.71 \pm 0.28$ & $0.68 \pm 0.28$ & $1.55 \pm 1.43$ & $2.04 \pm 1.45$ & $43.20 \pm 35.30$ \\
\midrule
\textbf{LoCL (ours)} & $\mathbf{0.95 \pm 0.17}$ & $\mathbf{0.95 \pm 0.17}$ & $\mathbf{0.95 \pm 0.17}$ & $\mathbf{0.20 \pm 0.70}$ & $\mathbf{0.03 \pm 0.10}$ & $\mathbf{0.15 \pm 0.19}$ \\
\midrule
\multicolumn{7}{c}{Sample size $n=5000$} \\
\midrule
$\sigma$-FCI & $0.84 \pm 0.24$ & $0.85 \pm 0.22$ & $0.84 \pm 0.23$ & $0.70 \pm 1.13$ & $1.41 \pm 0.36$ & $40.00 \pm 10.80$ \\
L-MARVEL & $0.94 \pm 0.18$ & $0.94 \pm 0.18$ & $0.94 \pm 0.18$ & $0.25 \pm 0.72$ & $0.64 \pm 0.63$ & $16.20 \pm 6.42$ \\
MB-by-MB & $0.15 \pm 0.16$ & $0.38 \pm 0.39$ & $0.21 \pm 0.21$ & $8.80 \pm 4.30$ & $19.88 \pm 19.15$ & $47.50 \pm 53.40$ \\
CMB & $0.40 \pm 0.42$ & $0.41 \pm 0.42$ & $0.40 \pm 0.42$ & $2.85 \pm 2.16$ & $62.44 \pm 67.22$ & $153.00 \pm 178.00$ \\
MMB-by-MMB & $0.86 \pm 0.25$ & $0.86 \pm 0.25$ & $0.86 \pm 0.25$ & $0.56 \pm 1.01$ & $3.07 \pm 3.46$ & $1.12 \pm 0.98$ \\
LatentLCD & $0.67 \pm 0.34$ & $0.71 \pm 0.28$ & $0.68 \pm 0.31$ & $1.85 \pm 2.03$ & $2.20 \pm 1.60$ & $57.90 \pm 50.90$ \\
\midrule
\textbf{LoCL (ours)} & $\mathbf{0.96 \pm 0.09}$ & $\mathbf{0.96 \pm 0.09}$ & $\mathbf{0.96 \pm 0.09}$ & $\mathbf{0.15 \pm 0.37}$ & $\mathbf{0.04 \pm 0.10}$ & $\mathbf{0.50 \pm 0.89}$ \\
\bottomrule
\end{tabular}%
}
\par\smallskip
\begin{minipage}{0.98\textwidth}
\footnotesize
Note: $\uparrow$ indicates that a higher value is better, while $\downarrow$ indicates that a lower value is better.
The best result in each group is highlighted in bold. 
\end{minipage}
\end{table}

\begin{table}[htbp]
\centering
\caption{Results for $d=500$ with sample sizes $n\in\{1000,3000,5000\}$.}
\label{tab:d500}
\small
\setlength{\tabcolsep}{3.5pt}
\renewcommand{\arraystretch}{1.10}
\resizebox{\linewidth}{!}{%
\begin{tabular}{@{}lcccccc@{}}
\toprule
& \multicolumn{4}{c}{Structural Accuracy} & \multicolumn{2}{c}{Efficiency} \\
\cmidrule(lr){2-5}\cmidrule(l){6-7}
Method & Precision $\uparrow$ & Recall $\uparrow$ & F1 $\uparrow$ & Local SHD $\downarrow$ & Runtime (s) $\downarrow$ & CI tests ($\times 10^3$) $\downarrow$ \\
\midrule
\multicolumn{7}{c}{Sample size $n=1000$} \\
\midrule
$\sigma$-FCI & $0.88 \pm 0.11$ & $0.85 \pm 0.14$ & $0.86 \pm 0.09$ & $1.00 \pm 0.73$ & $9.84 \pm 0.73$ & $208.28 \pm 26.28$ \\
L-MARVEL & $0.88 \pm 0.25$ & $0.88 \pm 0.25$ & $0.88 \pm 0.25$ & $0.75 \pm 1.33$ & $6.04 \pm 5.07$ & $195.56 \pm 78.48$ \\
MB-by-MB & $0.28 \pm 0.26$ & $0.46 \pm 0.33$ & $0.34 \pm 0.28$ & $7.95 \pm 4.52$ & $9.74 \pm 6.77$ & $33.00 \pm 35.98$ \\
CMB & $0.50 \pm 0.29$ & $0.50 \pm 0.28$ & $0.50 \pm 0.28$ & $3.25 \pm 2.17$ & $76.15 \pm 127.79$ & $443.63 \pm 904.09$ \\
MMB-by-MMB & $0.72 \pm 0.27$ & $0.69 \pm 0.25$ & $0.70 \pm 0.25$ & $1.67 \pm 1.22$ & $245.26 \pm 289.09$ & $1.16 \pm 0.85$ \\
LatentLCD & $0.56 \pm 0.27$ & $0.60 \pm 0.22$ & $0.58 \pm 0.25$ & $3.10 \pm 2.45$ & $12.40 \pm 10.92$ & $150.93 \pm 135.94$ \\
\midrule
\textbf{LoCL (ours)} & $\mathbf{0.92 \pm 0.14}$ & $\mathbf{0.92 \pm 0.14}$ & $\mathbf{0.92 \pm 0.13}$ & $\mathbf{0.60 \pm 0.99}$ & $\mathbf{0.47 \pm 0.02}$ & $\mathbf{0.13 \pm 0.16}$ \\
\midrule
\multicolumn{7}{c}{Sample size $n=3000$} \\
\midrule
$\sigma$-FCI & $0.85 \pm 0.24$ & $0.86 \pm 0.22$ & $0.85 \pm 0.22$ & $1.20 \pm 1.74$ & $12.72 \pm 2.31$ & $277.14 \pm 57.27$ \\
L-MARVEL & $0.90 \pm 0.13$ & $0.94 \pm 0.10$ & $0.91 \pm 0.10$ & $0.65 \pm 0.81$ & $117.16 \pm 177.43$ & $1105.54 \pm 1556.17$ \\
MB-by-MB & $0.26 \pm 0.24$ & $0.46 \pm 0.30$ & $0.32 \pm 0.25$ & $9.30 \pm 5.08$ & $71.78 \pm 62.38$ & $110.52 \pm 134.25$ \\
CMB & $0.51 \pm 0.24$ & $0.57 \pm 0.24$ & $0.53 \pm 0.23$ & $3.12 \pm 1.27$ & $491.00 \pm 594.47$ & $565.25 \pm 702.54$ \\
MMB-by-MMB & $0.87 \pm 0.22$ & $0.73 \pm 0.19$ & $0.79 \pm 0.18$ & $1.60 \pm 1.14$ & $153.80 \pm 151.41$ & $1.17 \pm 1.19$ \\
LatentLCD & $0.61 \pm 0.23$ & $0.71 \pm 0.21$ & $0.65 \pm 0.21$ & $2.80 \pm 1.82$ & $21.78 \pm 16.95$ & $327.95 \pm 275.92$ \\
\midrule
\textbf{LoCL (ours)} & $\mathbf{0.97 \pm 0.06}$ & $\mathbf{0.96 \pm 0.09}$ & $\mathbf{0.97 \pm 0.07}$ & $\mathbf{0.25 \pm 0.55}$ & $\mathbf{0.48 \pm 0.03}$ & $\mathbf{0.25 \pm 0.51}$ \\
\midrule
\multicolumn{7}{c}{Sample size $n=5000$} \\
\midrule
$\sigma$-FCI & $0.81 \pm 0.24$ & $0.81 \pm 0.21$ & $0.81 \pm 0.22$ & $1.20 \pm 1.40$ & $15.62 \pm 6.29$ & $316.14 \pm 66.74$ \\
L-MARVEL & $0.88 \pm 0.24$ & $0.91 \pm 0.22$ & $0.89 \pm 0.23$ & $0.75 \pm 1.45$ & $171.31 \pm 380.23$ & $1303.75 \pm 2553.83$ \\
MB-by-MB & $0.27 \pm 0.26$ & $0.45 \pm 0.31$ & $0.32 \pm 0.27$ & $9.35 \pm 5.75$ & $150.21 \pm 145.40$ & $144.91 \pm 214.42$ \\
CMB & $0.48 \pm 0.27$ & $0.49 \pm 0.27$ & $0.49 \pm 0.27$ & $2.93 \pm 1.77$ & $379.43 \pm 552.06$ & $291.65 \pm 483.25$ \\
MMB-by-MMB & $0.83 \pm 0.24$ & $0.75 \pm 0.22$ & $0.78 \pm 0.21$ & $1.50 \pm 1.29$ & $310.76 \pm 426.82$ & $1.98 \pm 3.19$ \\
LatentLCD & $0.60 \pm 0.30$ & $0.67 \pm 0.28$ & $0.63 \pm 0.29$ & $3.00 \pm 2.70$ & $26.96 \pm 17.69$ & $462.69 \pm 318.01$ \\
\midrule
\textbf{LoCL (ours)} & $\mathbf{0.98 \pm 0.05}$ & $\mathbf{0.97 \pm 0.09}$ & $\mathbf{0.97 \pm 0.07}$ & $\mathbf{0.20 \pm 0.52}$ & $\mathbf{0.50 \pm 0.05}$ & $\mathbf{0.28 \pm 0.63}$ \\
\bottomrule
\end{tabular}}
\par\smallskip
\begin{minipage}{\linewidth}
\footnotesize
Note: $\uparrow$ indicates that a higher value is better, while $\downarrow$ indicates that a lower value is better.
The best result in each group is highlighted in bold.
\end{minipage}
\end{table}

\FloatBarrier
\subsection{Linear Non-Gaussian Models}
\label{app:non-gaussian}

We evaluated linear cyclic SCMs with independent
$\mathrm{Uniform}(-\sqrt{3},\sqrt{3})$ or
$\mathrm{Laplace}(0,1/\sqrt{2})$ noise.
All other graph settings followed the $d=100$ experiment in \cref{sec:main-random-structures}. Each noise distribution
was evaluated at $n\in\{1000,3000,5000\}$ over 20 repetitions.

\Cref{tab:linear-uniform,tab:linear-laplace} report the full results.
\method achieved the highest mean F1 and lowest mean Local SHD, runtime,
and CI count under both noise distributions at every sample size. These results support its empirical performance
beyond Gaussian noise under the linear models.

\begin{table}[htbp]
\centering
\caption{Linear cyclic SCMs with uniform noise, $d=100$.}
\label{tab:linear-uniform}
\small
\setlength{\tabcolsep}{3.5pt}
\renewcommand{\arraystretch}{1.10}
\resizebox{\linewidth}{!}{%
\begin{tabular}{@{}lcccccc@{}}
\toprule
& \multicolumn{4}{c}{Structural Accuracy} & \multicolumn{2}{c}{Efficiency} \\
\cmidrule(lr){2-5}\cmidrule(l){6-7}
Method & Precision $\uparrow$ & Recall $\uparrow$ & F1 $\uparrow$ & Local SHD $\downarrow$ & Runtime (s) $\downarrow$ & CI tests ($\times 10^3$) $\downarrow$ \\
\midrule
\multicolumn{7}{c}{Sample size $n=1000$} \\
\midrule
$\sigma$-FCI & $0.82 \pm 0.29$ & $0.79 \pm 0.27$ & $0.79 \pm 0.27$ & $1.25 \pm 1.87$ & $0.45 \pm 0.07$ & $13.55 \pm 2.54$ \\
L-MARVEL & $0.74 \pm 0.38$ & $0.74 \pm 0.38$ & $0.74 \pm 0.38$ & $1.25 \pm 1.97$ & $0.24 \pm 0.15$ & $7.80 \pm 2.58$ \\
MB-by-MB & $0.25 \pm 0.29$ & $0.40 \pm 0.34$ & $0.29 \pm 0.29$ & $7.10 \pm 4.40$ & $1.08 \pm 0.96$ & $9.32 \pm 10.14$ \\
CMB & $0.48 \pm 0.36$ & $0.50 \pm 0.38$ & $0.49 \pm 0.37$ & $2.20 \pm 1.63$ & $6.53 \pm 9.45$ & $59.22 \pm 94.45$ \\
MMB-by-MMB & $0.75 \pm 0.42$ & $0.75 \pm 0.42$ & $0.75 \pm 0.42$ & $1.20 \pm 2.15$ & $0.26 \pm 0.09$ & $0.40 \pm 0.28$ \\
LatentLCD & $0.72 \pm 0.29$ & $0.74 \pm 0.27$ & $0.73 \pm 0.28$ & $1.35 \pm 1.74$ & $0.69 \pm 0.40$ & $10.04 \pm 6.63$ \\
\midrule
\textbf{LoCL (ours)} & $\mathbf{0.86 \pm 0.31}$ & $\mathbf{0.86 \pm 0.31}$ & $\mathbf{0.86 \pm 0.31}$ & $\mathbf{0.65 \pm 1.56}$ & $\mathbf{0.03 \pm 0.10}$ & $\mathbf{0.15 \pm 0.23}$ \\
\midrule
\multicolumn{7}{c}{Sample size $n=3000$} \\
\midrule
$\sigma$-FCI & $0.84 \pm 0.27$ & $0.80 \pm 0.27$ & $0.81 \pm 0.26$ & $0.90 \pm 1.26$ & $0.60 \pm 0.14$ & $17.98 \pm 3.90$ \\
L-MARVEL & $0.85 \pm 0.32$ & $0.86 \pm 0.31$ & $0.86 \pm 0.32$ & $0.75 \pm 1.70$ & $0.33 \pm 0.26$ & $8.34 \pm 3.43$ \\
MB-by-MB & $0.23 \pm 0.27$ & $0.39 \pm 0.35$ & $0.27 \pm 0.29$ & $7.95 \pm 5.21$ & $3.19 \pm 2.97$ & $16.50 \pm 17.48$ \\
CMB & $0.50 \pm 0.40$ & $0.50 \pm 0.40$ & $0.50 \pm 0.40$ & $2.10 \pm 1.76$ & $12.48 \pm 15.96$ & $69.74 \pm 93.70$ \\
MMB-by-MMB & $0.79 \pm 0.31$ & $0.82 \pm 0.31$ & $0.81 \pm 0.31$ & $1.10 \pm 1.85$ & $0.93 \pm 0.85$ & $0.85 \pm 0.76$ \\
LatentLCD & $0.80 \pm 0.26$ & $0.83 \pm 0.23$ & $0.81 \pm 0.24$ & $1.00 \pm 1.45$ & $0.96 \pm 0.65$ & $19.08 \pm 13.53$ \\
\midrule
\textbf{LoCL (ours)} & $\mathbf{0.88 \pm 0.27}$ & $\mathbf{0.89 \pm 0.26}$ & $\mathbf{0.88 \pm 0.26}$ & $\mathbf{0.65 \pm 1.56}$ & $\mathbf{0.03 \pm 0.09}$ & $\mathbf{0.13 \pm 0.21}$ \\
\midrule
\multicolumn{7}{c}{Sample size $n=5000$} \\
\midrule
$\sigma$-FCI & $0.95 \pm 0.13$ & $0.93 \pm 0.16$ & $0.93 \pm 0.14$ & $0.30 \pm 0.64$ & $0.84 \pm 0.43$ & $26.59 \pm 12.34$ \\
L-MARVEL & $0.81 \pm 0.33$ & $0.83 \pm 0.33$ & $0.82 \pm 0.32$ & $0.90 \pm 1.48$ & $0.58 \pm 0.47$ & $9.90 \pm 4.57$ \\
MB-by-MB & $0.23 \pm 0.26$ & $0.41 \pm 0.33$ & $0.28 \pm 0.27$ & $8.15 \pm 4.76$ & $8.78 \pm 6.37$ & $27.19 \pm 21.87$ \\
CMB & $0.48 \pm 0.38$ & $0.48 \pm 0.38$ & $0.48 \pm 0.38$ & $2.30 \pm 1.79$ & $20.60 \pm 23.85$ & $79.34 \pm 103.73$ \\
MMB-by-MMB & $0.72 \pm 0.36$ & $0.68 \pm 0.35$ & $0.69 \pm 0.35$ & $1.30 \pm 1.42$ & $1.32 \pm 1.07$ & $0.80 \pm 0.53$ \\
LatentLCD & $0.77 \pm 0.28$ & $0.80 \pm 0.23$ & $0.78 \pm 0.25$ & $1.40 \pm 1.77$ & $1.27 \pm 0.77$ & $28.69 \pm 20.53$ \\
\midrule
\textbf{LoCL (ours)} & $\mathbf{0.99 \pm 0.05}$ & $\mathbf{0.96 \pm 0.12}$ & $\mathbf{0.97 \pm 0.09}$ & $\mathbf{0.15 \pm 0.48}$ & $\mathbf{0.03 \pm 0.09}$ & $\mathbf{0.23 \pm 0.37}$ \\
\bottomrule
\end{tabular}}
\par\smallskip
\begin{minipage}{\linewidth}
\footnotesize
Note: $\uparrow$ indicates that a higher value is better, while $\downarrow$ indicates that a lower value is better.
The best result in each group is highlighted in bold.
\end{minipage}
\end{table}

\begin{table}[htbp]
\centering
\caption{Linear cyclic SCMs with Laplace noise, $d=100$}
\label{tab:linear-laplace}
\small
\setlength{\tabcolsep}{3.5pt}
\renewcommand{\arraystretch}{1.10}
\resizebox{\linewidth}{!}{%
\begin{tabular}{@{}lcccccc@{}}
\toprule
& \multicolumn{4}{c}{Structural Accuracy} & \multicolumn{2}{c}{Efficiency} \\
\cmidrule(lr){2-5}\cmidrule(l){6-7}
Method & Precision $\uparrow$ & Recall $\uparrow$ & F1 $\uparrow$ & Local SHD $\downarrow$ & Runtime (s) $\downarrow$ & CI tests ($\times 10^3$) $\downarrow$ \\
\midrule
\multicolumn{7}{c}{Sample size $n=1000$} \\
\midrule
$\sigma$-FCI & $0.76 \pm 0.28$ & $0.75 \pm 0.26$ & $0.75 \pm 0.27$ & $1.40 \pm 1.88$ & $0.50 \pm 0.07$ & $13.43 \pm 2.55$ \\
L-MARVEL & $0.76 \pm 0.37$ & $0.79 \pm 0.37$ & $0.77 \pm 0.37$ & $1.15 \pm 1.82$ & $0.25 \pm 0.17$ & $8.07 \pm 2.96$ \\
MB-by-MB & $0.24 \pm 0.27$ & $0.40 \pm 0.34$ & $0.29 \pm 0.28$ & $7.20 \pm 4.79$ & $1.38 \pm 2.06$ & $12.90 \pm 23.31$ \\
CMB & $0.44 \pm 0.38$ & $0.48 \pm 0.39$ & $0.46 \pm 0.38$ & $2.50 \pm 1.75$ & $5.61 \pm 8.83$ & $54.55 \pm 96.56$ \\
MMB-by-MMB & $0.75 \pm 0.42$ & $0.75 \pm 0.42$ & $0.75 \pm 0.42$ & $1.20 \pm 2.15$ & $0.29 \pm 0.10$ & $0.40 \pm 0.28$ \\
LatentLCD & $0.65 \pm 0.29$ & $0.70 \pm 0.25$ & $0.67 \pm 0.27$ & $1.80 \pm 1.72$ & $0.70 \pm 0.41$ & $10.30 \pm 6.61$ \\
\midrule
\textbf{LoCL (ours)} & $\mathbf{0.86 \pm 0.30}$ & $\mathbf{0.86 \pm 0.29}$ & $\mathbf{0.86 \pm 0.30}$ & $\mathbf{0.75 \pm 1.70}$ & $\mathbf{0.03 \pm 0.09}$ & $\mathbf{0.16 \pm 0.24}$ \\
\midrule
\multicolumn{7}{c}{Sample size $n=3000$} \\
\midrule
$\sigma$-FCI & $0.74 \pm 0.30$ & $0.74 \pm 0.27$ & $0.73 \pm 0.28$ & $1.35 \pm 1.49$ & $0.59 \pm 0.15$ & $18.31 \pm 3.91$ \\
L-MARVEL & $0.85 \pm 0.34$ & $0.85 \pm 0.33$ & $0.85 \pm 0.33$ & $0.80 \pm 1.81$ & $0.29 \pm 0.17$ & $7.57 \pm 2.06$ \\
MB-by-MB & $0.22 \pm 0.27$ & $0.39 \pm 0.35$ & $0.27 \pm 0.29$ & $8.55 \pm 5.57$ & $3.40 \pm 3.44$ & $17.72 \pm 19.86$ \\
CMB & $0.46 \pm 0.40$ & $0.48 \pm 0.41$ & $0.47 \pm 0.40$ & $2.50 \pm 2.01$ & $13.30 \pm 13.99$ & $70.60 \pm 79.75$ \\
MMB-by-MMB & $0.68 \pm 0.43$ & $0.68 \pm 0.43$ & $0.68 \pm 0.43$ & $1.50 \pm 2.12$ & $0.76 \pm 0.45$ & $0.77 \pm 0.71$ \\
LatentLCD & $0.73 \pm 0.32$ & $0.75 \pm 0.30$ & $0.74 \pm 0.31$ & $1.40 \pm 1.85$ & $0.85 \pm 0.63$ & $16.06 \pm 13.61$ \\
\midrule
\textbf{LoCL (ours)} & $\mathbf{0.91 \pm 0.24}$ & $\mathbf{0.91 \pm 0.24}$ & $\mathbf{0.91 \pm 0.24}$ & $\mathbf{0.45 \pm 1.36}$ & $\mathbf{0.03 \pm 0.09}$ & $\mathbf{0.13 \pm 0.21}$ \\
\midrule
\multicolumn{7}{c}{Sample size $n=5000$} \\
\midrule
$\sigma$-FCI & $0.94 \pm 0.13$ & $0.91 \pm 0.16$ & $0.92 \pm 0.15$ & $0.35 \pm 0.65$ & $0.81 \pm 0.38$ & $24.95 \pm 12.20$ \\
L-MARVEL & $0.84 \pm 0.31$ & $0.85 \pm 0.32$ & $0.84 \pm 0.31$ & $0.80 \pm 1.33$ & $0.68 \pm 0.75$ & $10.85 \pm 7.30$ \\
MB-by-MB & $0.22 \pm 0.26$ & $0.40 \pm 0.34$ & $0.27 \pm 0.27$ & $8.30 \pm 4.74$ & $8.36 \pm 6.07$ & $26.99 \pm 21.24$ \\
CMB & $0.48 \pm 0.38$ & $0.48 \pm 0.38$ & $0.48 \pm 0.38$ & $2.50 \pm 2.11$ & $18.80 \pm 24.39$ & $78.37 \pm 115.87$ \\
MMB-by-MMB & $0.75 \pm 0.37$ & $0.70 \pm 0.37$ & $0.72 \pm 0.36$ & $1.20 \pm 1.48$ & $1.27 \pm 1.01$ & $0.75 \pm 0.50$ \\
LatentLCD & $0.82 \pm 0.28$ & $0.81 \pm 0.26$ & $0.81 \pm 0.27$ & $1.05 \pm 1.60$ & $1.20 \pm 0.84$ & $27.82 \pm 21.00$ \\
\midrule
\textbf{LoCL (ours)} & $\mathbf{0.99 \pm 0.05}$ & $\mathbf{0.96 \pm 0.12}$ & $\mathbf{0.97 \pm 0.09}$ & $\mathbf{0.15 \pm 0.48}$ & $\mathbf{0.03 \pm 0.09}$ & $\mathbf{0.21 \pm 0.31}$ \\
\bottomrule
\end{tabular}}
\par\smallskip
\begin{minipage}{\linewidth}
\footnotesize
Note: $\uparrow$ indicates that a higher value is better, while $\downarrow$ indicates that a lower value is better.
The best result in each group is highlighted in bold.
\end{minipage}
\end{table}

\FloatBarrier
\subsection{Nonlinear Feedback Models}
\label{app:nonlinear}

Following \citet{garcez2026data}, we evaluated nonlinear feedback
SCMs of the form $\mathbf{V}=\tanh(\mathbf{W}\mathbf{V})+\mathbf{U}$ using the 100-node graph settings described in \cref{app:non-gaussian}.
The noise variables were independent standard Gaussian or
$\mathrm{Uniform}(-\sqrt{3},\sqrt{3})$ variables.
We used $n\in\{1000,3000,5000\}$ and 20 repetitions per setting.

\method achieved the highest mean F1 and the lowest mean
Local SHD, runtime, and CI count across all six nonlinear settings
(\cref{tab:nonlinear-gaussian,tab:nonlinear-uniform}).
These results support its empirical effectiveness and efficiency beyond the linear case. Note that all methods use partial-correlation-based conditional independence tests in the nonlinear settings. Thus, like $\sigma$-FCI and L-MARVEL, LoCL is less effective in the nonlinear settings than in the linear settings. Adopting more suitable tests for nonlinear models could improve performance.

\begin{table}[htbp]
\centering
\caption{Nonlinear feedback SCMs with Gaussian noise, $d=100$, and five latent variables.}
\label{tab:nonlinear-gaussian}
\small
\setlength{\tabcolsep}{3.5pt}
\renewcommand{\arraystretch}{1.10}
\resizebox{\linewidth}{!}{%
\begin{tabular}{@{}lcccccc@{}}
\toprule
& \multicolumn{4}{c}{Structural Accuracy} & \multicolumn{2}{c}{Efficiency} \\
\cmidrule(lr){2-5}\cmidrule(l){6-7}
Method & Precision $\uparrow$ & Recall $\uparrow$ & F1 $\uparrow$ & Local SHD $\downarrow$ & Runtime (s) $\downarrow$ & CI tests ($\times 10^3$) $\downarrow$ \\
\midrule
\multicolumn{7}{c}{Sample size $n=1000$} \\
\midrule
$\sigma$-FCI & $0.54 \pm 0.26$ & $0.54 \pm 0.23$ & $0.53 \pm 0.24$ & $2.15 \pm 1.19$ & $0.34 \pm 0.06$ & $7.06 \pm 1.04$ \\
LatentLCD & $0.46 \pm 0.23$ & $0.49 \pm 0.19$ & $0.46 \pm 0.19$ & $2.85 \pm 1.42$ & $0.48 \pm 0.35$ & $3.35 \pm 2.63$ \\
MB-by-MB & $0.26 \pm 0.27$ & $0.33 \pm 0.29$ & $0.28 \pm 0.27$ & $4.10 \pm 1.89$ & $0.82 \pm 0.48$ & $6.73 \pm 4.97$ \\
CMB & $0.29 \pm 0.33$ & $0.29 \pm 0.33$ & $0.29 \pm 0.33$ & $3.45 \pm 1.88$ & $1.74 \pm 1.41$ & $15.54 \pm 13.56$ \\
L-MARVEL & $0.36 \pm 0.36$ & $0.39 \pm 0.36$ & $0.37 \pm 0.36$ & $2.95 \pm 1.77$ & $0.04 \pm 0.01$ & $4.67 \pm 0.04$ \\
MMB-by-MMB & $0.36 \pm 0.34$ & $0.36 \pm 0.34$ & $0.36 \pm 0.34$ & $2.55 \pm 1.36$ & $1.19 \pm 0.35$ & $0.78 \pm 0.26$ \\
\midrule
\textbf{LoCL (ours)} & $\mathbf{0.55 \pm 0.26}$ & $\mathbf{0.55 \pm 0.26}$ & $\mathbf{0.55 \pm 0.26}$ & $\mathbf{1.80 \pm 1.03}$ & $\mathbf{0.03 \pm 0.09}$ & $\mathbf{0.04 \pm 0.03}$ \\
\midrule
\multicolumn{7}{c}{Sample size $n=3000$} \\
\midrule
$\sigma$-FCI & $0.57 \pm 0.28$ & $0.61 \pm 0.28$ & $0.59 \pm 0.28$ & $2.05 \pm 1.56$ & $0.46 \pm 0.11$ & $9.76 \pm 2.99$ \\
L-MARVEL & $0.62 \pm 0.39$ & $0.64 \pm 0.38$ & $0.63 \pm 0.39$ & $1.95 \pm 2.29$ & $0.06 \pm 0.01$ & $4.81 \pm 0.07$ \\
MB-by-MB & $0.27 \pm 0.30$ & $0.39 \pm 0.35$ & $0.31 \pm 0.31$ & $5.95 \pm 3.60$ & $0.67 \pm 0.35$ & $3.05 \pm 1.83$ \\
CMB & $0.38 \pm 0.37$ & $0.40 \pm 0.38$ & $0.39 \pm 0.37$ & $2.90 \pm 1.87$ & $1.28 \pm 1.24$ & $6.72 \pm 7.20$ \\
MMB-by-MMB & $0.35 \pm 0.37$ & $0.36 \pm 0.37$ & $0.36 \pm 0.37$ & $2.65 \pm 1.50$ & $1.12 \pm 0.70$ & $0.74 \pm 0.68$ \\
LatentLCD & $0.56 \pm 0.28$ & $0.60 \pm 0.26$ & $0.58 \pm 0.27$ & $2.30 \pm 2.08$ & $0.51 \pm 0.41$ & $3.94 \pm 3.31$ \\
\midrule
\textbf{LoCL (ours)} & $\mathbf{0.67 \pm 0.29}$ & $\mathbf{0.68 \pm 0.31}$ & $\mathbf{0.67 \pm 0.29}$ & $\mathbf{1.40 \pm 1.20}$ & $\mathbf{0.03 \pm 0.09}$ & $\mathbf{0.06 \pm 0.05}$ \\
\midrule
\multicolumn{7}{c}{Sample size $n=5000$} \\
\midrule
$\sigma$-FCI & $0.55 \pm 0.32$ & $0.61 \pm 0.29$ & $0.57 \pm 0.30$ & $2.55 \pm 2.25$ & $0.54 \pm 0.23$ & $12.33 \pm 6.58$ \\
L-MARVEL & $0.64 \pm 0.36$ & $0.71 \pm 0.38$ & $0.67 \pm 0.37$ & $1.85 \pm 2.15$ & $0.08 \pm 0.02$ & $5.00 \pm 0.18$ \\
MB-by-MB & $0.20 \pm 0.19$ & $0.43 \pm 0.33$ & $0.26 \pm 0.23$ & $8.20 \pm 4.69$ & $1.06 \pm 0.50$ & $3.44 \pm 1.81$ \\
CMB & $0.42 \pm 0.35$ & $0.49 \pm 0.38$ & $0.45 \pm 0.35$ & $3.25 \pm 2.47$ & $2.49 \pm 1.88$ & $8.60 \pm 7.68$ \\
MMB-by-MMB & $0.49 \pm 0.39$ & $0.46 \pm 0.37$ & $0.47 \pm 0.38$ & $2.15 \pm 1.50$ & $0.84 \pm 0.39$ & $0.45 \pm 0.56$ \\
LatentLCD & $0.49 \pm 0.32$ & $0.58 \pm 0.30$ & $0.52 \pm 0.31$ & $3.10 \pm 2.43$ & $0.43 \pm 0.37$ & $3.20 \pm 2.74$ \\
\midrule
\textbf{LoCL (ours)} & $\mathbf{0.86 \pm 0.24}$ & $\mathbf{0.84 \pm 0.25}$ & $\mathbf{0.85 \pm 0.25}$ & $\mathbf{0.65 \pm 1.01}$ & $\mathbf{0.03 \pm 0.09}$ & $\mathbf{0.09 \pm 0.13}$ \\
\bottomrule
\end{tabular}}
\par\smallskip
\begin{minipage}{\linewidth}
\footnotesize
Note: $\uparrow$ indicates that a higher value is better, while $\downarrow$ indicates that a lower value is better.
The best result in each group is highlighted in bold.
\end{minipage}
\end{table}

\begin{table}[htbp]
\centering
\caption{Nonlinear feedback SCMs with uniform noise, $d=100$.}
\label{tab:nonlinear-uniform}
\small
\setlength{\tabcolsep}{3.5pt}
\renewcommand{\arraystretch}{1.10}
\resizebox{\linewidth}{!}{%
\begin{tabular}{@{}lcccccc@{}}
\toprule
& \multicolumn{4}{c}{Structural Accuracy} & \multicolumn{2}{c}{Efficiency} \\
\cmidrule(lr){2-5}\cmidrule(l){6-7}
Method & Precision $\uparrow$ & Recall $\uparrow$ & F1 $\uparrow$ & Local SHD $\downarrow$ & Runtime (s) $\downarrow$ & CI tests ($\times 10^3$) $\downarrow$ \\
\midrule
\multicolumn{7}{c}{Sample size $n=1000$} \\
\midrule
$\sigma$-FCI & $0.41 \pm 0.20$ & $0.45 \pm 0.19$ & $0.43 \pm 0.19$ & $2.90 \pm 1.48$ & $0.37 \pm 0.08$ & $7.32 \pm 1.05$ \\
L-MARVEL & $0.32 \pm 0.30$ & $0.36 \pm 0.33$ & $0.34 \pm 0.31$ & $3.65 \pm 2.08$ & $0.04 \pm 0.00$ & $4.67 \pm 0.04$ \\
MB-by-MB & $0.25 \pm 0.23$ & $0.35 \pm 0.26$ & $0.28 \pm 0.23$ & $5.70 \pm 4.46$ & $0.92 \pm 0.95$ & $7.85 \pm 10.34$ \\
CMB & $0.30 \pm 0.28$ & $0.30 \pm 0.28$ & $0.30 \pm 0.28$ & $3.60 \pm 2.13$ & $2.06 \pm 1.90$ & $17.03 \pm 15.21$ \\
MMB-by-MMB & $0.40 \pm 0.26$ & $0.38 \pm 0.27$ & $0.39 \pm 0.26$ & $2.47 \pm 1.06$ & $1.24 \pm 0.22$ & $0.92 \pm 0.40$ \\
LatentLCD & $0.36 \pm 0.17$ & $0.43 \pm 0.18$ & $0.38 \pm 0.17$ & $3.50 \pm 1.66$ & $0.42 \pm 0.26$ & $2.71 \pm 2.40$ \\
\midrule
\textbf{LoCL (ours)} & $\mathbf{0.46 \pm 0.24}$ & $\mathbf{0.46 \pm 0.24}$ & $\mathbf{0.46 \pm 0.24}$ & $\mathbf{2.15 \pm 0.96}$ & $\mathbf{0.03 \pm 0.09}$ & $\mathbf{0.04 \pm 0.03}$ \\
\midrule
\multicolumn{7}{c}{Sample size $n=3000$} \\
\midrule
$\sigma$-FCI & $0.55 \pm 0.21$ & $0.61 \pm 0.17$ & $0.58 \pm 0.19$ & $2.25 \pm 1.34$ & $0.45 \pm 0.12$ & $9.01 \pm 2.47$ \\
L-MARVEL & $0.67 \pm 0.30$ & $0.74 \pm 0.28$ & $0.69 \pm 0.29$ & $1.85 \pm 1.93$ & $0.06 \pm 0.01$ & $4.85 \pm 0.11$ \\
MB-by-MB & $0.22 \pm 0.23$ & $0.38 \pm 0.29$ & $0.26 \pm 0.25$ & $7.10 \pm 3.87$ & $0.78 \pm 0.38$ & $3.52 \pm 2.24$ \\
CMB & $0.37 \pm 0.35$ & $0.43 \pm 0.39$ & $0.39 \pm 0.36$ & $2.90 \pm 1.64$ & $1.29 \pm 0.88$ & $6.74 \pm 5.45$ \\
MMB-by-MMB & $0.54 \pm 0.30$ & $0.57 \pm 0.32$ & $0.55 \pm 0.30$ & $1.87 \pm 1.19$ & $0.81 \pm 0.63$ & $0.63 \pm 0.64$ \\
LatentLCD & $0.51 \pm 0.23$ & $0.59 \pm 0.18$ & $0.54 \pm 0.21$ & $2.65 \pm 1.85$ & $0.54 \pm 0.34$ & $4.45 \pm 2.82$ \\
\midrule
\textbf{LoCL (ours)} & $\mathbf{0.73 \pm 0.25}$ & $\mathbf{0.74 \pm 0.24}$ & $\mathbf{0.73 \pm 0.25}$ & $\mathbf{1.15 \pm 1.15}$ & $\mathbf{0.03 \pm 0.09}$ & $\mathbf{0.09 \pm 0.11}$ \\
\midrule
\multicolumn{7}{c}{Sample size $n=5000$} \\
\midrule
$\sigma$-FCI & $0.65 \pm 0.32$ & $0.73 \pm 0.26$ & $0.68 \pm 0.29$ & $2.00 \pm 2.02$ & $0.64 \pm 0.36$ & $14.06 \pm 8.66$ \\
L-MARVEL & $0.71 \pm 0.32$ & $0.78 \pm 0.31$ & $0.74 \pm 0.31$ & $1.60 \pm 1.93$ & $0.08 \pm 0.01$ & $5.01 \pm 0.13$ \\
MB-by-MB & $0.19 \pm 0.20$ & $0.36 \pm 0.30$ & $0.24 \pm 0.23$ & $8.25 \pm 4.74$ & $1.22 \pm 0.75$ & $3.54 \pm 2.58$ \\
CMB & $0.50 \pm 0.32$ & $0.54 \pm 0.34$ & $0.51 \pm 0.33$ & $2.35 \pm 1.59$ & $3.21 \pm 4.79$ & $13.51 \pm 23.64$ \\
MMB-by-MMB & $0.55 \pm 0.39$ & $0.55 \pm 0.39$ & $0.55 \pm 0.39$ & $1.80 \pm 1.57$ & $0.83 \pm 0.51$ & $0.64 \pm 0.60$ \\
LatentLCD & $0.60 \pm 0.32$ & $0.66 \pm 0.28$ & $0.62 \pm 0.30$ & $2.25 \pm 2.05$ & $0.58 \pm 0.44$ & $4.00 \pm 3.32$ \\
\midrule
\textbf{LoCL (ours)} & $\mathbf{0.83 \pm 0.29}$ & $\mathbf{0.83 \pm 0.29}$ & $\mathbf{0.83 \pm 0.29}$ & $\mathbf{0.70 \pm 1.14}$ & $\mathbf{0.03 \pm 0.09}$ & $\mathbf{0.07 \pm 0.07}$ \\
\bottomrule
\end{tabular}}
\par\smallskip
\begin{minipage}{\linewidth}
\footnotesize
Note: $\uparrow$ indicates that a higher value is better, while $\downarrow$ indicates that a lower value is better. The best result in each group is highlighted in bold.
\end{minipage}
\end{table}

\FloatBarrier
\subsection{Sensitivity to the Number of Latent Variables}
\label{app:latent-sensitivity}

In this section, we varied the number of latent variables as
$|\vars[L]|\in\{5,10,20\}$ in 100-node linear Gaussian cyclic networks,
with $n=1000$ and 20 repetitions per setting.

\Cref{tab:latent-sensitivity} reports the resulting structural accuracy
and computational cost. Mean F1 decreased for every method between 5
and 20 latent variables. Nevertheless, even with 20 latent variables, LoCL maintains its advantages in structural accuracy over existing local methods and in computational efficiency over global methods.

\begin{table}[htbp]
\centering
\caption{Varying the number of latent variables.}
\label{tab:latent-sensitivity}
\small
\setlength{\tabcolsep}{3.5pt}
\renewcommand{\arraystretch}{1.10}
\resizebox{\linewidth}{!}{%
\begin{tabular}{@{}lcccccc@{}}
\toprule
& \multicolumn{4}{c}{Structural Accuracy} & \multicolumn{2}{c}{Efficiency} \\
\cmidrule(lr){2-5}\cmidrule(l){6-7}
Method & Precision $\uparrow$ & Recall $\uparrow$ & F1 $\uparrow$ & Local SHD $\downarrow$ & Runtime (s) $\downarrow$ & CI tests ($\times 10^3$) $\downarrow$ \\
\midrule
\multicolumn{7}{c}{Latent variables $|\vars[L]|=5$} \\
\midrule
$\sigma$-FCI & $0.90 \pm 0.17$ & $0.88 \pm 0.19$ & $0.88 \pm 0.18$ & $0.50 \pm 0.76$ & $0.40 \pm 0.06$ & $12.75 \pm 2.54$ \\
L-MARVEL & $0.90 \pm 0.26$ & $0.93 \pm 0.23$ & $0.91 \pm 0.24$ & $0.60 \pm 1.70$ & $0.25 \pm 0.32$ & $8.32 \pm 5.83$ \\
MB-by-MB & $0.31 \pm 0.33$ & $0.49 \pm 0.36$ & $0.36 \pm 0.33$ & $6.75 \pm 4.20$ & $0.84 \pm 0.66$ & $6.69 \pm 6.44$ \\
CMB & $0.40 \pm 0.40$ & $0.41 \pm 0.40$ & $0.41 \pm 0.40$ & $2.55 \pm 1.79$ & $2.42 \pm 4.66$ & $24.13 \pm 53.14$ \\
MMB-by-MMB & $0.88 \pm 0.26$ & $0.88 \pm 0.26$ & $0.88 \pm 0.26$ & $0.50 \pm 1.05$ & $0.84 \pm 0.62$ & $0.47 \pm 0.39$ \\
LatentLCD & $0.81 \pm 0.27$ & $0.84 \pm 0.26$ & $0.82 \pm 0.26$ & $0.95 \pm 1.57$ & $0.57 \pm 0.39$ & $8.03 \pm 5.30$ \\
\midrule
\textbf{LoCL (ours)} & $\mathbf{0.95 \pm 0.13}$ & $\mathbf{0.94 \pm 0.14}$ & $\mathbf{0.94 \pm 0.13}$ & $\mathbf{0.40 \pm 0.99}$ & $\mathbf{0.03 \pm 0.09}$ & $\mathbf{0.18 \pm 0.29}$ \\
\midrule
\multicolumn{7}{c}{Latent variables $|\vars[L]|=10$} \\
\midrule
$\sigma$-FCI & $0.84 \pm 0.27$ & $0.84 \pm 0.26$ & $0.84 \pm 0.26$ & $0.80 \pm 1.20$ & $0.39 \pm 0.06$ & $11.78 \pm 1.81$ \\
L-MARVEL & $0.90 \pm 0.19$ & $0.91 \pm 0.19$ & $0.90 \pm 0.19$ & $0.65 \pm 1.31$ & $0.17 \pm 0.07$ & $6.23 \pm 1.09$ \\
MB-by-MB & $0.25 \pm 0.27$ & $0.42 \pm 0.38$ & $0.31 \pm 0.30$ & $7.50 \pm 4.65$ & $0.74 \pm 0.43$ & $5.95 \pm 3.81$ \\
CMB & $0.41 \pm 0.39$ & $0.40 \pm 0.38$ & $0.40 \pm 0.38$ & $2.95 \pm 1.90$ & $1.84 \pm 2.89$ & $18.81 \pm 33.31$ \\
MMB-by-MMB & $0.73 \pm 0.33$ & $0.71 \pm 0.33$ & $0.72 \pm 0.33$ & $1.55 \pm 1.97$ & $0.87 \pm 0.57$ & $0.49 \pm 0.36$ \\
LatentLCD & $0.65 \pm 0.30$ & $0.69 \pm 0.25$ & $0.66 \pm 0.27$ & $2.10 \pm 1.94$ & $0.65 \pm 0.39$ & $10.70 \pm 10.27$ \\
\midrule
\textbf{LoCL (ours)} & $\mathbf{0.91 \pm 0.20}$ & $\mathbf{0.94 \pm 0.18}$ & $\mathbf{0.92 \pm 0.19}$ & $\mathbf{0.45 \pm 1.10}$ & $\mathbf{0.03 \pm 0.10}$ & $\mathbf{0.14 \pm 0.18}$ \\
\midrule
\multicolumn{7}{c}{Latent variables $|\vars[L]|=20$} \\
\midrule
$\sigma$-FCI & $0.83 \pm 0.27$ & $0.79 \pm 0.26$ & $0.80 \pm 0.26$ & $1.00 \pm 1.21$ & $0.32 \pm 0.05$ & $9.31 \pm 1.99$ \\
L-MARVEL & $0.85 \pm 0.25$ & $0.86 \pm 0.24$ & $0.85 \pm 0.24$ & $0.80 \pm 1.24$ & $0.17 \pm 0.11$ & $5.52 \pm 1.84$ \\
MB-by-MB & $0.18 \pm 0.25$ & $0.36 \pm 0.39$ & $0.23 \pm 0.28$ & $9.25 \pm 5.16$ & $1.13 \pm 1.09$ & $10.14 \pm 11.43$ \\
CMB & $0.32 \pm 0.39$ & $0.35 \pm 0.40$ & $0.33 \pm 0.39$ & $3.50 \pm 2.19$ & $1.63 \pm 2.49$ & $16.27 \pm 28.95$ \\
MMB-by-MMB & $0.68 \pm 0.29$ & $0.71 \pm 0.30$ & $0.69 \pm 0.29$ & $1.60 \pm 1.68$ & $0.49 \pm 0.29$ & $0.41 \pm 0.30$ \\
LatentLCD & $0.64 \pm 0.30$ & $0.66 \pm 0.28$ & $0.65 \pm 0.29$ & $2.05 \pm 1.76$ & $0.46 \pm 0.37$ & $4.94 \pm 3.55$ \\
\midrule
\textbf{LoCL (ours)} & $\mathbf{0.86 \pm 0.23}$ & $\mathbf{0.87 \pm 0.21}$ & $\mathbf{0.86 \pm 0.22}$ & $\mathbf{0.70 \pm 1.08}$ & $\mathbf{0.03 \pm 0.09}$ & $\mathbf{0.11 \pm 0.11}$ \\
\bottomrule
\end{tabular}}
\par\smallskip
\begin{minipage}{\linewidth}
\footnotesize
Note: $\uparrow$ indicates that a higher value is better, while $\downarrow$ indicates that a lower value is better.
The best result in each group is highlighted in bold.
\end{minipage}
\end{table}

\FloatBarrier
\subsection{Sensitivity to $\sigma$-Faithfulness Violations}
\label{app:faithfulness-sensitivity}

In this section, we compared \method with global $\sigma$-FCI
on the 50-node graphs described in \cref{sec:main-random-structures}
under varying levels of $\sigma$-faithfulness violations.
As a proxy for such violations, we perturbed the responses to CI queries
based on $\sigma$-separation.
At a violation rate of $0\%$, the CI responses were consistent with
$\sigma$-separation in the underlying causal graph, in accordance with
the $\sigma$-faithfulness condition in \cref{def:sigma-faithfulness}.
At nonzero violation rates, we randomly selected a subset of CI responses
and modified them to be inconsistent with $\sigma$-separation in the
underlying causal graph, thereby emulating violations of
$\sigma$-faithfulness.
The violation rates were $0\%$, $1\%$, $3\%$, $5\%$, $10\%$, $20\%$, $30\%$, and $40\%$,
with 20 repetitions at each rate.

As shown in \cref{tab:faithfulness-sensitivity}, both methods recovered the target structure exactly in the absence of violations.
Accuracy generally declined as the violation rate increased.
Nevertheless, \method achieved higher mean precision, recall, and F1,
as well as lower mean Local SHD, at every nonzero violation rate.
These results indicate that local learning may help mitigate the effects
of $\sigma$-faithfulness violations.

\begin{table}[htbp]
\centering
\caption{Sensitivity to $\sigma$-faithfulness violations.}
\label{tab:faithfulness-sensitivity}
\small
\setlength{\tabcolsep}{4pt}
\renewcommand{\arraystretch}{1.12}
\resizebox{0.75\linewidth}{!}{%
\begin{tabular}{@{}llccccc@{}}
\toprule
& & \multicolumn{4}{c}{Structural Accuracy} & \multicolumn{1}{c@{}}{Efficiency} \\
\cmidrule(lr){3-6}\cmidrule(l){7-7}
Rate & Method & Precision $\uparrow$ & Recall $\uparrow$ & F1 $\uparrow$ & Local SHD $\downarrow$ & CI tests ($\times10^3$) $\downarrow$ \\
\midrule
0\% & $\sigma$-FCI & $1.00$ & $1.00$ & $1.00$ & $0.00$ & $11.89 \pm 0.73$ \\
0\% & LoCL (ours) & $1.00$ & $1.00$ & $1.00$ & $0.00$ & $6.41 \pm 0.33$ \\
\midrule
1\% & $\sigma$-FCI & $0.83 \pm 0.24$ & $0.74 \pm 0.37$ & $0.77 \pm 0.33$ & $1.05 \pm 1.47$ & $4.14 \pm 0.50$ \\
1\% & LoCL (ours) & $0.90 \pm 0.22$ & $0.85 \pm 0.29$ & $0.87 \pm 0.26$ & $0.60 \pm 1.14$ & $1.97 \pm 0.70$ \\
\midrule
3\% & $\sigma$-FCI & $0.48 \pm 0.30$ & $0.29 \pm 0.27$ & $0.35 \pm 0.28$ & $2.85 \pm 1.09$ & $2.33 \pm 0.24$ \\
3\% & LoCL (ours) & $0.81 \pm 0.32$ & $0.70 \pm 0.34$ & $0.74 \pm 0.32$ & $1.20 \pm 1.36$ & $1.01 \pm 0.39$ \\
\midrule
5\% & $\sigma$-FCI & $0.43 \pm 0.33$ & $0.25 \pm 0.23$ & $0.31 \pm 0.25$ & $3.00 \pm 0.92$ & $1.93 \pm 0.10$ \\
5\% & LoCL (ours) & $0.51 \pm 0.37$ & $0.39 \pm 0.31$ & $0.43 \pm 0.32$ & $2.45 \pm 1.23$ & $0.59 \pm 0.30$ \\
\midrule
10\% & $\sigma$-FCI & $0.29 \pm 0.33$ & $0.23 \pm 0.30$ & $0.25 \pm 0.31$ & $3.10 \pm 1.21$ & $1.57 \pm 0.09$ \\
10\% & LoCL (ours) & $0.48 \pm 0.37$ & $0.35 \pm 0.30$ & $0.39 \pm 0.31$ & $2.60 \pm 1.19$ & $0.24 \pm 0.19$ \\
\midrule
20\% & $\sigma$-FCI & $0.13 \pm 0.28$ & $0.06 \pm 0.14$ & $0.08 \pm 0.18$ & $3.75 \pm 0.55$ & $1.33 \pm 0.02$ \\
20\% & LoCL (ours) & $0.33 \pm 0.38$ & $0.20 \pm 0.24$ & $0.24 \pm 0.28$ & $3.20 \pm 0.95$ & $0.13 \pm 0.12$ \\
\midrule
30\% & $\sigma$-FCI & $0.05 \pm 0.15$ & $0.03 \pm 0.08$ & $0.03 \pm 0.10$ & $3.90 \pm 0.31$ & $1.26 \pm 0.02$ \\
30\% & LoCL (ours) & $0.20 \pm 0.25$ & $0.13 \pm 0.17$ & $0.15 \pm 0.19$ & $3.70 \pm 1.03$ & $0.12 \pm 0.10$ \\
\midrule
40\% & $\sigma$-FCI & $0.01 \pm 0.06$ & $0.01 \pm 0.06$ & $0.01 \pm 0.06$ & $4.05 \pm 0.22$ & $1.21 \pm 0.01$ \\
40\% & LoCL (ours) & $0.10 \pm 0.21$ & $0.08 \pm 0.16$ & $0.08 \pm 0.18$ & $3.90 \pm 0.97$ & $0.07 \pm 0.07$ \\
\bottomrule
\end{tabular}}
\par\smallskip
\begin{minipage}{0.75\linewidth}
\footnotesize
Note: $\uparrow$ indicates that a higher value is better, while $\downarrow$ indicates that a lower value is better.
\end{minipage}
\end{table}

\FloatBarrier
\subsection{Sensitivity to Markov Blanket Errors}
\label{app:mb-errors}

In this section, we investigated the sensitivity of \method
to errors in Markov blanket (MB) learning on 50-node graphs described in
\cref{sec:main-random-structures} with $n=1000$. We controlled the outputs of the MB learning procedure. Starting from $0\%$ MB errors, we deleted true MB members or added
spurious members at rates of $5\%$, $10\%$, $15\%$, and $20\%$,
while keeping the data and downstream learning procedure fixed.

As shown in \cref{tab:mb-errors}, deleting true MB members
progressively reduced structural accuracy. This is consistent with the potential impact of missing target neighbors or other relevant variables on subsequent orientations and region expansion. Random additions had little effect on
accuracy in this setting, although mean CI count increased from
$386.50\pm286.21$ to $419.15\pm297.30$ at $20\%$ addition.
These results indicate that \method is more sensitive to missing MB members than to spurious additions.

\begin{table}[htbp]
\centering
\caption{Sensitivity to MB errors.}
\label{tab:mb-errors}
\small
\setlength{\tabcolsep}{5pt}
\renewcommand{\arraystretch}{1.15}
\resizebox{\linewidth}{!}{%
\begin{tabular}{@{}lcccccc@{}}
\toprule
& \multicolumn{3}{c}{Deletion}
& \multicolumn{3}{c}{Addition} \\
\cmidrule(lr){2-4}\cmidrule(l){5-7}
Rate & F1 $\uparrow$ & Local SHD $\downarrow$ & CI tests $\downarrow$
     & F1 $\uparrow$ & Local SHD $\downarrow$ & CI tests $\downarrow$ \\
\midrule
0\%  & $0.8875 \pm 0.2361$ & $0.45 \pm 0.94$ & $386.50 \pm 286.21$
      & $0.8875 \pm 0.2361$ & $0.45 \pm 0.94$ & $386.50 \pm 286.21$ \\
5\%  & $0.8383 \pm 0.2364$ & $0.73 \pm 1.04$ & $311.53 \pm 216.14$
      & $0.8875 \pm 0.2361$ & $0.45 \pm 0.94$ & $393.19 \pm 290.25$ \\
10\% & $0.7975 \pm 0.2228$ & $0.97 \pm 0.97$ & $272.87 \pm 177.67$
      & $0.8875 \pm 0.2361$ & $0.45 \pm 0.94$ & $403.76 \pm 294.72$ \\
15\% & $0.7742 \pm 0.1435$ & $1.11 \pm 0.60$ & $235.61 \pm 158.62$
      & $0.8825 \pm 0.2347$ & $0.47 \pm 0.94$ & $411.79 \pm 295.28$ \\
20\% & $0.6867 \pm 0.1720$ & $1.48 \pm 0.72$ & $197.72 \pm 150.35$
      & $0.8885 \pm 0.2113$ & $0.46 \pm 0.90$ & $419.15 \pm 297.30$ \\
\bottomrule
\end{tabular}%
}%
\par\smallskip
\begin{minipage}{\linewidth}
\footnotesize
Note: $\uparrow$ indicates that a higher value is better, while $\downarrow$ indicates that a lower value is better.
\end{minipage}

\end{table}

\FloatBarrier
\subsection{Visualizations of Local Structure Recovery on DREAM4}
\label{app:dream4-structures}

\begin{figure}[hpt!]
\centering
\includegraphics[width=0.90\linewidth]{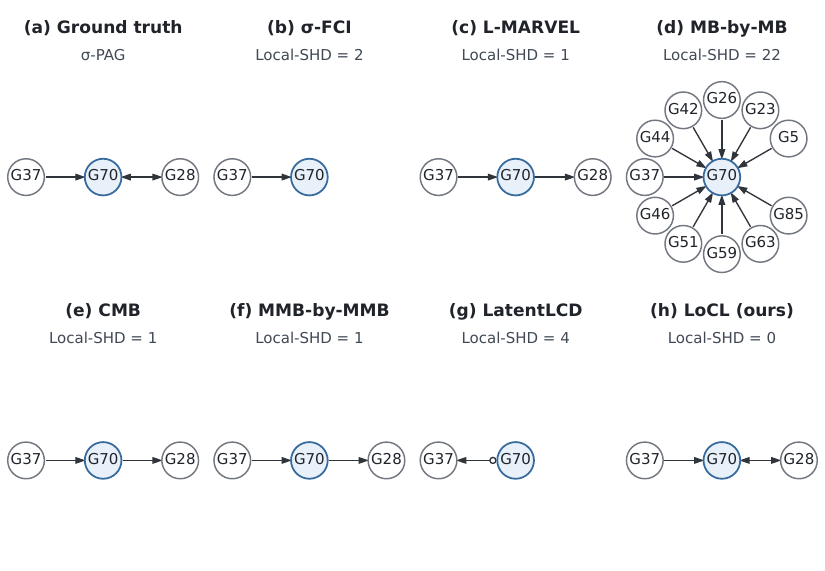}
\caption{Local structure recovery for DREAM4 target G70.}
\label{fig:dream4-g70}
\end{figure}

\begin{figure}[hpt!]
\centering
\includegraphics[width=0.90\linewidth]{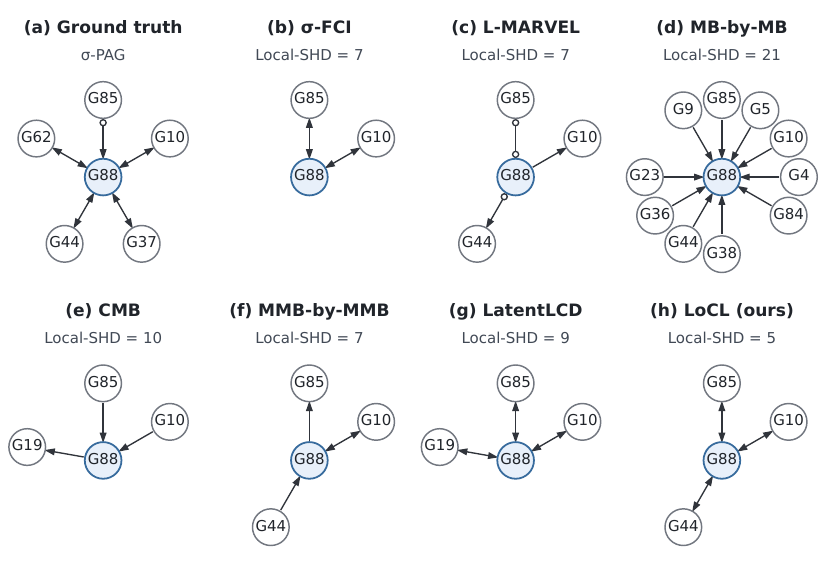}
\caption{Local structure recovery for DREAM4 target G88.}
\label{fig:dream4-g88}
\end{figure}

\Cref{fig:dream4-g70,fig:dream4-g88} compare ground-truth and
recovered target-adjacent structures for two illustrative DREAM4 targets,
G70 and G88, across all seven methods.
For G70, \method correctly recovered
$\mathrm{G37}\rightarrow\mathrm{G70}$ and
$\mathrm{G28}\leftrightarrow\mathrm{G70}$,
achieving a Local SHD of $0$ (\cref{fig:dream4-g70}).
All baseline methods made adjacency or orientation errors, with Local SHD
values ranging from $1$ to $22$.

For G88, \method correctly recovered the bidirected edges
involving G44 and G10, but missed those involving G62 and G37
(\cref{fig:dream4-g88}). It also replaced the circle endpoint at G85 with
an arrowhead. Despite these errors, \method achieved the lowest Local
SHD of $5$, compared with values ranging from $7$ to $21$ for the baseline
methods.

\FloatBarrier
\subsection{Oracle Results for Targets on Directed Cycles}
\label{app:cycle-targets}

To evaluate the performance of \method on targets that are part of directed cycles, we compared \method with global $\sigma$-FCI on graphs with $50$, $100$,
and $150$ vertices. We first used the original targets and then selected
each target from an enforced directed cycle. In both settings, we answered
each CI query by checking $\sigma$-separation in $\DG$.
Both methods exactly recovered the adjacencies and endpoint marks
incident to $T$ in the ground-truth $\sigma$-PAG at all three graph
sizes ($\mathrm{F1}=1.0$ and $\text{Local SHD}=0.0$).
As shown in \cref{tab:cycle-oracle}, \method required fewer CI queries in
both settings. For example, with $d=150$ and the target on a cycle,
$\sigma$-FCI required $9.20$ times as many queries as \method.

\begin{table}[htbp]
\centering
\caption{Mean CI query counts with a $\sigma$-separation oracle.}
\label{tab:cycle-oracle}
\small
\renewcommand{\arraystretch}{1.12}

\begin{tabular*}{\linewidth}{@{\extracolsep{\fill}}crrcrrc@{}}
\toprule
& \multicolumn{3}{c}{Original targets} & \multicolumn{3}{c}{Targets on enforced cycles} \\
\cmidrule(lr){2-4}\cmidrule(l){5-7}
$d$ & $\sigma$-FCI & \method & Ratio & $\sigma$-FCI & \method & Ratio \\
\midrule
$50$  & $8{,}226$  & $3{,}544$ & $2.32\times$  & $8{,}226$  & $4{,}696$  & $1.75\times$ \\
$100$ & $39{,}904$ & $5{,}390$ & $7.40\times$  & $39{,}904$ & $6{,}349$  & $6.29\times$ \\
$150$ & $98{,}826$ & $8{,}093$ & $12.21\times$ & $98{,}826$ & $10{,}742$ & $9.20\times$ \\
\bottomrule
\end{tabular*}
\par\smallskip
\begin{minipage}{\linewidth}
\footnotesize
Note: each ratio is the mean count for $\sigma$-FCI divided by that for \method.
\end{minipage}
\end{table}

\FloatBarrier
\subsection{Finite-Sample Results for Targets on Directed Cycles}
\label{app:cycle-targets-finite}

To complement the oracle results in \cref{app:cycle-targets},
we compared \method with global $\sigma$-FCI using linear Gaussian
data. For each cycle length $\ell\in\{2,3,4\}$, we generated $20$
graphs with $100$ vertices, including $5$ latent variables, and
enforced five directed cycles of length $\ell$.
All targets were located on enforced directed cycles.
We conducted $10$ repetitions per graph, each with $5{,}000$
samples.

Both methods were less accurate for targets on enforced
directed cycles than for targets outside these cycles
(\cref{tab:d100-sample-sizes,tab:cycle-targets-finite}).
Accuracy declined further as cycle length increased, possibly
due in part to local violations of $\sigma$-faithfulness. Across all cycle lengths, \method achieved higher mean F1 than
global $\sigma$-FCI. \method also required
substantially fewer CI tests and ran faster in every setting.

\begin{table}[htbp]
\centering
\caption{Local structure recovery from $5{,}000$ samples for targets on directed cycles.}
\label{tab:cycle-targets-finite}
\small
\setlength{\tabcolsep}{3.5pt}
\renewcommand{\arraystretch}{1.10}
\resizebox{\linewidth}{!}{%
\begin{tabular}{@{}clcccccc@{}}
\toprule
& & \multicolumn{4}{c}{Structural Accuracy} & \multicolumn{2}{c}{Efficiency} \\
\cmidrule(lr){3-6}\cmidrule(l){7-8}
$\ell$ & Method & Precision $\uparrow$ & Recall $\uparrow$ & F1 $\uparrow$
& Local SHD $\downarrow$ & Runtime (s) $\downarrow$ & CI tests ($\times 10^3$) $\downarrow$ \\
\midrule
$2$ & $\sigma$-FCI & $0.71 \pm 0.12$ & $0.65 \pm 0.13$ & $0.67 \pm 0.13$ & $2.15 \pm 0.78$ & $0.520 \pm 0.137$ & $20.11 \pm 5.09$ \\
    & LoCL (ours) & $0.76 \pm 0.12$ & $0.71 \pm 0.12$ & $0.73 \pm 0.12$ & $1.85 \pm 0.83$ & $0.015 \pm 0.006$ & $0.23 \pm 0.20$ \\
\midrule
$3$ & $\sigma$-FCI & $0.48 \pm 0.20$ & $0.44 \pm 0.20$ & $0.45 \pm 0.20$ & $3.43 \pm 1.19$ & $0.691 \pm 0.217$ & $25.87 \pm 7.58$ \\
    & LoCL (ours) & $0.56 \pm 0.27$ & $0.52 \pm 0.26$ & $0.53 \pm 0.26$ & $2.89 \pm 1.57$ & $0.015 \pm 0.005$ & $0.29 \pm 0.20$ \\
\midrule
$4$ & $\sigma$-FCI & $0.47 \pm 0.26$ & $0.32 \pm 0.18$ & $0.38 \pm 0.21$ & $4.14 \pm 1.06$ & $0.648 \pm 0.118$ & $25.19 \pm 4.65$ \\
    & LoCL (ours) & $0.48 \pm 0.29$ & $0.32 \pm 0.20$ & $0.39 \pm 0.24$ & $4.14 \pm 1.29$ & $0.013 \pm 0.005$ & $0.20 \pm 0.17$ \\
\bottomrule
\end{tabular}}
\par\smallskip
\begin{minipage}{\linewidth}
\footnotesize
Note: $\uparrow$ indicates that a higher value is better, while $\downarrow$ indicates that a lower value is better.
\end{minipage}%
\end{table}

\FloatBarrier
\subsection{Local Structure Recovery with Large Markov Blankets}
\label{app:large-mb}

To examine the effect of a large MB, we compared \method with
global $\sigma$-FCI on graphs with $66$ observed and $34$ latent variables, with $1,000$ samples and $20$ repetitions.
Each graph contained five directed cycles of length four.
The target's MB contained $33$ of the $66$ observed variables.
As shown in \cref{tab:large-mb}, \method achieved a higher mean F1
($0.76$ vs.\ $0.56$) and a lower mean Local SHD ($6.30$ vs.\ $10.20$)
than $\sigma$-FCI. Even with half of the observed variables in the
target's MB, \method required fewer CI tests and had a shorter mean runtime.

\begin{table}[htbp]
\centering
\caption{Results on 100-node graphs with $|\MB(T)|=33$ and $|\vars[O]|=66$.}
\label{tab:large-mb}
\small
\setlength{\tabcolsep}{3.5pt}
\renewcommand{\arraystretch}{1.10}
\resizebox{\linewidth}{!}{%
\begin{tabular}{@{}lcccccc@{}}
\toprule
& \multicolumn{4}{c}{Structural Accuracy} & \multicolumn{2}{c}{Efficiency} \\
\cmidrule(lr){2-5}\cmidrule(l){6-7}
Method & Precision $\uparrow$ & Recall $\uparrow$ & F1 $\uparrow$ & Local SHD $\downarrow$ & Runtime (s) $\downarrow$ & CI tests ($\times 10^3$) $\downarrow$ \\
\midrule
$\sigma$-FCI & $0.87 \pm 0.15$ & $0.44 \pm 0.17$ & $0.56 \pm 0.16$ & $10.20 \pm 2.57$ & $0.60 \pm 0.11$ & $31.76 \pm 2.19$ \\
{LoCL (ours)} & ${0.90 \pm 0.10}$ & ${0.67 \pm 0.16}$ & ${0.76 \pm 0.12}$ & ${6.30 \pm 3.20}$ & ${0.37 \pm 0.08}$ & $6.28 \pm 2.18$ \\
\bottomrule
\end{tabular}}
\par\smallskip
\begin{minipage}{\linewidth}
\footnotesize
Note: $\uparrow$ indicates that a higher value is better, while $\downarrow$ indicates that a lower value is better.
\end{minipage}
\end{table}

\FloatBarrier
\section{Discussion of \texorpdfstring{$\sigma$}{sigma}-Faithfulness}
\label{app:sigma-faithfulness-discussion}

\method relies on $\sigma$-faithfulness, as does global $\sigma$-FCI~\citep{mooij2020cycles}.
This dependence is consistent with the role of faithfulness assumptions
in classical constraint-based causal discovery, including PC and
FCI~\citep{spirtes2016causal}. Local learning approaches such as ours significantly reduce unnecessary CI tests, compared with global approaches. This alleviates the instability caused by excessive CI testing in high-dimensional settings and may help mitigate the effects of minor faithfulness violations~\citep{isozaki2014robust}.
This potential advantage is supported by the sensitivity experiment
in \cref{app:faithfulness-sensitivity}.

Improving robustness under faithfulness violations remains
an important direction for future research.
One possibility is to incorporate ideas from score-based methods,
such as Greedy Equivalence Search
(GES)~\citep{chickering2002optimal}, into the local learning
framework.
Existing work on weakening faithfulness
assumptions~\citep{zhalama2017weakening} motivates exploring whether
such hybrid strategies can improve structural recovery in settings
with both directed cycles and latent confounding.

\end{document}